\documentclass[11pt,a4paper]{article}
\usepackage{amsfonts}
\usepackage{amsthm}
\usepackage{amsmath}
\usepackage{amssymb}
\usepackage{mathrsfs}
\usepackage{dsfont}   
\usepackage{latexsym,epsf,graphicx}
\usepackage{caption}
\usepackage[colorlinks=false]{hyperref}
\usepackage{url}
\usepackage{appendix}
\usepackage{indentfirst}
\usepackage{booktabs}
\usepackage{adjustbox}
\usepackage{tabularx} 
\usepackage{makecell} 
\usepackage{multirow} 
\usepackage{comment}
\usepackage{array}

\usepackage{float}

\usepackage[numbers,sort&compress]{natbib}
\usepackage{booktabs} 
\usepackage{caption} 
\usepackage{float} 
\usepackage{color}
\usepackage{placeins}

\usepackage{graphicx}
\usepackage{subcaption}
\usepackage[margin=1in]{geometry}
\usepackage{lscape} 

\newtheorem{thm}{Theorem}
\newtheorem{lem}{Lemma}

\newtheorem{cor}{Corollary}
\theoremstyle{definition}
\newtheorem{defi}{Definition}
\newtheorem{rem}{Remark}
\newtheorem{ex}{Example}
\newtheorem{assum}{Assumption}

\newcommand{\ebb}{\mathbb{E}}

\def\openE{{{\rm I}\kern-.16em {\rm E}}}

\newcommand{\bw}{\mathbf{w}}
\newcommand\keywords[1]{\textbf{Keywords}: #1}

\newlength{\fixboxwidth}
\numberwithin{equation}{section}

\title{\textbf{
Bootstrap Methods: Algorithmic Stability and Risk Bounds }
}

\author{Aoli Yang$^1$, Yunwen Lei$^{1}$, Andreas Christmann$^{2}$
	\medskip
\\
	{$^1$Department of Mathematics, The University of Hong Kong,}\\
{Pokfulam, Hong Kong, P. R. China}\\
{$^2$Department of Mathematics, University of Bayreuth, }\\
{Bayreuth 95440, Germany}\medskip \\
\texttt{yangaoli@hku.hk, leiyw@hku.hk, andreas.christmann@uni-bayreuth.de}
}

\begin{document}

\maketitle




\begin{abstract}
Bootstrap learning trains base learners on resampled datasets and
aggregates their outputs, but existing stability and risk analyses
have largely been developed for a single base algorithm.
This paper gives a common argument-stability and optimization analysis
for several base learners.
Each branch is trained on a bootstrap sample, and replacing one
observation affects a branch through its random multiplicity in that
sample.
We bound the $\ell_1$- and $\ell_2$-argument stability of the averaged
model from the exact binomial moments of this multiplicity, and
separate the within-branch and cross-branch contributions.
These bounds control the generalization gap.
The optimization error of the bootstrap method is controlled by the
optimization error of the base learner on each bootstrap sample,
together with a bootstrap discrepancy.
The discrepancy is a generalization gap with respect to the bootstrap
indices and is controlled by argument stability in those indices.
Combining the two estimates yields excess risk bounds for bootstrap
SGD, bootstrap local SGD, and bootstrap ERM.
For convex smooth losses, bootstrap SGD and bootstrap local SGD attain
rates of order $1/\sqrt{n}$, where $n$ is the sample size. 
Under regularized strong convexity, bootstrap SGD and bootstrap ERM
attain rates of order $1/n$, while bootstrap local SGD attains a rate
of order $1/n$ (up to a log factor), with a linear computational speedup in the
number of machines under suitable conditions.
\end{abstract}
\noindent\keywords{Learning theory, bootstrap methods; algorithmic stability, stochastic gradient descent}

\noindent{\bf AMS Subject Classification Numbers.} 
68Q32, 68T05, 62F40, 62L20

\section{Introduction}

The bootstrap, introduced by \cite{Efron1979}, is a resampling method
that approximates the sampling distribution of a statistic by drawing
samples with replacement from the observed data; see also
\cite{Efron1982,EfronTibshirani1993,EfronHastie2016}.
In statistical learning, this resampling step is the basis of
bagging: one draws several bootstrap samples, trains a model on
each of them (a branch), and aggregates the branch outputs to
reduce variability and improve prediction
\cite{Breiman1996,BuhlmannYu2002}.
Since an observation may occur multiple times in a bootstrap sample,
the effect of replacing one training observation depends on its random
multiplicity.
Understanding how this multiplicity, the bootstrap sample size, and
the number of branches affect stability and generalization is
therefore important for the theoretical analysis of bagging.

Algorithmic stability measures the sensitivity of a learning
algorithm to perturbations of its training sample and provides a
standard route from algorithmic behavior to generalization
\cite{Bousquet2002,ShalevShwartz2010}.
In particular, regularized empirical risk minimization (ERM) is
uniformly stable under standard convexity and Lipschitz conditions
\cite{Bousquet2002,ShalevShwartz2010}.
Different notions have been developed for randomized algorithms and
for iterative methods such as stochastic gradient descent (SGD)
\cite{Elisseeff2005,Hardt2016,KuzborskijLampert2018,LeiYing2020}.
More recently, stability analysis has been used to study the
generalization and computational speedup of minibatch SGD and local
SGD \cite{LeiSunLiu2025}.
For bagging, the perturbation is further affected by the random
multiplicity of the replaced observation within each bootstrap sample
and by the aggregation across independently trained branches.
Argument stability therefore provides a natural way to quantify how
resampling and aggregation affect the learned model.

Christmann and Lei \cite{ChristmannLei2025} studied bootstrap SGD from
the viewpoints of algorithmic stability and statistical robustness.
They derived argument-stability and generalization bounds for
parameter and prediction averaging under convexity, smoothness, and
Lipschitz continuity, while allowing an observation to occur multiple
times in a bootstrap sample.
They also considered median aggregation for constructing
distribution-free confidence and tolerance intervals.
Their analysis focused on the generalization gap of bootstrap SGD
and did not combine stability with optimization estimates to obtain
risk bounds.
It also did not treat other base learners, such as local SGD and ERM,
or the regularized strongly convex setting.
The present paper develops a common stability and optimization
analysis for bagging and applies it to bootstrap SGD,
bootstrap local SGD, and bootstrap ERM.

The main contributions of this paper are summarized as follows.
\begin{itemize}
\item
We develop a general argument-stability analysis for bagging with
different base learners.
Starting from the perturbation of a single branch, we derive
$\ell_1$- and $\ell_2$-stability bounds for the average of
independently trained branches.
The analysis retains the exact binomial moments of the multiplicity of
the differing observation.
These bounds control the generalization gap of the aggregated model.
In the second-order bound, the within-branch contribution is reduced
by the number of branches $B$, whereas the cross-branch contribution
persists after aggregation.

\item
The risk analysis uses an optimization decomposition adapted to
training on bootstrap samples.
The error of the aggregated model relative to the empirical risk on
the original sample is split into two terms: a discrepancy between
that empirical risk and the empirical risk on a bootstrap sample, and
the optimization error of the base algorithm on that bootstrap sample.
The discrepancy is a generalization gap conditionally on the original
sample and is controlled by a stability argument with respect to the
bootstrap indices.
The remaining term is estimated from existing optimization arguments
on each bootstrap sample.

\item
We apply the analysis to bootstrap SGD and bootstrap local SGD, which
use randomized iterative base learners, under convex smooth and
regularized strongly convex assumptions.
In contrast to existing work on bootstrap SGD, the resulting bounds
are risk bounds, obtained by combining stability with
optimization estimates.
For convex smooth losses, both methods attain risk bounds of order
$1/\sqrt{n}$.
Under regularized strong convexity, the full loss need not be
Lipschitz, unlike the strongly convex analyses in
\cite{LeiYing2020,LeiSunLiu2025},  bootstrap SGD attains a bound of
order $1/n$, while bootstrap local SGD attains a bound of order
$1/n$ (up to a log factor).
For bootstrap local SGD, the same statistical guarantees are obtained with the computation cost per machine reduced by the number of machines, giving a linear computational speedup in the number of
machines. 

\item
We also apply the analysis to bootstrap ERM, whose base learner is a
regularized empirical minimizer.
Given the bootstrap sample, this base learner introduces no additional
algorithmic randomness.
Under regularized strong convexity, the resulting risk bound is of
order $1/n$.
\end{itemize}

The remainder of the paper is organized as follows.
Section~\ref{sec2} reviews related work.
Section~\ref{sec3} introduces the bootstrap methods and the
algorithmic stability notions.
Section~\ref{sec4} presents the general argument-stability bounds and
applies the analysis to bootstrap SGD, bootstrap local SGD and
bootstrap ERM.
Numerical experiments are reported in Section~\ref{sec:numerics}.
Section~\ref{discussion} summarizes the contributions and outlines
directions for future work.
Proofs of the main results are given in Section~\ref{sec5}.
Proofs of technical lemmas are collected in the appendix.

\section{Related Work}
\label{sec2}

\textbf{Bootstrap and bagging.}
The bootstrap was introduced as a resampling method for approximating
sampling distributions \cite{Efron1979,Efron1982}.
In statistical learning, bagging aggregates models trained on independently
drawn bootstrap samples in order to reduce variance
\cite{Breiman1996,BuhlmannYu2002}.
The stability of bagging was first studied for randomized algorithms in
\cite{Elisseeff2005}, where multiple copies of an observation in a
bootstrap sample were treated as a single point.
This simplifying assumption was later removed for bootstrap SGD in
\cite{ChristmannLei2025}.
A different line of work shows that bagging can improve stability for
general base learners without distributional assumptions
\cite{Soloff2024,SoloffBarberWillett2024}.
The same viewpoint was recently extended to general averaging ensembles
and arbitrary data perturbations \cite{BarberSamworth2026}.
The recent work studied the stability of feature bagging, which aggregates base learners trained on randomly subsampled feature subsets~\cite{ma2026feature}.
These results concern the stability of aggregation, but do not combine
stability with optimization estimates for iterative or empirical risk
minimizers trained on bootstrap samples.

\textbf{Algorithmic stability.}
Algorithmic stability measures the sensitivity of a learning algorithm
to the replacement or removal of a training observation, and provides
a standard route to derive algorithm-dependent and capacity-free generalization bounds~\cite{Bousquet2002, Charles2018, ShalevShwartz2010}.
Uniform stability yields high-probability bounds
\cite{Bousquet2002,Feldman2019,Bousquet2020,zhu2025stability}, while weaker notions such
as hypothesis stability and on-average stability are used to obtain
bounds in expectation
\cite{Bousquet2002,Elisseeff2005,ShalevShwartz2010,KuzborskijLampert2018,nikolakakis2025select,pmlr-v336-vary26a}.
On-average model stability further relates generalization to the
empirical risks along the trajectory of the output model
\cite{LeiYing2020}, which are used to study implicit bias~\citep{schliserman2022stability} and generalization of neural networks~\citep{taheri2024generalization,deora2024on}. 
The present paper uses uniform argument stability, which controls the change of the parameter itself on neighboring datasets and is converted into generalization bounds through Lipschitz continuity or smoothness.

\textbf{Stochastic gradient descent.}
A systematic analysis of the algorithmic stability of SGD was given
in \cite{Hardt2016}.
Subsequent bounds involve data-dependent quantities and training
errors \cite{KuzborskijLampert2018,LeiYing2020}.
Lower bounds were developed in \cite{Bassily2020,Zhang2022}.
Related results include asynchronous SGD \cite{Deng2024},
minibatch and interpolation rates \cite{Gower2021},
SGD with random features \cite{Carratino2018}, and
differentially private SGD for outcome weighted learning
\cite{Yang20262}.
Excess population risk is commonly obtained by adding a stability
bound to an optimization estimate
\cite{LeiYing2020,LeiSunLiu2025}.
We apply the same decomposition to bagging, where each branch is
trained on a bootstrap sample.


\textbf{Local SGD.}
Parallel SGD, in which each machine runs SGD on local samples and the
models are averaged, was studied in \cite{Zinkevich2010}.
Local SGD, also called federated averaging, performs several local
updates before communication
\cite{McMahan2017,Stich2018}.
Linear speedup in the number of machines was obtained for strongly
convex \cite{Stich2018} and convex \cite{Khaled2020} optimization
error, together with a dispersion term relative to minibatch SGD.
\cite{Woodworth2020b} gives regimes in which local SGD is no better
than minibatch SGD.
Stability and excess risk bounds for minibatch SGD and local SGD,
including linear speedup for the population risk, were derived in
\cite{LeiSunLiu2025}.
Generalization of federated methods has also been studied via
Rademacher complexity and stability
\cite{Mohri2019,Sun2024,Chen2023}.
In bootstrap local SGD each machine is trained on a bootstrap sample,
so the resampling discrepancy has to be controlled together with the
local dispersion.


\textbf{Empirical risk minimization.}
Uniform stability of regularized ERM was established for Tikhonov
regularization with a convex Lipschitz loss \cite{Bousquet2002}, and
for strongly convex Lipschitz losses \cite{ShalevShwartz2010}.
High-probability excess risk bounds based on uniform stability were
obtained in \cite{Klochkov2021}.
These results concern a single minimizer trained on the original
sample.
The stability of randomized algorithms, including bagging, was
studied in \cite{Elisseeff2005}, where multiple copies of an
observation in a bootstrap sample are treated as one point.
We consider bootstrap ERM: each branch computes a regularized
minimizer on a bootstrap sample, the outputs are averaged, and the
argument-stability bounds retain multiplicity.

\section{Problem Setups}
\label{sec3}

\subsection{Bootstrap Methods}

Consider a sample space
$\mathcal{Z}=\mathcal{X}\times\mathcal{Y}$ equipped with a
probability measure $\mathbb{P}$, where $\mathcal{X}$ is an input
space and $\mathcal{Y}$ is an output space.
Let \(S=(\mathbf z_1,\ldots,\mathbf z_n)\) be an i.i.d. sample from
\(\mathbb P\), so that \(S\sim\mathbb P^n\).
Predictors are parametrized by $\mathbf{w}\in\mathcal{W}$, where
$\mathcal{W}$ is a separable Hilbert space.
To each $\mathbf{w}$ there corresponds a map
$h_{\mathbf{w}}:\mathcal{X}\to\mathcal{Y}$, whose performance at
$\mathbf{z}=(x,y)$ is quantified by a nonnegative loss
$f(\mathbf{w};\mathbf{z})$.
 One main goal of supervised learning is to find a good (measurable) prediction function
in the sense that $h_{\mathbf{w}}(x_{new})$ is a good prediction for the unknown output value $y_{new}$
for arbitrary input value $x_{new}\in \mathcal{X}$.
The empirical and population risks are
\[
F_S(\mathbf{w})
=
\frac1n\sum_{i=1}^n f(\mathbf{w};\mathbf{z}_i),
\qquad
F(\mathbf{w})
=
\mathbb{E}_{\mathbf{z}}
\bigl[
f(\mathbf{w};\mathbf{z})
\bigr],
\]
where $\mathbb{E}_{\mathbf{z}}[\cdot]$ denotes the expectation with respect to (w.r.t.) the distribution of $\mathbf{z}$.
Write
$
\mathbf{w}^*
\in
\arg\min_{\mathbf{w}\in\mathcal{W}}F(\mathbf{w})
$
for a minimizer of the population risk.
We often apply a learning algorithm $A$ to build a prediction model, and we denote by $A(S)$ the output model by applying $A$ to the dataset $S$.

In this paper, we consider bootstrap methods, which are efficient to estimate standard errors of estimators in a nonparametric manner. Let $B\in\mathbb{N}$ denote the number of bootstrap samples.
For each $b\in[B]:=\{1,\ldots,B\}$, bootstrap independently draws an index vector with replacement from the uniform distribution on $[n]$:
\[
I_b=(i_{b,1},\ldots,i_{b,m}),
\]
where $i_{b,k}{\sim}\operatorname{Unif}([n]),$ $
k\in[m].$
The bootstrap sample indexed by $I_b$ is then denoted by
\begin{equation}
\label{eq1.1}
S_{I_b}
=
\bigl(
\mathbf{z}_{i_{b,1}},\ldots,\mathbf{z}_{i_{b,m}}
\bigr).
\end{equation}

\begin{defi}[Bootstrap Method]
\label{def:bootstrap-method}
For each $b\in[B]$, bootstrap applies a base learning algorithm $A_b$ to the bootstrap
sample $S_{I_b}$ defined in Eq.~\eqref{eq1.1}, and get
$\mathbf{w}^{(b)}=A_b(S_{I_b})$.
Bootstrap then outputs the average
\[
A(S)
=
\overline{\mathbf{w}}:=
\frac1B\sum_{b=1}^B\mathbf{w}^{(b)}
=
\frac1B\sum_{b=1}^B A_b(S_{I_b}),
\]
and uses $h_S=h_{\overline{\mathbf{w}}}=h_{A(S)}$ for final
prediction.
\end{defi}

\begin{ex}[Model classes]
\label{ex:model-classes}
Definition~\ref{def:bootstrap-method} includes the following model
classes.
\begin{enumerate}
\item
For linear models, \(\mathcal W=\mathbb R^d\) and
$
h_{\mathbf w}(x)=\langle\mathbf w,x\rangle.
$
Generalized linear models take the form
$
h_{\mathbf w}(x)
=
\psi\bigl(\langle\mathbf w,x\rangle\bigr),
$
where \(\psi\) is a link function. A regularized loss can be written as
\[
f(\mathbf w;(x,y))
=
\ell\bigl(y,h_{\mathbf w}(x)\bigr)
+
\frac{\lambda}{2}\|\mathbf w\|_2^2,
\]
where \(\ell\) is a pointwise loss measuring the discrepancy between
the response and the prediction, \(\lambda\geq0\) is the regularization
parameter, and \(\|\cdot\|_2\) denotes the Euclidean norm on
\(\mathbb R^d\).
For the averaged parameter
$
\overline{\mathbf w}
=
\frac1B\sum_{b=1}^B\mathbf w^{(b)},
$
the resulting predictor is
$
h_{\overline{\mathbf w}}(x)
=
\psi\left(
\left\langle\overline{\mathbf w},x\right\rangle
\right).
$
If \(\psi\) is the identity map, then
$
h_{\overline{\mathbf w}}(x)
=
\frac1B\sum_{b=1}^B h_{\mathbf w^{(b)}}(x).
$
\item
Let \(\mathcal W=\mathcal H\) be a separable reproducing kernel Hilbert space (RKHS) with kernel \(K\).
Then
\[
h_{\mathbf w}(x)
=
\langle\mathbf w,K(x,\cdot)\rangle_{\mathcal H},
\qquad
f(\mathbf w;(x,y))
=
\ell\bigl(y,h_{\mathbf w}(x)\bigr)
+
\frac{\lambda}{2}\|\mathbf w\|_{2}^2,
\]
where \(\|\cdot\|_2\) denotes the norm in \(\mathcal H\).
 Moreover,
$
h_{\overline{\mathbf w}}(x)
=
h_{\frac1B\sum_{b=1}^B\mathbf w^{(b)}}(x)
=
\frac1B\sum_{b=1}^B h_{\mathbf w^{(b)}}(x).
$
\item
A shallow neural network with a fixed hidden layer has the form
\[
h_{\mathbf a}(x)
=
\frac1{\sqrt N}\sum_{j=1}^N
a_j\sigma(\mathbf v_j^\top x)
=
\langle\mathbf a,\Phi(x)\rangle,
\]
where \(\sigma:\mathbb R\to\mathbb R\) is an activation function,
the hidden weights \(\mathbf v_j\in\mathbb R^d\) are fixed, and
\(\mathbf a\in\mathbb R^N\) contains the trainable output weights. The
associated feature map is
$
\Phi(x)
=
\frac1{\sqrt N}
\bigl(
\sigma(\mathbf v_1^\top x),\ldots,
\sigma(\mathbf v_N^\top x)
\bigr)^\top
\in\mathbb R^N.
$  For
$
\overline{\mathbf a}
=
\frac1B\sum_{b=1}^B\mathbf a^{(b)},
$
we have
$
h_{\overline{\mathbf a}}(x)
=
\frac1B\sum_{b=1}^B h_{\mathbf a^{(b)}}(x).
$
\end{enumerate}
\end{ex}

For simplicity, we assume bootstrap uses the same base algorithm for all bootstrap samples in this paper. We are interested in the relative behavior of the model $A(S)$ as compared to the best model $\bw^*$, as measured by the excess population risk $F(A(S))-F(\bw^*)$. To study the excess population risk, we use the following standard error decomposition (note $\mathbb{E}_{S,A}[F_S(\bw^*)]=F(\bw^*)$ since $\bw^*$ is independent of $S$ and $A$):
\begin{equation}
\label{eq:excess-risk-decomp-expect}
\begin{aligned}
\mathbb{E}_{S,A}
[
F(A(S))-F(\mathbf{w}^*)
]
&=
\mathbb{E}_{S,A}[F(A(S))-F_S(A(S))]
+
\mathbb{E}_{S,A}[F_S(A(S))-F_S(\mathbf{w}^*)].
\end{aligned}
\end{equation}
Here $\mathbb{E}_{S,A}[\cdot]$ denotes expectation w.r.t.
$S$ and all algorithmic randomness, including the bootstrap index
vectors and the randomness used by the base algorithm on each
bootstrap sample.
We refer to $\mathbb{E}_{S,A}[F(A(S))-F_S(A(S))]$ as the generalization gap, which is related to various concepts in learning theory such as model complexity and algorithmic stability~\cite{ChristmannLei2025,Elisseeff2005,Hardt2016}. We refer to $\mathbb{E}_{S,A}[F_S(A(S))-F_S(\mathbf{w}^*)]$ as the optimization error, which is a core concept in optimization theory. We will build stability bounds for bootstrap to control the generalization gap. For the optimization error, in the $b$-th bootstrap sample, we apply an algorithm to approximately minimize $F_{S_b}(\mathbf{w}):=F_{S_{I_b}}(\mathbf{w})=\frac1m\sum_{j=1}^mf(\mathbf{w};\mathbf{z}_{i_{b,j}})$. Then, the classical convergence analyses directly guarantee bounds on $F_{S_b}(A(S_{I_b}))-F_{S_b}(\bw^*)$. To transfer these existing convergence rates to those for $\mathbb{E}_{S,A}[F_S(A(S))-F_S(\mathbf{w}^*)]$, we introduce the following error decomposition
\begin{multline}\label{eq:bootstrap-opt-decomp-expect}
\mathbb{E}
\Bigl[
F_S\bigl(A(S)\bigr)-F_S(\mathbf{w}^*)
\Bigm|
S
\Bigr]=\mathbb{E}
\Bigl[
F_S\bigl(A(S)\bigr)-\frac{1}{B}\sum_{b=1}^B
F_S\bigl(A(S_{I_b})\bigr)
\Bigm|
S
\Bigr]
\\
+\frac{1}{B}\sum_{b=1}^B\ebb\Big[
F_S\bigl(A(S_{I_b})\bigr)-F_{S_b}\bigl(A(S_{I_b})\bigr)\Big|S\Big]
+\frac{1}{B}\sum_{b=1}^B\ebb\Big[
F_{S_b}\bigl(A(S_{I_b})\bigr)-F_{S_b}(\bw^*)\Big|S\Big],
\end{multline}
where we have used the identity $\ebb[F_{S_b}(\bw^*)|S]=F_S(\bw^*)$.
Here we used the abbreviated notation $\mathbb{E}[\cdot]$ for the expection w.r.t. the product measure
$\mathbb{P}^n$, because we assume in this paper that all data points $(x_i,y_i)$ are realizations of independent and identically distributed
random pairs $(X_i, Y_i) \sim \mathbb{P}$.
The first term at the right-hand side (RHS) of Eq.~\eqref{eq:bootstrap-opt-decomp-expect} is non-positive (by Jensen's inequality) if we impose a convexity assumption on $F_S$ since $A(S)=\frac1B\sum_{b=1}^BA(S_{I_b})$. As mentioned before, the last term is just the optimization error for the learning algorithm on individual bootstrap samples, and we can directly use the existing results to control it. For the second term, note that $I_b$ is built by uniform sampling (also called simple random sampling) with replacement, and $\ebb[F_{S_b}(\bw)|S]=F_S(\bw)$ for any $\bw$. Then, $\ebb\big[
F_S\big(A(S_{I_b})\big)-F_{S_b}\big(A(S_{I_b})\big)\big|S\big]$ can be interpreted as another generalization gap w.r.t. the bootstrap index (conditioned on $S$, $F_{S_b}(\bw)$ and $F_S(\bw)$ can be interpreted as the empirical and population risk of $\bw$ w.r.t. $I_b$). We will introduce an algorithmic stability w.r.t. the bootstrap index to study this generalization gap, which is also called the bootstrap discrepancy.%

\subsection{Algorithmic Stability}
\label{stability sec}
Algorithmic stability is an effective tool to study the generalization gap. As mentioned in the previous section, we need to control two different types of generalization gap for bootstrap: one due to the approximation of $F$ by $F_S$, and the other due to the approximation of $F_S$ by $F_{S_b}$. This corresponds to the two sampling processes in bootstrap:
a sampling of
\(S\sim\mathbb P^n\)
and another sampling of \(I_b=(i_{b,1},\ldots,i_{b,m})\) with
$i_{b,k}{\sim}\operatorname{Unif}([n]),$ $
k\in[m].$
Correspondingly, we will introduce two types of stability measures: a stability measure with the perturbation on $S$ and another stability  with the perturbation on $I_b$. The first one is widely studied in the literature, while the second one is unique for bootstrap and we call it the bootstrap-index stability. 

We call $S$ and $\widetilde{S}$ a neighboring pair, denoted by $S\sim\widetilde{S}$,  if $S$ and $\widetilde{S}$ differ
in exactly one example.
Let $\|\cdot\|_2$ denote the norm in the Hilbert space.

\begin{defi}[Argument stability at sample level]
\label{def:argument-stability}
Let $A$ be a randomized learning algorithm.
We say that $A$ is $\ell_1$-argument stable with parameter
$\epsilon_1\geq0$ if
\[
\sup_{S\sim\widetilde{S}}
\mathbb{E}_A
\bigl[
\|A(S)-A(\widetilde{S})\|_2
\bigr]
\leq
\epsilon_1.
\]
We say that $A$ is $\ell_2$-argument stable with parameter
$\epsilon_2\geq0$ if
\[
\sup_{S\sim\widetilde{S}}
\mathbb{E}_A
\bigl[
\|A(S)-A(\widetilde{S})\|_2^2
\bigr]
\leq
\epsilon_2^2.
\]
\end{defi}
By Jensen's inequality,
$
\mathbb E_A
\big[
\|A(S)-A(\widetilde S)\|_2
\big]
\leq
\big(
\mathbb E_A
\big[
\|A(S)-A(\widetilde S)\|_2^2
\big]
\big)^{1/2}.
$
Hence, every \(\ell_2\)-argument stability bound also yields an
\(\ell_1\)-argument stability bound. 
Argument stability w.r.t. a sample provides a quantitative control on the generalization gap $\mathbb{E}_{S,A}[F(A(S))-F_S(A(S))]$~\cite{LeiYing2020}.
\begin{defi}
\label{def:function-properties}
Let $g:\mathcal{W}\to\mathbb{R}$, where $\mathcal{W}$ is a Hilbert space,
and let $L,G,\mu\geq0$.
\begin{itemize}
\item
$g$ is $G$-Lipschitz continuous if
$\bigl|g(\mathbf{w})-g(\mathbf{w}')\bigr|
\leq G\|\mathbf{w}-\mathbf{w}'\|_2$
for all $\mathbf{w},\mathbf{w}'\in\mathcal{W}$.
\item
$g$ is $L$-smooth if it is differentiable and
$\|\nabla g(\mathbf{w})-\nabla g(\mathbf{w}')\|_2
\leq L\|\mathbf{w}-\mathbf{w}'\|_2$
for all $\mathbf{w},\mathbf{w}'\in\mathcal{W}$.
\item
$g$ is $\mu$-strongly convex if
$g(\mathbf{w})
\geq g(\mathbf{w}')
+\langle\mathbf{w}-\mathbf{w}',\nabla g(\mathbf{w}')\rangle
+\frac{\mu}{2}\|\mathbf{w}-\mathbf{w}'\|_2^2$
for all $\mathbf{w},\mathbf{w}'\in\mathcal{W}$. We say $g$ is convex if this inequality holds with $\mu=0$.
\end{itemize}
\end{defi}

\begin{lem}[\cite{LeiYing2020}]
\label{lem:stability-generalization}
Let $A$ be a randomized learning algorithm.
\begin{itemize}
\item
Suppose that $A$ is $\ell_1$-argument stable with parameter
$\epsilon_1$ and that, for every $\mathbf{z}\in\mathcal{Z}$,
the map $\mathbf{w}\mapsto f(\mathbf{w};\mathbf{z})$ is
$G$-Lipschitz continuous. Then
\[
\mathbb{E}_{S,A}
\bigl[
F(A(S))-F_S(A(S))
\bigr]
\leq
G\epsilon_1.
\]
\item
Suppose that $A$ is $\ell_2$-argument stable with parameter
$\epsilon_2$ and that, for every $\mathbf{z}\in\mathcal{Z}$,
the map $\mathbf{w}\mapsto f(\mathbf{w};\mathbf{z})$ is
nonnegative and $L$-smooth. Then
\[
\mathbb{E}_{S,A}
\bigl[
F(A(S))-F_S(A(S))
\bigr]
\leq
\frac{L\epsilon_2^2}{2}
+
\epsilon_2
\bigl(
2L\mathbb{E}_{S,A}[F_S(A(S))]
\bigr)^{1/2}.
\]
\end{itemize}
\end{lem}

We next formulate the corresponding conditional argument for
bootstrap indices.
Let $I_b'=(i_{b,1}',\ldots,i_{b,m}')$ be an independent copy of $I_b$.
 Let $m$ be a positive integer; in practice one often chooses $m=n$.
For $j\in[m]$, write
\begin{equation}
\label{eq:Ib-j}
I_b^{(j)}
=
\bigl(
i_{b,1},\ldots,i_{b,j-1},i_{b,j}',
i_{b,j+1},\ldots,i_{b,m}
\bigr)
\end{equation}
for the index vector obtained from $I_b$ by replacing its
$j$-th coordinate with the $j$-th coordinate of $I_b'$.
Thus $I_b$ and $I_b^{(j)}$ differ only in the $j$-th
coordinate, and the corresponding bags are neighboring samples
of size $m$.
Conditionally on $S$, the vectors $I_b$ and $I_b^{(j)}$ have
the same distribution.
Moreover, the index $i_{b,j}$ is independent of $I_b^{(j)}$
conditionally on $S$ and is uniformly distributed over $[n]$.
Hence
\begin{equation}
\label{eq:discrepancy-replace-one}
\begin{aligned}
\mathbb{E}
\left[
F_S\bigl(A(S_{I_b})\bigr)
-
F_{S_b}\bigl(A(S_{I_b})\bigr)
\,\middle|\,S
\right]
&=
\frac1m\sum_{j=1}^m
\mathbb{E}
\left[
F_S\bigl(A(S_{I_b^{(j)}})\bigr)
\,\middle|\,S
\right]
-
\mathbb{E}
\left[
F_{S_b}\bigl(A(S_{I_b})\bigr)
\,\middle|\,S
\right]
\\
&=
\frac1m\sum_{j=1}^m
\mathbb{E}
\left[
f\bigl(
A(S_{I_b^{(j)}});
\mathbf{z}_{i_{b,j}}
\bigr)
-
f\bigl(
A(S_{I_b});
\mathbf{z}_{i_{b,j}}
\bigr)
\,\middle|\,S
\right].
\end{aligned}
\end{equation}
This identity immediately motivates the following on-average bootstrap-index argument stability, as the RHS considers the perturbation of each bootstrap-index.

\begin{defi}[On-average bootstrap-index argument stability]
\label{def:bootstrap-index-stability}
Fix an original sample $S$.
Let $I_b'$ and $I_b^{(j)}$ be as in Eq.~\eqref{eq:Ib-j}.
We say that $A$ is on-average $\ell_1$-argument
stable w.r.t. the bootstrap indices if
\[
\mathbb{E}_{I_b,I_b',A}
\Bigl[
\frac1m\sum_{j=1}^m
\bigl\|
A(S_{I_b})
-
A(S_{I_b^{(j)}})
\bigr\|_2
\Bigm|
S
\Bigr]
\leq
\beta_1(S),
\]
and on-average $\ell_2$-argument stable if
\[
\mathbb{E}_{I_b,I_b',A}
\Bigl[
\frac1m\sum_{j=1}^m
\bigl\|
A(S_{I_b})
-
A(S_{I_b^{(j)}})
\bigr\|_2^2
\Bigm|
S
\Bigr]
\leq
\beta_2^2(S),
\]
 where $\beta_1(S)$ and $\beta_2(S)$ are non-negative constants depending on $S$.
\end{defi}


Based on Eq.~\eqref{eq:discrepancy-replace-one}, one can directly apply the arguments in \cite{LeiYing2020} to control bootstrap discrepancy by the on-average bootstrap-index argument stability, as shown below.

\begin{lem}[\cite{LeiYing2020}]
\label{cor:bootstrap-index-stability}
Fix an original sample $S$, and let $\beta_1(S)$ and
$\beta_2(S)$ be as in
Definition~\ref{def:bootstrap-index-stability}.
\begin{itemize}
\item
If $f(\cdot;\mathbf{z})$ is $G$-Lipschitz continuous for every
$\mathbf{z}\in\mathcal{Z}$, then
\begin{equation}
\label{eq:bootstrap-discrepancy-identity}
\begin{aligned}
\mathbb{E}
\left[
F_S\bigl(A(S_{I_b})\bigr)
-
F_{S_b}\bigl(A(S_{I_b})\bigr)
\,\middle|\,S
\right]
\leq
G\beta_1(S).
\end{aligned}
\end{equation}

\item
If $f(\cdot;\mathbf{z})$ is nonnegative and $L$-smooth for every
$\mathbf{z}\in\mathcal{Z}$, then, for every $\gamma>0$,
\begin{equation}
\label{eq:bootstrap-discrepancy-gamma}
\begin{aligned}
&\mathbb{E}
\left[
F_S\bigl(A(S_{I_b})\bigr)
-
F_{S_b}\bigl(A(S_{I_b})\bigr)
\,\middle|\,S
\right]
\leq
\frac{L}{\gamma}
\mathbb{E}
\left[
F_{S_b}\bigl(A(S_{I_b})\bigr)
\,\middle|\,S
\right]
+
\frac{L+\gamma}{2}\beta_2^2(S).
\end{aligned}
\end{equation}
\end{itemize}
\end{lem}

To derive excess risk bounds  for convex problems, according to Eqs.~\eqref{eq:excess-risk-decomp-expect} and \eqref{eq:bootstrap-opt-decomp-expect}, it suffices to bound the generalization gaps, which, according to Lemma~\ref{lem:stability-generalization} and  Lemma~\ref{cor:bootstrap-index-stability}, reduces to the estimation of argument stability at sample level and bootstrap-index argument stability. The estimation of bootstrap-index argument stability for a base learning algorithm is straightforward, and follows directly from existing stability analyses~\cite{Bousquet2002,Hardt2016,LeiYing2020}. Indeed, the only difference from existing stability analyses is that one needs to interpret $\text{Unif}[n]$ as the probability measure, and $I_b$ as the sample. By contrast, the estimation of stability at sample level is more challenging since one needs to consider simultaneously the effect of sampling $S$ and sampling $I_b$. For example, for a neighboring pair $S\sim S'$, it may happen that $S_{I_b}$ and $S'_{I_b}$ has several different examples, and the number of different examples is also a random number due to the dependency on $I_b$. We will first give a stability bound for bootstrap with a general base algorithm, and then specialize it for different methods such as SGD, local SGD and ERM.

%

\section{Main Results\label{sec4}}

In this section, we present our main results on the stability and generalization analyses of bootstrap methods.
We consider loss functions of a composite form.

\begin{assum}
\label{assum:composite}
Let $L_g>0$, $L_r\geq 0$, $\mu\geq 0$ and $G>0$.
Assume that $\mathcal{W}$ is a separable Hilbert space
and the loss has the composite form
\[
f(\mathbf{w};\mathbf{z})
=
g(\mathbf{w};\mathbf{z})+r(\mathbf{w}),
\]
where $g(\cdot;\mathbf{z})$ is nonnegative, convex, $L_g$-smooth,
and $G$-Lipschitz continuous for every $\mathbf{z}\in\mathcal{Z}$,
and $r$ is nonnegative, $\mu$-strongly convex, and $L_r$-smooth.
\end{assum}
Note that we do not impose a Lipschitzness assumption on $r$, nor a strong convexity assumption on $g$.
Under Assumption~\ref{assum:composite}, it is clear that $f(\cdot;\mathbf{z})$ is
$L$-smooth with $L=L_g+L_r$ and $\mu$-strongly convex.
Typical examples of $g$ include the logistic loss for binary classification
 $g(\mathbf{w};\mathbf{z})
  =\log\bigl(1+\exp(-y\,h_{\mathbf{w}}(x))\bigr)$,
the logistic loss  for regression
$g(\mathbf{w};\mathbf{z})
  =2\log\cosh\bigl((y-h_{\mathbf{w}}(x))/2\bigr)
$, see e.g. \cite{SalehMajzoubSaleh2025, SteinwartChristmann2008},
and the Huber loss for regression. 
Typical examples of $r$ include the $\ell_2$-regularizer $r(\bw)=\frac{\mu}{2}\|\bw\|_2^2$, which is $\mu$-strongly convex and $\mu$-smooth.
While the  hinge loss for classification and the pinball loss for quantile regression do  not satisfy the smoothness property, one can use a smoothing technique such as the Moreau envelope~\cite{Nesterov2005} to get a smooth surrogate.  Another popular loss function, the least squares loss function $(y-h_{\mathbf{w}}(x))^2/2$ is not Lipschitz continuous on $\mathbb{R}$,  but we will use this loss for comparison reasons in our numerical experiments in
Section \ref{sec:numerics}, too.

\subsection{Argument Stability of Bootstrap}
Without loss of generality, when analyzing a fixed neighboring pair $S=(\mathbf{z}_1,\ldots,\mathbf{z}_n),\widetilde{S}=(\widetilde{\mathbf{z}}_1,\ldots,\widetilde{\mathbf{z}}_n)$, we assume that they differ only in the $n$-th example, i.e., $\widetilde{\mathbf{z}}_i=\mathbf{z}_i$ for
every $i\neq n$.
For the same bootstrap index vector
$I_b=(i_{b,1},\ldots,i_{b,m})$, write
\[
S_{I_b}
=
\bigl(\mathbf{z}_{i_{b,1}},\ldots,\mathbf{z}_{i_{b,m}}\bigr),
\qquad
\widetilde{S}_{I_b}
=
\bigl(
\widetilde{\mathbf{z}}_{i_{b,1}},\ldots,
\widetilde{\mathbf{z}}_{i_{b,m}}
\bigr).
\]
Thus $S_{I_b}$ and $\widetilde{S}_{I_b}$ differ only in those
coordinates with $i_{b,s}=n$.
We first establish a stability bound for a general base algorithm
$A$ and then instantiate it for bootstrap  SGD,
bootstrap  local SGD, and bootstrap  ERM.
For each branch $b$, define the single-branch perturbation
\[
\Delta_b
=
A(S_{I_b})
-
A(\widetilde{S}_{I_b}),
\]
where the training of $A(S_{I_b})$ and $A(\widetilde{S}_{I_b})$ share the same bootstrap index vector $I_b$ and the same internal randomness of $A$.
Let
\[
\mathbf{r}_b
=
\sum_{s=1}^m
\mathbb{I}[i_{b,s}=n]
\]
be the number of copies of the differing example in the $b$-th bag.
Then
$\mathbf{r}_b\sim\operatorname{Binomial}(m,1/n)$,  the binomial distribution with parameters $(m,1/n)$.
Write $\mathbb{E}_{(b)}[\cdot]$ for expectation over $I_b$ and any internal randomness of
$A$ on that bag, and write
$\mathbb{E}_{(b)}[\,\cdot\mid\mathbf{r}_b=k]$ for the corresponding
conditional expectation. The following theorem gives estimates on the stability at the sample level for a general bootstrap method.
We omit the dependency of $\gamma_1,\gamma_2^2$ on $S,\widetilde{S}$ for brevity. 
 Please note, that Assumption \ref{assum:composite} is not needed for the next result.

\begin{thm}
\label{thm1}
For any fixed neighboring pair $S\sim\widetilde{S}$, define the
single-branch perturbation constants
\[
\begin{aligned}
\gamma_1
&:=
\sum_{k=1}^m
\mathbb{P}(\mathbf{r}_b=k)\,
\mathbb{E}_{(b)}
\bigl[
\|\Delta_b\|_2
\mid
\mathbf{r}_b=k
\bigr],
\\
\gamma_2^2
&:=
\sum_{k=1}^m
\mathbb{P}(\mathbf{r}_b=k)\,
\mathbb{E}_{(b)}
\bigl[
\|\Delta_b\|_2^2
\mid
\mathbf{r}_b=k
\bigr].
\end{aligned}
\]
Let $A(S)$ be defined in Definition~\ref{def:bootstrap-method}.
Then
\begin{equation}
\label{eq1.5}
\mathbb{E}_A
\bigl[
\|A(S)-A(\widetilde{S})\|_2
\bigr]
\leq
\gamma_1
\end{equation}
and
\begin{equation}
\label{eq1.6}
\mathbb{E}_A
\bigl[
\|A(S)-A(\widetilde{S})\|_2^2
\bigr]
\leq
\frac1B\gamma_2^2
+
\frac{B-1}{B}\gamma_1^2.
\end{equation}
\end{thm}

\begin{rem}
Hypothesis stability of bagging was studied in
\cite{Elisseeff2005}.
If the base algorithm has hypothesis stability $\gamma_k$ on a sample
of size $k$ and $m=n$, the bagged predictor is $\beta$-hypothesis stable with~\cite{Elisseeff2005}
\begin{equation}\label{elisseeff-bound}
\beta
\leq
G
\sum_{k=1}^n
\frac{k\gamma_k}{n}
\,\mathbb{P}\bigl(d(I)=k\bigr),
\end{equation}
where
$d(I)$ denotes the number of distinct points in a bootstrap index set $I=(i_1,\ldots,i_n)$ with $i_k\sim\text{Unif}[n],\forall k\in[n]$. The stability bound in Eq.~\eqref{elisseeff-bound} is derived by assuming that the base algorithm  treats multiple copies of a training point as one point, which, however, is not the choice in practice. It was stated as an open problem on how to control the stability for bootstrap with multiple copies of a point preserved in training base models. Our analyses give an affirmative solution to this open question. The recent stability analysis~\cite{ChristmannLei2025} also allows for multiple copies of a point in training base models. However, their discussions only consider the bootstrap SGD. As a comparison, we give a universal result for bootstrap with general base algorithms. In the following sections, we will apply this general stability bound to bootstrap with different base methods.
\end{rem}

\subsection{Bootstrap SGD}

We begin with bootstrap  SGD, where the $b$-th branch runs SGD on its bootstrap
bag $S_b$. We take an average of iterates to produce a model in each bag, with weights given by $(a_t)_{t=1}^T$ given below. We simply take  $\mathbf{w}_1^{(b)}=\mathbf{0}$.
\begin{defi}[Bootstrap SGD]
\label{def:bootstrap-sgd}
For the $b$-th bootstrap sample, at the $t$-th iteration,
bootstrap SGD draws $j_{b,t}$ uniformly from $[m]$ and updates
\[
\mathbf{w}_{t+1}^{(b)}
=
\mathbf{w}_t^{(b)}
-
\eta_t
\nabla f\big(\mathbf{w}_t^{(b)};\mathbf{z}_{i_{b,j_{b,t}}}\big),
\]
where $(\eta_t)_{t\in\mathbb{N}}$ is a sequence of positive step
sizes.
Given positive weights $(a_t)_{t=1}^T$ and
$C_T=\sum_{t=1}^T a_t$, the output of the $b$-th branch and the
final estimator are
\[
A(S_{I_b})
=
\frac{1}{C_T}
\sum_{t=1}^T
a_t\mathbf{w}_t^{(b)},
\qquad
A(S)
=
\frac{1}{B}
\sum_{b=1}^B
A(S_{I_b}).
\]
\end{defi}

In the following, we separate our discussions in two cases: the convex and smooth case with $r=0$, and the strongly convex case with $\mu>0$.
Uniform averaging is used in the convex smooth case, whereas
polynomially weighted averaging is used in the regularized strongly
convex case. That is,
under Assumption~\ref{assum:composite} with $r\equiv 0$ we take
$a_t=1$ and $C_T=T$.
Under Assumption~\ref{assum:composite} with $\mu>0$ we take
$a_t=t+t_0-1$ for some $t_0\geq 1$, and therefore
$
C_T
=
\sum_{t=1}^T(t+t_0-1)
=
{T(T+2t_0-1)}/{2}.
$

\subsubsection{Convex Smooth Case}

We first analyze the convex and smooth case with $r=0$.
The following theorem bounds the constants
$\gamma_1$ and $\gamma_2$ in Theorem~\ref{thm1}.

\begin{thm}
\label{thm2}
Let Assumption~\ref{assum:composite} with $r\equiv 0$ hold, and let bootstrap  SGD
be as in Definition~\ref{def:bootstrap-sgd} with step sizes
satisfying $\eta_t\leq 2/L$ and $a_t=1$.
Then, for every fixed pair of neighboring datasets
$S\sim\widetilde{S}$, the single-branch perturbation constants
satisfy
\begin{equation}
\label{ww1}
\gamma_{1}
\leq
\frac{2G}{Tn}
\sum_{t=1}^{T-1}
\eta_t(T-t)
\end{equation}
and
\begin{equation}
\label{ww2}
\begin{aligned}
\gamma_{2}^2
\leq{}
\frac{4G^2}{T}
\left(
\frac{1}{n}-\frac{n+m-1}{mn^2}
\right)
\sum_{t=1}^{T}
\sum_{s=1}^{t-1}
\eta_s^2
+\frac{4G^2(n+m-1)}{Tmn^2}
\sum_{t=1}^{T}
\left(
\sum_{s=1}^{t-1}
\eta_s
\right)^2.
\end{aligned}
\end{equation}
\end{thm}


We plug the above estimates on $\gamma_1,\gamma_2^2$ back into Theorem~\ref{thm1}, and immediately obtain stability bounds for bootstrap SGD.
\begin{cor}[Stability bounds]
\label{cor000}
Under the assumptions of Theorem \ref{thm2}, for every fixed pair
of neighboring datasets $S\sim\widetilde{S}$, the output of bootstrap
SGD satisfies
\begin{equation}
\label{eq2.0}
\mathbb{E}_A
\big[
\|A(S)-A(\widetilde{S})\|_2
\big]
\leq
\frac{2G}{Tn}
\sum_{t=1}^{T-1}\eta_t(T-t)
\end{equation}
and
\begin{equation}
\label{eq2.1}
\begin{aligned}
\mathbb{E}_A
\big[
\|A(S)-A(\widetilde{S})\|_2^2
\big]
&\leq
\frac{4G^2}{BT}
\left(
\frac{1}{n}
-
\frac{n+m-1}{mn^2}
\right)
\sum_{t=1}^{T}
\sum_{s=1}^{t-1}\eta_s^2
\\
&+
\frac{4G^2(n+m-1)}{BTmn^2}
\sum_{t=1}^{T}
\left(
\sum_{s=1}^{t-1}\eta_s
\right)^2
+
\frac{4G^2(B-1)}{BT^2n^2}
\left(
\sum_{t=1}^{T-1}\eta_t(T-t)
\right)^2.
\end{aligned}
\end{equation}
\end{cor}

\begin{rem}
\begin{enumerate}
\item
Stability bounds of the same order have been derived for the specific bootstrap SGD using the last  iteration by \cite{ChristmannLei2025}. Instead, we develop a stability bound for general bootstrap in Theorem~\ref{thm1}, whose application to bootstrap SGD recovers the existing stability bounds. This justifies the effectiveness of our unifying stability analyses for bootstrap with general base methods. Furthermore, the analyses in \cite{ChristmannLei2025} do not consider the convergence of bootstrap SGD, and therefore do not give excess risk bounds. As a comparison, we also derive convergence rates for bootstrap SGD by leveraging the concept of algorithmic stability, which also implies optimal excess risk bounds of order $1/\sqrt{n}$ (Corollary~\ref{cor:bootstrap-smooth-excess}).
\item
For \(m=n\), Eq.~\eqref{ww2} and Jensen's inequality give
\[
\gamma_1
\leq
\frac{2G}{Tn}
\bigg[
\frac{T(n-1)^2}{n}
\sum_{t=1}^{T}
\sum_{s=1}^{t-1}
\eta_s^2
+
T\Bigl(2-\frac1n\Bigr)
\sum_{t=1}^{T}
\Bigl(
\sum_{s=1}^{t-1}
\eta_s
\Bigr)^2
\bigg]^{1/2}.
\]
Jensen's inequality need not be sharp. Nevertheless, for \(n>1\),
the right-hand side is strictly larger than
Eq.~\eqref{ww1}. Thus this first-moment bound is weaker than
Eq.~\eqref{ww1}.
Additionally, suppose that
$
\eta_t\asymp T^{-1/2}
$ and $
T\asymp n.
$
It follows from Eqs.~\eqref{eq2.0} and \eqref{eq2.1} that
$
\epsilon_1
\lesssim
\frac{G}{\sqrt n}
$
and
$
\epsilon_2^2
\lesssim
G^2\big(
\frac1n+\frac1{Bn}
\big).
$
The first part of
Lemma~\ref{lem:stability-generalization} then yields
\[
\mathbb E_{S,A}
\bigl[
F(A(S))-F_S(A(S))
\bigr]
\lesssim
\frac{G^2}{\sqrt n}.
\]
The second part of that lemma gives
\[
\begin{aligned}
\mathbb E_{S,A}
\bigl[
F(A(S))-F_S(A(S))
\bigr]
\lesssim
LG^2
\Big(
\frac1n+\frac1{Bn}
\Big)
+
G
\bigl(
L\mathbb E_{S,A}[F_S(A(S))]
\bigr)^{1/2}
\Big(
\frac1n+\frac1{Bn}
\Big)^{1/2}.
\end{aligned}
\]
If \(\mathbb E_{S,A}[F_S(A(S))]\) is small, the latter bound improves
to the order of
$
\frac{LG^2}{n}
\left(1+\frac1B\right),
$
which is faster than the order \(n^{-1/2}\) obtained from the first
moment and also shows the effect of \(B\).
Although the first-moment bound obtained from Eq.~\eqref{ww2} is weaker
than the direct bound Eq.~\eqref{ww1}, when the loss is smooth,
Eq.~\eqref{ww2} gives a faster generalization gap of order
\(n^{-1}.\)
\end{enumerate}
\end{rem}


We now turn to controlling the optimization errors for bootstrap SGD, which has not been discussed in the literature. We use $a \lesssim b$
to denote that there exists a universal constant $C>0$ such that $a\le Cb$. We denote $a\asymp b$ if $a\lesssim b$ and $b\lesssim a$. 

\begin{thm}[Convergence rates]
\label{optim1}
Let Assumption~\ref{assum:composite} with $r\equiv 0$ hold, and let
bootstrap SGD be as in Definition~\ref{def:bootstrap-sgd} with
constant step size
$
\eta\asymp T^{-1/2}
$,
$
\eta\leq 1/(2L)
$
and $a_t=1$.
If $T\asymp n$, then
\begin{equation}
\label{eq:bootstrap-smooth-opt-rate}
\begin{aligned}
&\mathbb{E}_{S,A}
\bigl[
F_S(A(S))-F_S(\mathbf{w}^*)
\bigr]
\lesssim
\frac{\|\mathbf{w}^*\|_2^2+(1+L)F(\mathbf{w}^*)}{\sqrt n}
+
L^2
\Bigl(1+\frac{n}{m}\Bigr)
\Bigl(
\frac{\|\mathbf{w}^*\|_2^2}{m}
+
\frac{\sqrt n\,F(\mathbf{w}^*)}{m}
\Bigr).
\end{aligned}
\end{equation}
\end{thm}

Combining Corollary~\ref{cor000} and
Lemma~\ref{lem:stability-generalization} gives generalization bounds. Adding them to the optimization bound in Theorem~\ref{optim1}
and taking $m\asymp n$ give the following total excess risk bounds.

\begin{cor}[Excess risk bounds]
\label{cor:bootstrap-smooth-excess}
Let the assumptions of
Theorems~\ref{thm2} and~\ref{optim1} hold, and take
$m\asymp n$.
Then 
\begin{equation}
\label{eq:bootstrap-smooth-excess-l2}
\begin{aligned}
\mathbb{E}_{S,A}
\bigl[
F\bigl(A(S)\bigr)-F(\mathbf{w}^*)
\bigr]
\lesssim &
\frac{
\|\mathbf{w}^*\|_2^2
+
(1+L^2)F(\mathbf{w}^*)
}{
\sqrt n
}
+
\frac{L^2\|\mathbf{w}^*\|_2^2}{n}
+
LG^2
\Bigl(
\frac1n+\frac1{Bn}
\Bigr)
\\
&+
G
\bigl(
LF(\mathbf{w}^*)
\bigr)^{1/2}
\Bigl(
\frac1n+\frac1{Bn}
\Bigr)^{1/2}.
\end{aligned}
\end{equation}
\end{cor}

\begin{rem}
\label{rem:bootstrap-smooth-low-noise}
Corollary~\ref{cor:bootstrap-smooth-excess} gives an excess risk bound of order $1/\sqrt{n}$, which is minimax optimal. To our knowledge, this gives the first excess risk bound for bootstrap SGD. It also shows that increasing the number of bags is beneficial to the generalization.
\end{rem}


 \subsubsection{Strongly Convex Case}

We next turn to strongly convex case with $\mu>0$.
The corresponding bounds on $\gamma_1$ and $\gamma_2$ are given below.

\begin{thm}
\label{thm:regularized-weighted}
Let Assumption~\ref{assum:composite} with $\mu>0$ hold, and let bootstrap  SGD
be as in Definition~\ref{def:bootstrap-sgd} with step sizes
satisfying $\eta_t\leq 1/L$.
Then, for every fixed pair of neighboring datasets
$S\sim\widetilde{S}$, the single-branch perturbation constants
satisfy
\begin{equation}
\label{eq:regularized-gamma1}
\gamma_1
\leq
\frac{2G}{C_Tn}
\sum_{s=1}^{T-1}
\eta_s\omega_{s,T}
\end{equation}
and
\begin{equation}
\label{eq:regularized-gamma2}
\begin{aligned}
\gamma_2^2\leq\;&
\frac{4G^2}{C_T^2}
\bigg(\frac{1}{n}-
\frac{n+m-1}{mn^2}
\bigg)
\sum_{s=1}^{T-1}
\eta_s^2
\omega_{s,T}^2
+
\frac{4G^2(n+m-1)}{C_T^2mn^2}
\bigg(
\sum_{s=1}^{T-1}
\eta_s\omega_{s,T}
\bigg)^2,
\end{aligned}
\end{equation}
where $
C_T
={T(T+2t_0-1)}/{2}
$
and
\begin{equation}
\label{eq:omega-weighted}
\omega_{s,T}
=
\sum_{t=s+1}^T
(t+t_0-1)
\prod_{q=s+1}^{t-1}
\sqrt{1-\mu\eta_q},
\qquad
s=1,\dots,T-1.
\end{equation}
\end{thm}

Substituting the above estimates into Theorem~\ref{thm1} yields the following stability bounds for the strongly convex case.

\begin{cor}[Stability bounds]
\label{cor:regularized-weighted}
Under the assumptions of Theorem
\ref{thm:regularized-weighted}, we have
\begin{equation}
\label{eq:regularized-ensemble-l1}
\mathbb E_A
\left[
\|A(S)-A(\widetilde S)\|_2
\right]
\leq
\frac{2G}{C_Tn}
\sum_{s=1}^{T-1}
\eta_s\omega_{s,T}
\end{equation}
and
\begin{multline}
\label{eq:regularized-ensemble-l2}
\mathbb E_A
\left[
\|A(S)-A(\widetilde S)\|_2^2
\right]
\leq
\frac{4G^2}{BC_T^2}
\left(
\frac{1}{n}
-
\frac{n+m-1}{mn^2}
\right)
\sum_{s=1}^{T-1}
\eta_s^2
\big(
\omega_{s,T}
\big)^2
\\
+
\frac{4G^2(n+m-1)}{BC_T^2mn^2}
\bigg(
\sum_{s=1}^{T-1}
\eta_s\omega_{s,T}
\bigg)^2
+
\frac{4G^2(B-1)}{BC_T^2n^2}
\bigg(
\sum_{s=1}^{T-1}
\eta_s\omega_{s,T}
\bigg)^2,
\end{multline}
where $
C_T
={T(T+2t_0-1)}/{2}
$
and $\omega_{s,T}$ is defined in  Eq.~\eqref{eq:omega-weighted}.
\end{cor}



\begin{rem}
\begin{enumerate}
\item The ensemble bounds
Eqs.~\eqref{eq:regularized-ensemble-l1} and \eqref{eq:regularized-ensemble-l2}
differ from
Eqs.~\eqref{eq2.0} and \eqref{eq2.1}
because the loss is $\mu$-strongly convex.
Each update then contracts by $
\sqrt{1-\mu\eta_t}$.
With the weights $a_t$, a perturbation at step $s$ is aggregated
through $\omega_{s,T}$
rather than through $T-s$.
\item For \(m=n\), Eq.~\eqref{eq:regularized-gamma2} and Jensen's inequality
give
\[
\gamma_1
\leq
\frac{2G}{C_Tn}
\bigg[
\frac{(n-1)^2}{n}
\sum_{s=1}^{T-1}
\eta_s^2
\omega_{s,T}^2
+
\Bigl(2-\frac1n\Bigr)
\bigg(
\sum_{s=1}^{T-1}
\eta_s\omega_{s,T}
\bigg)^2
\bigg]^{1/2}.
\]
For \(n>1\), the right-hand side is strictly larger than
Eq.~\eqref{eq:regularized-gamma1}. Thus this first-moment bound is weaker
than Eq.~\eqref{eq:regularized-gamma1}.
Additionally, take
$
\eta_t=\frac{2}{\mu(t+t_0)},
$ $
T\asymp n,
$
with \(t_0\) independent of \(T\). Lemma~\ref{lem:sum-eta-omega-regularized}
and Eqs.~\eqref{eq:regularized-ensemble-l1}, \eqref{eq:regularized-ensemble-l2}
then yield
$
\epsilon_1
\lesssim
\frac{G}{\mu n}
$
and
$
\epsilon_2^2
\lesssim
\frac{G^2}{\mu^2n^2}
\left(1+\frac1B\right).
$
It can be deduced from Lemma~\ref{lem:stability-generalization} that
\[
\mathbb E_{S,A}
\bigl[
F(A(S))-F_S(A(S))
\bigr]
\lesssim
\frac{G^2}{\mu n}
\]
and
\[
\begin{aligned}
\mathbb E_{S,A}
\bigl[
F(A(S))-F_S(A(S))
\bigr]
\lesssim
\frac{LG^2}{\mu^2n^2}
\Big(1+\frac1B\Big)
+
\frac{G}{\mu n}
\bigl(
L\mathbb E_{S,A}[F_S(A(S))]
\bigr)^{1/2}
\Big(1+\frac1B\Big)^{1/2}.
\end{aligned}
\]
If \(\mathbb E_{S,A}[F_S(A(S))]\) is small, the latter bound improves
to the order of
$
\frac{LG^2}{\mu^2n^2}
\big(1+\frac1B\big),
$
which is of order \(n^{-2}\) and also shows the effect of \(B\).
Hence, although Eq.~\eqref{eq:regularized-gamma2} does not sharpen
Eq.~\eqref{eq:regularized-gamma1}, it still yields a faster generalization
gap under smoothness.
\end{enumerate}
\end{rem}

We next control the optimization error when $\mu>0.$
\begin{thm}[Convergence rates]
\label{optim:bootstrap-regularized}
Let Assumption~\ref{assum:composite} with $\mu>0$ hold, and let bootstrap  SGD
be as in Definition~\ref{def:bootstrap-sgd} with 
$
\eta_t
=
\frac{2}{\mu(t+t_0)},
$
and
$
t_0+1\geq\frac{4L}{\mu}.
$
Assume that $t_0$ is independent of $T$ and that $T\asymp n$.
Then
\begin{equation}
\label{eq:bootstrap-regularized-opt-rate}
\begin{aligned}
&\mathbb{E}_{S,A}
\bigl[
F_S\bigl(A(S)\bigr)-F_S(\mathbf{w}^*)
\bigr]
\lesssim
\frac{\mu t_0^2\|\mathbf{w}^*\|_2^2}{n^2}
+
\frac{LF(\mathbf{w}^*)}{\mu n}
+
\frac{G^2}{\mu m}.
\end{aligned}
\end{equation}
\end{thm}

Combining the stability bound with
\eqref{eq:bootstrap-regularized-opt-rate}
gives the following excess risk bounds.

\begin{cor}[Excess risk bounds]
\label{cor:bootstrap-regularized-excess}
Let the assumptions of
Theorems~\ref{thm:regularized-weighted}
and~\ref{optim:bootstrap-regularized} hold, and take
$m\asymp n$.
Then
\begin{equation}
\label{eq:bootstrap-regularized-excess-l2}
\begin{aligned}
\mathbb{E}_{S,A}
\bigl[
F\bigl(A(S)\bigr)-F(\mathbf{w}^*)
\bigr]
\lesssim\;&
\frac{\mu t_0^2\|\mathbf{w}^*\|_2^2}{n^2}
+
\frac{LF(\mathbf{w}^*)+G^2}{\mu n}
\\&
+
\frac{LG^2}{\mu^2n^2}
\Big(1+\frac1B\Big)
+
\frac{G\bigl(LF(\mathbf{w}^*)\bigr)^{1/2}}{\mu n}
\Big(1+\frac1B\Big)^{1/2}.
\end{aligned}
\end{equation}
\end{cor}

\begin{rem}
Corollary~\ref{cor:bootstrap-regularized-excess} gives an excess risk bound of order $1/(n\mu)$, which is also minimax optimal.
For standard SGD, a generalization gap of this order is known in the
strongly convex case \cite{Hardt2016}, and risk bounds of order
$1/(n\mu)$ are obtained by combining stability with an optimization
estimate \cite{LeiYing2020}. Our analyses show that bootstrap SGD attain similar rates. Note we consider loss function of a structure $f=g+r$ and the risk bounds only involve the Lipschitzness of $g$ since the regularizer $r$ is data-independent. As a comparison, the discussions in \cite{Hardt2016,LeiYing2020} impose a Lipschitzness assumption on $f$. Generally, a loss function cannot be simultaneously strongly convex and Lipschitz if $\mathcal{W}$ is unbounded~\cite{fan2024high}. Therefore, the analyses in \cite{Hardt2016,LeiYing2020}  requires a projection onto a bounded domain at each iteration, which is removed in our analyses.   
\end{rem}


\subsection{Bootstrap Local SGD}

We next study bootstrap  local SGD, which is an efficient method to improve the communication efficiency in distributed learning.
Recall that $B$ is the number of bootstrap branches and $m$ is the
size of each bootstrap sample. Let $M$ denote the number of local
machines, $R$ the number of communication rounds, and $K$ the number
of local updates performed by each machine in one communication
round. As in the preceding subsection, we treat the convex smooth and
regularized strongly convex settings separately.


\begin{defi}[Bootstrap Local SGD]
\label{def:bootstrap-local-sgd}
For every branch $b\in[B]$, independently draw
\[
i_{b,1},\ldots,i_{b,m}
\overset{\mathrm{i.i.d.}}{\sim}
\operatorname{Unif}[n]
\]
and set
$S_b
=
\bigl(
\mathbf{z}_{i_{b,1}},
\ldots,
\mathbf{z}_{i_{b,m}}
\bigr)$.
All $M$ machines in the branch share the same bag $S_b$.
Initialize $\mathbf{v}_1^{(b)}=\boldsymbol{0}$.
At communication round $r\in[R]$, every machine $u\in[M]$ starts
from
$\mathbf{w}_{u,r,1}^{(b)}=\mathbf{v}_r^{(b)}$
and, for $t\in[K]$, draws
$j_{b,u,r,t}\sim\operatorname{Unif}[m]$
independently and updates
\[
\mathbf{w}_{u,r,t+1}^{(b)}
=
\mathbf{w}_{u,r,t}^{(b)}
-
\eta_{r,t}
\nabla f
\bigl(
\mathbf{w}_{u,r,t}^{(b)};
\mathbf{z}_{i_{b,j_{b,u,r,t}}}
\bigr).
\]
After every $K$ local updates, the machines communicate and form a consensus model
\[
\mathbf{v}_{r+1}^{(b)}
=
\frac1M
\sum_{u=1}^M
\mathbf{w}_{u,r,K+1}^{(b)}.
\]
For $r=1,\ldots,R-1$, the consensus model
$\mathbf{v}_{r+1}^{(b)}$ is used as the common initialization for
all machines in the next communication round:
$
\mathbf{w}_{u,r+1,1}^{(b)}
=
\mathbf{v}_{r+1}^{(b)},
$ $
u\in[M].
$
Thus, $\mathbf{v}_r^{(b)}$ and $\mathbf{v}_{r+1}^{(b)}$ denote,
respectively, the incoming and outgoing consensus models of
communication round $r$.
Given positive weights $\{a_{r,t}:r\in[R],\,t\in[K]\}$ and
$C_{R,K}=\sum_{r=1}^R\sum_{t=1}^K a_{r,t}$, the output of branch
$b$ and the ensemble estimator are
\[
A(S_{I_b})
=
\frac1{MC_{R,K}}
\sum_{u=1}^M
\sum_{r=1}^R
\sum_{t=1}^K
a_{r,t}
\mathbf{w}_{u,r,t}^{(b)},
\qquad
A(S)
=
\frac1B
\sum_{b=1}^B
A(S_{I_b}).
\]
Under Assumption~\ref{assum:composite} with $r\equiv 0$ we take $a_{r,t}=1$,
hence $C_{R,K}=RK$. Under Assumption~\ref{assum:composite} with $\mu>0$ we
take
$a_{r,t}=(r-1)K+t+t_0$
for some $t_0\geq 1$, hence
$C_{R,K}=RK\bigl(RK+2t_0+1\bigr)/2$.
\end{defi}

\subsubsection{Convex Smooth Case}

We first analyze bootstrap  local SGD under
Assumption~\ref{assum:composite} with $r\equiv 0$.
Let
\[
N_{r,t}=K(R-r)+K-t
\]
denote the number of remaining local updates after round \(r\) and
local step \(t\).

\begin{thm}
\label{thm:bootstrap-local-smooth}
Let Assumption~\ref{assum:composite} with $r\equiv 0$ hold, and let bootstrap
local SGD be as in Definition~\ref{def:bootstrap-local-sgd} with
step sizes satisfying $0<\eta_{r,t}\leq 2/L$.
Then, for every fixed pair of neighboring datasets
$S\sim\widetilde{S}$, the single-branch perturbation constants
satisfy
\begin{equation}
\label{eq:local-gamma1}
\gamma_1
\leq
\frac{2G}{RKn}
\sum_{r=1}^R
\sum_{t=1}^K
\eta_{r,t}N_{r,t}
\end{equation}
and
\begin{equation}
\label{eq:local-gamma2}
\begin{aligned}
\gamma_2^2
\leq\;&
\frac{4G^2}{R^2K^2M}
\bigg(
\frac1n-\frac{n+m-1}{mn^2}
\bigg)
\sum_{r=1}^R
\sum_{t=1}^K
\eta_{r,t}^2N_{r,t}^2
+
\frac{4G^2(n+m-1)}{R^2K^2mn^2}
\bigg(
\sum_{r=1}^R
\sum_{t=1}^K
\eta_{r,t}N_{r,t}
\bigg)^2.
\end{aligned}
\end{equation}
\end{thm}


Theorem~\ref{thm:bootstrap-local-smooth} and
Eqs.~\eqref{eq1.5}, \eqref{eq1.6}
give the following ensemble stability bounds.

\begin{cor}
[Stability bounds]
\label{cor:bootstrap-local-ensemble}
Under the assumptions of
Theorem~\ref{thm:bootstrap-local-smooth}, we have
\begin{equation}
\begin{aligned}
&\mathbb E_A
\left[
\|A(S)-A(\widetilde S)\|_2
\right]
\leq
\frac{2G}{RKn}
\sum_{r=1}^R
\sum_{t=1}^K
\eta_{r,t}N_{r,t}
\end{aligned}
\end{equation}
and
\begin{multline}
\mathbb E_A
\left[
\|A(S)-A(\widetilde S)\|_2^2
\right]
\leq
\frac{4G^2}{BR^2K^2M}
\bigg(
\frac1n-\frac{n+m-1}{mn^2}
\bigg)
\sum_{r=1}^R
\sum_{t=1}^K
\eta_{r,t}^2N_{r,t}^2
\\
+
\frac{4G^2(n+m-1)}{BR^2K^2mn^2}
\bigg(
\sum_{r=1}^R
\sum_{t=1}^K
\eta_{r,t}N_{r,t}
\bigg)^2
+
\frac{4G^2(B-1)}{BR^2K^2n^2}
\bigg(
\sum_{r=1}^R
\sum_{t=1}^K
\eta_{r,t}N_{r,t}
\bigg)^2.
\end{multline}
\end{cor}

\begin{rem}
For \(m=n\), Eq.~\eqref{eq:local-gamma2} and Jensen's inequality give
\[
\gamma_1
\leq
\frac{2G}{RKn}
\bigg[
\frac{(n-1)^2}{Mn}
\sum_{r=1}^R
\sum_{t=1}^K
\eta_{r,t}^2 N_{r,t}^2
+
\Bigl(2-\frac1n\Bigr)
\bigg(
\sum_{r=1}^R
\sum_{t=1}^K
\eta_{r,t}N_{r,t}
\bigg)^2
\bigg]^{1/2}.
\]
For \(n>1\), the right-hand side is strictly larger than
Eq.~\eqref{eq:local-gamma1}. Thus this first-moment bound is weaker than
Eq.~\eqref{eq:local-gamma1}.
Additionally, suppose that
$
\eta_{r,t}\equiv\eta\asymp{M}/{\sqrt n}
$ $
RK\asymp n/M.
$ 
Corollary~\ref{cor:bootstrap-local-ensemble} then implies that
$
\epsilon_1
\lesssim
\frac{G}{\sqrt n}
$
and
$
\epsilon_2^2
\lesssim
G^2
\big(
\frac1n+\frac1{Bn}
\big).
$
Lemma~\ref{lem:stability-generalization} then yields
\[
\mathbb E_{S,A}
\bigl[
F(A(S))-F_S(A(S))
\bigr]
\lesssim
\frac{G^2}{\sqrt n}
\]
and
\[
\begin{aligned}
\mathbb E_{S,A}
\bigl[
F(A(S))-F_S(A(S))
\bigr]
\lesssim
LG^2
\Big(
\frac1n+\frac1{Bn}
\Big)
+
G
\bigl(
L\mathbb E_{S,A}[F_S(A(S))]
\bigr)^{1/2}
\Big(
\frac1n+\frac1{Bn}
\Big)^{1/2}.
\end{aligned}
\]
If \(\mathbb E_{S,A}[F_S(A(S))]\) is small, the latter bound improves
to the order of
$
\frac{LG^2}{n}
\big(1+\frac1B\big),
$
which is of order \(n^{-1}\) and also shows the effect of \(B\).
Hence, although Eq.~\eqref{eq:local-gamma2} does not sharpen
Eq.~\eqref{eq:local-gamma1}, it still yields a faster generalization
gap under smoothness.
\end{rem}

We next estimate the optimization error for bootstrap local SGD in the convex smooth case.

\begin{thm}[Convergence rates]
\label{optim:bootstrap-local-smooth}
Let Assumption~\ref{assum:composite} with $r\equiv 0$ hold, and let bootstrap
local SGD be as in Definition~\ref{def:bootstrap-local-sgd} with
constant step size
$
\eta\asymp M/\sqrt n,
$
$
\eta\leq 1/(4L).
$
Take $RK\asymp n/M$, and assume
$
M\lesssim \sqrt n,
$ $
(K-1)M^2\lesssim\sqrt n.
$
Then
\begin{equation}
\label{eq:bootstrap-local-opt-rate}
\begin{aligned}
&\mathbb{E}_{S,A}
\bigl[
F_S\bigl(A(S)\bigr)-F_S(\mathbf{w}^*)
\bigr]
\lesssim
\frac{\|\mathbf{w}^*\|_2^2+(1+L)G^2+F(\mathbf{w}^*)}{\sqrt n}
+
LG^2\sqrt n
\Bigl(
\frac1m+\frac n{m^2}
\Bigr).
\end{aligned}
\end{equation}
\end{thm}


We then combine the above generalization and convergence analyses together to derive the following excess risk bounds.

\begin{cor}[Excess risk bounds]
\label{cor:bootstrap-local-smooth-excess}
Let the assumptions of
Theorems~\ref{thm:bootstrap-local-smooth}
and~\ref{optim:bootstrap-local-smooth} hold, and take
$m\asymp n$.
Then
\begin{equation}
\label{eq:bootstrap-local-smooth-excess-l2}
\begin{aligned}
\mathbb{E}_{S,A}
\bigl[
F\bigl(A(S)\bigr)-F(\mathbf{w}^*)
\bigr]
&\lesssim
\frac{\|\mathbf{w}^*\|_2^2+F(\mathbf{w}^*)+(1+L)G^2}{\sqrt n}
+
LG^2
\Bigl(\frac1n+\frac1{Bn}\Bigr)
\\
&\quad+
G
\bigl(LF(\mathbf{w}^*)\bigr)^{1/2}
\Bigl(\frac1n+\frac1{Bn}\Bigr)^{1/2}.
\end{aligned}
\end{equation}
\end{cor}

\begin{rem}
The bound in Eq.~\eqref{eq:bootstrap-local-smooth-excess-l2}
is of order $1/\sqrt{n}$, matching
Eq.~\eqref{eq:bootstrap-smooth-excess-l2} for bootstrap SGD.
The difference is computational: bootstrap SGD uses $T\asymp n$
gradient steps on one machine, whereas bootstrap local SGD uses
$RK\asymp n/M$ local steps per machine when $m\asymp n$.
Thus the number of gradient evaluations per machine is reduced by a
factor of $M$, while the risk bound remains of order $1/\sqrt{n}$.
The restriction $(K-1)M^2\lesssim\sqrt n$ keeps the dispersion term
$L(K-1)\eta^2G^2$ of order at most $1/\sqrt{n}$.
The restriction $M\lesssim\sqrt n$, together with a sufficiently small
constant in $\eta\asymp M/\sqrt n$, ensures $\eta\leq 1/(4L)$.
\end{rem}

\subsubsection{Strongly Convex Case}

We then study bootstrap  local SGD under Assumption~\ref{assum:composite} with $\mu>0$.
The algorithm and its output are as in
Definition~\ref{def:bootstrap-local-sgd}.
For every $(r,t)\in[R]\times[K]$, write
\[
\eta_{r,t}
=
\frac{4}{
\mu\bigl((r-1)K+t+t_0\bigr)
}.
\]
For
$(r'-1)K+t'>(r-1)K+t$,
define
\[
\chi_{(r,t),(r',t')}^{\mathrm{local}}
=
\prod_{q=(r-1)K+t+1}^{(r'-1)K+t'-1}
\sqrt{1-\frac{4}{q+t_0}},
\]
where an empty product equals one, and
\begin{equation}
\label{eqlacalaa}
\begin{aligned}
\Omega_{r,t}^{\mathrm{local}}
=\;&
\sum_{t'=t+1}^K
a_{r,t'}
\chi_{(r,t),(r,t')}^{\mathrm{local}}
+
\sum_{r'=r+1}^R
\sum_{t'=1}^K
a_{r',t'}
\chi_{(r,t),(r',t')}^{\mathrm{local}}.
\end{aligned}
\end{equation}

\begin{thm}
\label{thm:regularized-bootstrap-local}
Let Assumption~\ref{assum:composite} with $\mu>0$ hold, and let bootstrap
local SGD be as in Definition~\ref{def:bootstrap-local-sgd} with
the step sizes above and
$t_0\geq 1$,
$t_0+1\geq 4L/\mu$.
Then $\eta_{r,t}\leq 1/L$ for every $(r,t)$.
For every fixed pair of neighboring datasets
$S\sim\widetilde{S}$, the single-branch perturbation constants
satisfy
\begin{equation}
\label{eq:regularized-local-gamma1}
\gamma_1
\leq
\frac{2G}{C_{R,K}n}
\sum_{r=1}^R
\sum_{t=1}^K
\eta_{r,t}
\Omega_{r,t}^{\mathrm{local}}
\end{equation}
and
\begin{equation}
\label{eq:regularized-local-gamma2}
\begin{aligned}
\gamma_2^2
\leq\;&
\frac{4G^2}{MC_{R,K}^2}
\bigg(
\frac1n-\frac{n+m-1}{mn^2}
\bigg)
\sum_{r=1}^R
\sum_{t=1}^K
\eta_{r,t}^2
\left(
\Omega_{r,t}^{\mathrm{local}}
\right)^2
+
\frac{4G^2(n+m-1)}{C_{R,K}^2mn^2}
\bigg(
\sum_{r=1}^R
\sum_{t=1}^K
\eta_{r,t}
\Omega_{r,t}^{\mathrm{local}}
\bigg)^2,
\end{aligned}
\end{equation}
where $C_{R,K}=RK\bigl(RK+2t_0+1\bigr)/2$ and $\Omega_{r,t}^{\mathrm{local}}$ is defined in  Eq.~\eqref{eqlacalaa}.
\end{thm}


By Theorem~\ref{thm:regularized-bootstrap-local} and
Eqs.~\eqref{eq1.5}--\eqref{eq1.6},
the ensemble satisfies the following stability bounds.

\begin{cor}[Stability bounds]
\label{cor:regularized-bootstrap-local}
Under the assumptions of
Theorem~\ref{thm:regularized-bootstrap-local}, we have
\begin{equation}
\label{eq:regularized-local-ensemble-l1}
\mathbb E_A
\left[
\|A(S)-A(\widetilde S)\|_2
\right]
\leq
\frac{2G}{C_{R,K}n}
\sum_{r=1}^R
\sum_{t=1}^K
\eta_{r,t}
\Omega_{r,t}^{\mathrm{local}}
\end{equation}
and
\begin{multline}
\label{eq:regularized-local-ensemble-l2}
\mathbb E_A
\left[
\|A(S)-A(\widetilde S)\|_2^2
\right]
\leq
\frac{4G^2}{BMC_{R,K}^2}
\bigg(
\frac1n-\frac{n+m-1}{mn^2}
\bigg)
\sum_{r=1}^R
\sum_{t=1}^K
\eta_{r,t}^2
\left(
\Omega_{r,t}^{\mathrm{local}}
\right)^2
\\
+
\frac{4G^2(n+m-1)}{BC_{R,K}^2mn^2}
\bigg(
\sum_{r=1}^R
\sum_{t=1}^K
\eta_{r,t}
\Omega_{r,t}^{\mathrm{local}}
\bigg)^2+
\frac{4G^2(B-1)}{BC_{R,K}^2n^2}
\bigg(
\sum_{r=1}^R
\sum_{t=1}^K
\eta_{r,t}
\Omega_{r,t}^{\mathrm{local}}
\bigg)^2,
\end{multline}
where $C_{R,K}=RK\bigl(RK+2t_0+1\bigr)/2$ and $\Omega_{r,t}^{\mathrm{local}}$ is defined in  Eq.~\eqref{eqlacalaa}.
\end{cor}

\begin{rem}
For \(m=n\), Eq.~\eqref{eq:regularized-local-gamma2} and Jensen's inequality
give
\[
\gamma_1
\leq
\frac{2G}{C_{R,K}n}
\bigg[
\frac{(n-1)^2}{Mn}
\sum_{r=1}^R
\sum_{t=1}^K
\eta_{r,t}^2
\bigl(\Omega_{r,t}^{\mathrm{local}}\bigr)^2
+
\Bigl(2-\frac1n\Bigr)
\bigg(
\sum_{r=1}^R
\sum_{t=1}^K
\eta_{r,t}
\Omega_{r,t}^{\mathrm{local}}
\bigg)^2
\bigg]^{1/2}.
\]
For \(n>1\), the right-hand side is strictly larger than
Eq.~\eqref{eq:regularized-local-gamma1}. Thus this first-moment bound is
weaker than Eq.~\eqref{eq:regularized-local-gamma1}.
Additionally, take
$
\eta_{r,t}
=
\frac{4}{\mu((r-1)K+t+t_0)},
$ $
t_0\geq 1,
$ $
t_0+1\geq\frac{4L}{\mu},
$
with \(t_0\) independent of \(RK\), and
$
MKR\asymp n.
$
Lemma~\ref{lem:sum-eta-Omega-local} and
Eqs.~\eqref{eq:regularized-local-ensemble-l1}, \eqref{eq:regularized-local-ensemble-l2}
then yield
$
\epsilon_1
\lesssim
\frac{G}{\mu n}
$
and
$
\epsilon_2^2
\lesssim
\frac{G^2}{\mu^2n^2}
\left(1+\frac1B\right).
$
It follows from Lemma~\ref{lem:stability-generalization} that
\[
\mathbb E_{S,A}
\bigl[
F(A(S))-F_S(A(S))
\bigr]
\lesssim
\frac{G^2}{\mu n}
\]
and
\[
\begin{aligned}
\mathbb E_{S,A}
\bigl[
F(A(S))-F_S(A(S))
\bigr]
\lesssim
\frac{LG^2}{\mu^2n^2}
\Big(1+\frac1B\Big)
+
\frac{G}{\mu n}
\bigl(
L\mathbb E_{S,A}[F_S(A(S))]
\bigr)^{1/2}
\Big(1+\frac1B\Big)^{1/2}.
\end{aligned}
\]
If \(\mathbb E_{S,A}[F_S(A(S))]\) is small, the latter bound improves
to the order of
$
\frac{LG^2}{\mu^2n^2}
\big(1+\frac1B\big),
$
which is of order \(n^{-2}\) and also shows the effect of \(B\).
Hence, although Eq.~\eqref{eq:regularized-local-gamma2} does not sharpen
Eq.~\eqref{eq:regularized-local-gamma1}, it still yields a faster
generalization gap under smoothness.
\end{rem}

We now present a bound on the optimization error of bootstrap local SGD when $\mu>0$.

\begin{thm}[Convergence rates]
\label{optim:bootstrap-local-regularized}
Let Assumption~\ref{assum:composite} with $\mu>0$ hold, and let
bootstrap local SGD be as in
Definition~\ref{def:bootstrap-local-sgd} with
$
\eta_{r,t}
=
\frac{4}{\mu((r-1)K+t+t_0)},
$ $
t_0\geq 1,
$ $
t_0+1\geq {4L}/{\mu}.
$
Then $\eta_{r,t}\leq 1/L$ for every $(r,t)$.
Assume that $t_0$ is independent of $RK$, and take
$MKR\asymp n$
and
$
M
\lesssim
G\sqrt{{\mu n}/{(LK)}}.
$
Then
\begin{equation}
\label{eq:bootstrap-local-regularized-opt-rate}
\begin{aligned}
&\mathbb{E}_{S,A}
\bigl[
F_S\bigl(A(S)\bigr)-F_S(\mathbf{w}^*)
\bigr]
\lesssim
\frac{G^2\log(RK)}{\mu n}
+
\frac{G^2}{\mu m}.
\end{aligned}
\end{equation}
\end{thm}

Combining the ensemble stability bounds, the optimization estimate,
and Eq.~\eqref{eq:excess-risk-decomp-expect} give the following total
error bounds.

\begin{cor}[Excess risk bounds]
\label{cor:bootstrap-local-regularized-excess}
Let assumptions of
Theorems~\ref{thm:regularized-bootstrap-local}
and~\ref{optim:bootstrap-local-regularized} hold, and take
$m\asymp n$.
Then
\begin{equation}
\label{eq:bootstrap-local-regularized-excess-l2}
\begin{aligned}
\mathbb{E}_{S,A}
\left[
F\bigl(A(S)\bigr)-F(\mathbf{w}^*)
\right]
\lesssim\;&
\frac{
G^2\log(RK)
}{\mu n}
+
\frac{LG^2}{\mu^2n^2}
\Big(1+\frac1B\Big)
+
\frac{G\bigl(LF(\mathbf{w}^*)\bigr)^{1/2}}{\mu n}
\Big(1+\frac1B\Big)^{1/2}.
\end{aligned}
\end{equation}
\end{cor}

\begin{rem}
The bound in Eq.~\eqref{eq:bootstrap-local-regularized-excess-l2}
is of order $\log(RK)/(\mu n)$.
The corresponding bound for bootstrap SGD is of order $1/(\mu n)$.
Taking $MKR\asymp n$ and $m\asymp n$, each machine performs
$RK\asymp n/M$ local updates, and the number of communication rounds
is $R\asymp n/(MK)$.
The number of local updates per machine is therefore reduced by a
factor of $M$, while the excess risk order remains
$\log(RK)/(\mu n)$.
\end{rem}


\subsection{Bootstrap ERM}


Finally, we turn to bootstrap  ERM. Each branch minimizes the empirical
risk over its bootstrap sample, and the branch minimizers are averaged to
form the ensemble output.


\begin{defi}[Bootstrap ERM]
\label{def:bootstrap-erm}
Let $S_b$ be the $b$-th bootstrap sample of size $m$. The output of the $b$-th branch is an empirical risk minimizer
\[
A(S_{I_b})
\in
\arg\min_{\mathbf{w}\in\mathcal{W}}\Big\{
F_{S_b}(\mathbf{w}):=\frac1m\sum_{j=1}^mf(\mathbf{w};\mathbf{z}_{i_{b,j}})\Big\},
\]
and the bootstrap  ERM estimator is
$A(S)
=
\frac1B\sum_{b=1}^BA(S_{I_b}).$
\end{defi}

We analyze bootstrap  ERM under Assumption~\ref{assum:composite} with $\mu>0$. In this setting,
$F_{S_b}(\mathbf{w})=\frac1m\sum_{j=1}^mg(\mathbf{w};\mathbf{z}_{i_{b,j}})+r(\mathbf{w}),$
and the strong convexity of $F_{S_b}$ ensures that
$A(S_{I_b})$ is unique.
We first bound the perturbation of a single bootstrap  ERM branch on
neighboring datasets.

\begin{thm}
\label{thm:bootstrap-erm-stability}
Let Assumption~\ref{assum:composite} with $\mu>0$ hold, and let bootstrap  ERM be as in Definition~\ref{def:bootstrap-erm}. Then, for every fixed pair of neighboring datasets
$S\sim\widetilde{S}$, the single-branch perturbation constants satisfy
\begin{equation}
\label{eq:erm-gamma1}
\gamma_1
\leq
\frac{4G}{n\mu}
\end{equation}
and
\begin{equation}
\label{eq:erm-gamma2}
\gamma_2^2
\leq
\frac{16G^2(n+m-1)}{m\mu^2n^2}.
\end{equation}
\end{thm}

Combining
Eqs.~\eqref{eq:erm-gamma1} and \eqref{eq:erm-gamma2}
with
Eqs.~\eqref{eq1.5} and \eqref{eq1.6}
produces the ensemble bounds below.

\begin{cor}[Stability bounds]
\label{cor:bootstrap-erm-ensemble-stability}
Under the assumptions of Theorem~\ref{thm:bootstrap-erm-stability},
we get
\begin{equation}
\label{eq:erm-ensemble-l1}
\mathbb E_A
\bigl[
\|A(S)-A(\widetilde S)\|_2
\bigr]
\leq
\frac{4G}{n\mu}
\end{equation}
and
\begin{equation}
\label{eq:erm-ensemble-l2}
\begin{aligned}
\mathbb E_A
\bigl[
\|A(S)-A(\widetilde S)\|_2^2
\bigr]
&\leq
\frac{16G^2(n+m-1)}{Bm\mu^2n^2}
+
\frac{16G^2(B-1)}{Bn^2\mu^2}.
\end{aligned}
\end{equation}
\end{cor}

\begin{rem}
We compare the direct first-moment bound
Eq.~\eqref{eq:erm-gamma1} with the alternative bound implied by the
second-moment estimate Eq.~\eqref{eq:erm-gamma2}.
Jensen's inequality
need not be sharp. It nevertheless gives
$
\gamma_1
\leq
(\gamma_2^2)^{1/2}
\leq
\frac{4G}{\mu n}
\big(\frac{n+m-1}{m}\big)^{1/2}.
$
Hence, for all \(m\in\mathbb N\) and all \(n>1\), this bound is larger
than \(4G/(n\mu)\). The direct first-moment bound
Eq.~\eqref{eq:erm-gamma1} is therefore sharper.
Additionally, take \(m\asymp n\). Then
Eqs.~\eqref{eq:erm-ensemble-l1} and \eqref{eq:erm-ensemble-l2} yield
$
\epsilon_1
\lesssim
\frac{G}{\mu n}
$
and
$
\epsilon_2^2
\lesssim
\frac{G^2}{\mu^2n^2}
\left(1+\frac1B\right).
$
It follows from Lemma~\ref{lem:stability-generalization} that
\[
\mathbb E_{S,A}
\bigl[
F(A(S))-F_S(A(S))
\bigr]
\lesssim
\frac{G^2}{\mu n}
\]
and
\[
\begin{aligned}
\mathbb E_{S,A}
\bigl[
F(A(S))-F_S(A(S))
\bigr]
\lesssim
\frac{LG^2}{\mu^2n^2}
\Big(1+\frac1B\Big)
+
\frac{G}{\mu n}
\bigl(
L\mathbb E_{S,A}[F_S(A(S))]
\bigr)^{1/2}
\left(1+\frac1B\right)^{1/2}.
\end{aligned}
\]
If \(\mathbb E_{S,A}[F_S(A(S))]\) is small, the latter bound improves
to the order of
$
\frac{LG^2}{\mu^2n^2}
\Big(1+\frac1B\Big),
$
which is of order \(n^{-2}\) and also shows the effect of \(B\).
Hence, although Eq.~\eqref{eq:erm-gamma2} does not sharpen
Eq.~\eqref{eq:erm-gamma1}, it still yields a faster generalization
gap under smoothness.
\end{rem}


Each branch is an exact minimizer of $F_{S_b}$, which yields a closed-form bound on the optimization error.

\begin{thm}[Convergence rates]
\label{optim:bootstrap-erm}
Let Assumption~\ref{assum:composite} with $\mu>0$ hold, and let bootstrap  ERM
be as in Definition~\ref{def:bootstrap-erm}.
Then
\begin{equation}
\label{eq:bootstrap-erm-opt-rate}
\mathbb{E}_{S,A}
\bigl[
F_S\bigl(A(S)\bigr)-F_S(\mathbf{w}^*)
\bigr]
\leq
\frac{4G^2}{m\mu}.
\end{equation}
\end{thm}

\begin{rem}
The bound in \eqref{eq:bootstrap-erm-opt-rate} depends on \(m\), but
not directly on \(n\). By the decomposition
\eqref{eq:bootstrap-opt-decomp-expect}, the remaining term is the
discrepancy between \(F_S\) and \(F_{S_b}\). Interpreting \(F_S\) as
the population risk and \(F_{S_b}\) as the empirical risk on a sample
of size \(m\), this gap is of order \(G^2/(m\mu)\). 
\end{rem}



The excess risk follows from the above generalization, convergence analyses and
\eqref{eq:excess-risk-decomp-expect}
by taking $m\asymp n$.
\begin{cor}[Excess risk bounds]
\label{cor:bootstrap-erm-excess}
Let the assumptions of
Theorems~\ref{thm:bootstrap-erm-stability}
and~\ref{optim:bootstrap-erm} hold, and take
$m\asymp n$.
Then
\begin{equation}
\label{eq:bootstrap-erm-excess-l2}
\begin{aligned}
\mathbb{E}_{S,A}
\left[
F\bigl(A(S)\bigr)-F(\mathbf{w}^*)
\right]
\lesssim\;&
\frac{G^2}{\mu n}
+
\frac{LG^2}{\mu^2n^2}
\Big(1+\frac1B\Big)
+
\frac{G}{\mu n}
\bigl(LF(\mathbf{w}^*)\bigr)^{1/2}
\Big(1+\frac1B\Big)^{1/2}.
\end{aligned}
\end{equation}
\end{cor}

The expected excess risk bound~\eqref{eq:bootstrap-erm-excess-l2} is of order $1/n$, which matches the order of standard ERM on the original sample~\cite{Bousquet2002,ShalevShwartz2010,Klochkov2021}.

\section{Numerical experiments}
\label{sec:numerics}

\begin{figure}[p]
\centering
\includegraphics[width=\textwidth]{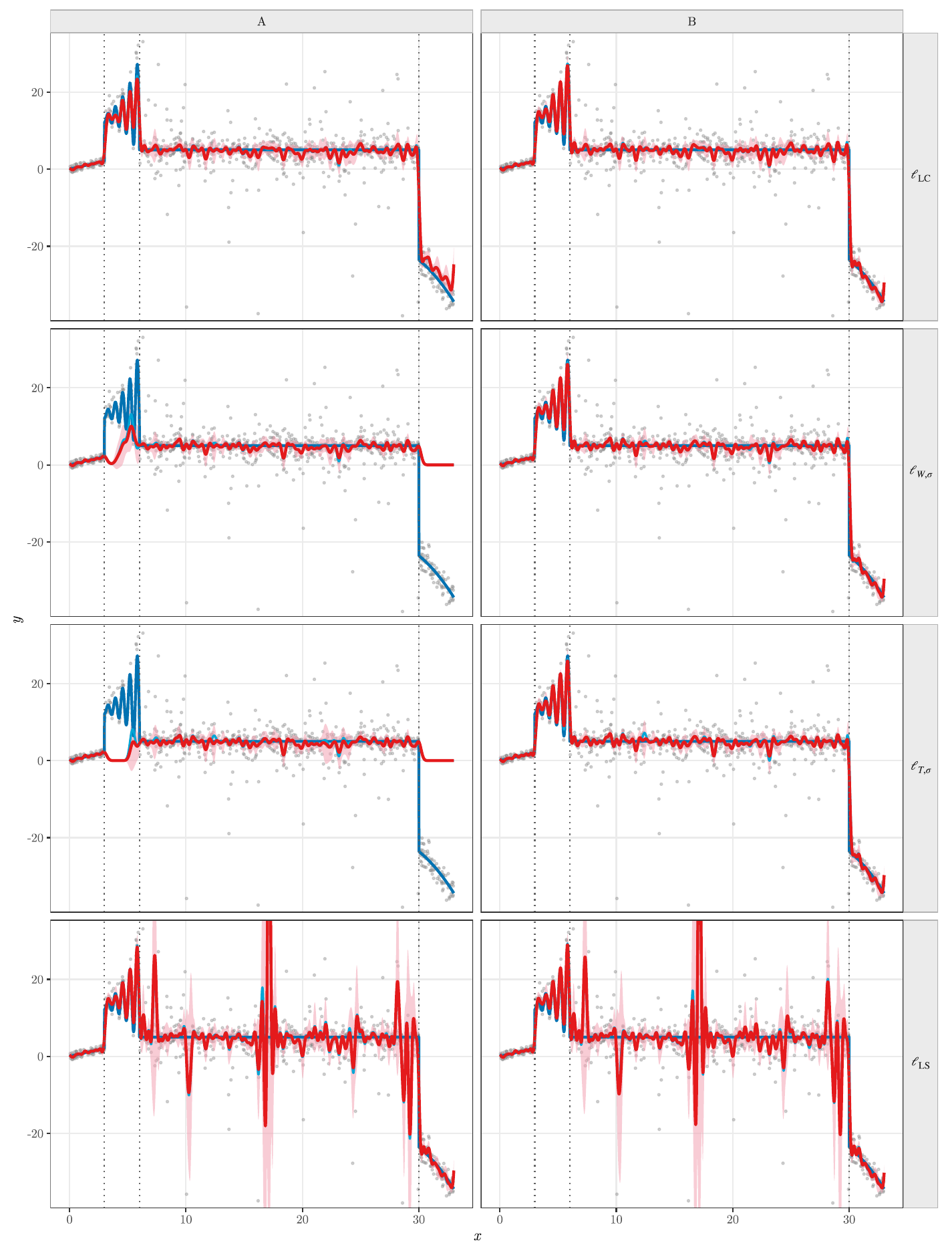}
\caption{Bootstrap SGD on the heterogeneous-noise example.
Columns are (A) the origin and (B) the common warm start; rows correspond
to $\ell_{\mathrm{LC}}$, $\ell_{\mathrm{W},\sigma}$,
$\ell_{\mathrm{T},\sigma}$ and $\ell_{\mathrm{LS}}$.
Grey points are training observations, blue is \(f\), cyan is SGD fitted on the original sample, red is the bootstrap average, and the pink band
is that mean plus or minus two pointwise branch standard deviations.
Here \(B=101\), \(n=m=1000\) and \(T=50n\).
The vertical axis is restricted to $[-36,32]$ for readability. In the
plotted sample, $\min_i y_i\approx-149$, $\max_i y_i\approx484$, and
$1.5\%$ of the responses lie outside this range.
 Of course all computations were done using the full data set without
eliminating the extremes.
Since bootstrap sampling is with replacement, an extreme observation may occur multiple
times in a bag, with a maximum multiplicity of six in this example.
}
\label{fig:bootstrap-sgd-averaged1}
\end{figure}

The preceding sections rely on convexity, smoothness and Lipschitz
continuity of the data-dependent part of the loss. This section
examines which of these conditions matters in practice.
We use the data-generating process of Christmann and
Lei~\cite{ChristmannLei2025}. With sample size \(n=1000\), the inputs
\(x_i\) are drawn independently from the uniform distribution on
\([0,33]\). The responses follow \(y_i=f(x_i)+\varepsilon_i\), where
\(f\) is the piecewise target, i.e. the Bayes function,
\begin{equation}
f(x)=
\begin{cases}
0.7x, & \text{if }x\in[0,3],\\
10+x+\tfrac{1}{100}\sin(10x)\,x^4, & \text{if }x\in(3,6],\\
5, & \text{if }x\in(6,30],\\
-20-0.4(x-27)^2, & \text{if }x\in(30,33],
\end{cases}
\end{equation}
and the errors are independent with
\begin{equation}
\varepsilon(x)\sim
\begin{cases}
\mathrm{Unif}(-1,1), & \text{if } x\in[0,3],\\
\mathrm{Exp}(0.5)-\mathrm{median}(\mathrm{Exp}(0.5)), & \text{if }x\in(3,6],\\
\mathrm{Cauchy}(0,1), & \text{if }x\in(6,30],\\
N(0,4), & \text{if }x\in(30,33].
\end{cases}
\end{equation}
The target \(f\) is discontinuous and does not lie in the Gaussian RKHS.
Across the four intervals  the conditional distributions of the output $Y_i$ given
the input value $X_i=x_i$ are uniform (symmetric, compact support),
exponential (skewed
with median zero), Cauchy (heavy-tailed, symmetric, expectation does \emph{not} exist), and Gaussian (symmetric, thin tails).
The Cauchy part is the heavy-tailed regime in which an unbounded gradient is
exposed.
We take \(r\equiv 0\) and run bootstrap SGD as in
Definition~\ref{def:bootstrap-sgd}.
Bootstrap samples have size \(m=n\), and we take \(B=101\) branches
with \(T=50n\) iterations per branch (50 passes).
Following that definition with \(r\equiv 0\), we use a constant step of
order \(T^{-1/2}\) and uniform weights \(a_t=1\), subject to
\(\eta_t\le 1/(2L)\).
All runs share the same data, kernel, bootstrap bags,
stochastic-gradient indices and step-size schedule.
We use the classical Gaussian radial basis function kernel
\(K(x,x')=\exp\bigl(-(x-x')^2/(2\sigma_K^2)\bigr)\) with
\(\sigma_K=1/\sqrt{20}\), as in~\cite{ChristmannLei2025}.
Let \(\mathcal{H}\) be the associated reproducing kernel Hilbert space.
Each \(\mathbf{w}\in\mathcal{H}\) determines the predictor
$
h_{\mathbf{w}}(x)=\langle\mathbf{w},\,K(x,\cdot)\rangle_{\mathcal{H}}.
$
Write \(u=y-h_{\mathbf{w}}(x)\) for the residual.
We use the following four losses \(\ell(u)\):
\begin{enumerate}
\item regression logistic loss \cite{SalehMajzoubSaleh2025} \(\ell_{\mathrm{LC}}(u)=2\log\cosh(u/2)\):
convex, smooth, and Lipschitz;
\item Welsch loss
\(\ell_{\mathrm{W},\sigma}(u)
=\tfrac{\sigma^2}{1.5}\bigl(1-e^{-u^2/(2\sigma^2)}\bigr)\)
with \(\sigma=3\): smooth and Lipschitz, but not convex;
\item Tukey's biweight loss
\[
  \ell_{\mathrm{T},\sigma}(u)=
  \begin{cases}
    \tfrac{\sigma^2}{6}\bigl(1-(1-u^2/\sigma^2)^3\bigr),
    & \text{if }|u|\le\sigma,\\
    \sigma^2/6, & \text{if }|u|>\sigma,
  \end{cases}
\]
with \(\sigma=6\): \(C^1\) and Lipschitz, but not convex, and has
derivative zero for \(|u|>\sigma\);
\item
least squares \(\ell_{\mathrm{LS}}(u)=u^2/2\): convex and smooth, but
not Lipschitz.
\end{enumerate}
Only \(\ell_{\mathrm{LC}}\) satisfies the conditions imposed on \(g\)
in Assumption~\ref{assum:composite}. The other three are used for comparison reasons:
\emph{(ii)} and \emph{(iii)} drop convexity, \emph{(iv)} drops the Lipschitz condition.
Experiment~A starts every branch at the origin, as in
Definition~\ref{def:bootstrap-sgd}. 
Experiment~B starts every branch from a common warm start in the same
Gaussian RKHS, namely the SGD solution for \(\ell_{\mathrm{LC}}\)
computed from the origin on the original sample, with the same step
size and number of iterations.

The results are shown in Figure~\ref{fig:bootstrap-sgd-averaged1}.
On the Cauchy interval \((6,30]\), the three Lipschitz methods stay
near \(f\equiv 5\),  i.e. close to the Bayes function,  while \(\ell_{\mathrm{LS}}\) spikes under both
initializations. This was to be expected due to the unbounded gradient
\(\ell_{\mathrm{LS}}'(u)=u\) on extreme Cauchy residuals.
From the origin, \(\ell_{\mathrm{W},\sigma}\) and
\(\ell_{\mathrm{T},\sigma}\) yield approximations that do not fit the true function well
in the regions \((3,6]\) and \((30,33]\) which is somewhat surprising,
as the error distributions of $Y$ given $X=x$ do not have heavy tails:
the red
curve stays far from \(f\), yet the pink band remains narrow, so the
branches agree on that wrong fit. Averaging \(B\) bootstrap paths
does not by itself leave this basin. One reasonable explanation is that due to the non-convexity of the Welsch and Tukey loss functions, the origin is a bad starting value for
the iterations.
With the common warm start, both yield good approximations of the true function \(f\) and are close to the estimated function using the logistic loss function
\(\ell_{\mathrm{LC}}\), which fulfills all our technical assumptions.
Since this warm start is itself the
\(\ell_{\mathrm{LC}}\) solution computed from the origin, the
improvement comes from the convex loss providing a good starting
point, not from bootstrap SGD.

A nonconvex Lipschitz loss can therefore work here if the iteration is started in
a good region, i.e. from a robust starting point, not because bagging extracts a good local minimizer
from a bad one.
 The results based on the convex loss \(\ell_{\mathrm{LC}}\) is already stable from the origin.
Any remaining lag relative to Experiment~B is probably a
finite-time effect,
not a stabilysing failure.
Part of the gap to the blue curve is approximation error, since we have chosen by purpose the Bayes function \(f\) outside of the hypothesis space, here the
reproducing kernel Hilbert space of the Gaussian kernel, to make learning not too easy.
The numerical comparison nevertheless clearly indicates the following two results
for the 4 error distributions considered in our numerical example:
\begin{enumerate}
\item Lipschitz continuity of the loss function is helpful for bootstrap SGD
under heavy-tailed errors, whereas convexity can probably be dropped in
practice if the start point reaches a useful local minimizer.
\item  From the viewpoint of statistical robustness against extreme outliers even under Cauchy errors, an additional benefit from using non-convex loss functions of Welsch- and Tukey-type, was hardly visible compared to the convex Lipschitz continuous logistic loss function.
\end{enumerate}
Of course, as this paper has a main focus on theoretical aspects, our numerical experiments are limited.

\section{Discussion}
\label{discussion}
\textbf{Summary.} This paper addressed some open problems on algorithmic stability of bootstrap approximations. Our main contributions were:
(i) A general argument-stability analysis for bagging with different base learners was done.
(ii) A risk analysis using an optimization decomposition adapted to training on bootstrap samples was established and stochastic gradient descent (SGD), local SGD, and empirical risk minimization (ERM) was considered under this aspect.
(iii) We applied the analysis of bootstrap SGD and bootstrap local SGD, which was not considered in \cite{ChristmannLei2025}, which use randomized iterative base learners, under convex smooth and regularized strongly convex assumptions. (iv) Finally, we applied our analysis to bootstrap ERM, where the base learner is a regularized empirical minimizer.
 Our main results show that the number $B$ of bootstrap samples often does (unfortunately) not show up in stability bounds if we consider the expectation of the norm
$\| A(S)-A(\widetilde{S})\|_2$, i.e. comparing the behaviour of the algorithm for the data set $S$ and an arbitrarily chosen neighboring data set $\widetilde{D}$, see e.g. Corollary \ref{cor:regularized-bootstrap-local}, Corollary \ref{cor:bootstrap-local-regularized-excess}, and
Corollary \ref{cor:bootstrap-erm-ensemble-stability}. However our refined analysis  for stability bounds and excess risk bounds for the expectation of the \emph{squared} norm $\| A(S)-A(\widetilde{S})\|_2^2$ do depend on $B$ typically via terms depending on $1+\frac{1}{B}$ and  $(1+\frac{1}{B})^{1/2}$, see
Corollary \ref{cor:regularized-bootstrap-local}, Corollary \ref{cor:bootstrap-local-regularized-excess},
Corollary \ref{cor:bootstrap-erm-ensemble-stability}, and Corollary \ref{cor:bootstrap-erm-excess}.
Furthermore, our results indicate that the additional benefit of using a very large number $B$ of bootstrap samples can be small compared to using a medium sized value of $B$, at least  when we consider our upper bounds. This kind of dependency on the number of bootstrap samples was already seen in the results
by \cite{ChristmannLei2025}.
Our numerical experiments indicate that Lipschitz continuity of the loss function is helpful for bootstrap SGD
under heavy-tailed errors, whereas convexity can probably be dropped in
practice if a reasonably robust start point is chosen which reaches a useful local minimizer.

\textbf{Outlook.} In this paper we restricted attention to \emph{convex} loss functions to avoid two problems. While existence of the estimated functions  can often be shown even for non-convex loss functions under suitable regularity conditions,  uniqueness can in general not be shown,
see e.g. \cite[p.\,167]{SteinwartChristmann2008} for general support vector machines.
Furthermore, convergence of numerical algorithms can in general only be
shown to a local minimum instead to the global minimum due to this non-uniqueness problem and the question of a suitable starting point for the numerical iteration procedure occurs.
Nevertheless, non-convex loss functions are of theoretical and practical interest and should be investigated in the future.
One example of non-convex loss functions are robust loss functions based e.g. on Tukey's or Hampel's proposals from classical robust statistics, see
e.g. \cite{HampelRonchettiRousseeuwStahel1986}.
Another example where non-convex loss function routinely occur in the literature are ratio-based loss functions; we refer to \cite{HelgerthChristmann2026} for a review of such loss functions.
Another direction for future research can be to combine our work on algorithmic stability for bootstrapping with the idea of fast robust bootstrap with linear correction proposed for robust parametric regression, see e.g. \cite{SalibianBarreraZamar2002}.
We assumed that the hypothesis space $\mathcal{W}$ is separable Hilbert space, but not necessarily an RKHS.
A straigthforward generalization of our results to a separable Banach space is not possible, as our proofs use special properties of a Hilbert space, e.g.
the existence of an inner product.

\section{Proof of Main Results\label{sec5}}


\subsection{Proof on Argument Stability Bound}

We first prove Theorem~\ref{thm1}, which transfers the single-branch
perturbations $\gamma_1$ and $\gamma_2$ to the aggregated model.

\noindent{\textbf{Proof of Theorem \ref{thm1}}.}
Recall that
$
\mathbf{r}_b
=
\sum_{s=1}^m
\mathbb{I}[i_{b,s}=n]
$
counts the number of copies of the differing sample in the \(b\)-th
bootstrap sample. The algorithms on \(S\) and \(\widetilde{S}\) are
coupled using the same bootstrap indices and the same internal
randomness, so \(\mathbf{r}_b=0\) implies \(\Delta_b=\boldsymbol{0}\).
Consequently,
\[
\|\Delta_b\|_2
=
\|\Delta_b\|_2\mathbf{1}_{\mathbf{r}_b\geq1},
\qquad
\|\Delta_b\|_2^2
=
\|\Delta_b\|_2^2\mathbf{1}_{\mathbf{r}_b\geq1}.
\]
By the law of total expectation, we have
\[
\begin{aligned}
\mathbb{E}_{(b)}
\bigl[
\|\Delta_b\|_2
\bigr]
&=
\sum_{k=1}^m
\mathbb{P}(\mathbf{r}_b=k)\,
\mathbb{E}_{(b)}
\bigl[
\|\Delta_b\|_2
\mid
\mathbf{r}_b=k
\bigr]
=
\gamma_1,
\\
\mathbb{E}_{(b)}
\bigl[
\|\Delta_b\|_2^2
\bigr]
&=
\sum_{k=1}^m
\mathbb{P}(\mathbf{r}_b=k)\,
\mathbb{E}_{(b)}
\bigl[
\|\Delta_b\|_2^2
\mid
\mathbf{r}_b=k
\bigr]
=
\gamma_2^2.
\end{aligned}
\]
The ensemble perturbation is
\[
A(S)-A(\widetilde{S})
=
\frac1B\sum_{b=1}^B\Delta_b,
\]
and the branches \(\{\Delta_b\}_{b=1}^B\) are independent and
identically distributed.
By the triangle inequality, we have
\[
\|A(S)-A(\widetilde{S})\|_2
\leq
\frac1B\sum_{b=1}^B\|\Delta_b\|_2.
\]
Taking $\mathbb{E}_A$ on both sides, we obtain
\[
\mathbb{E}_A
\bigl[
\|A(S)-A(\widetilde{S})\|_2
\bigr]
\leq
\frac1B\sum_{b=1}^B
\mathbb{E}_A
\bigl[
\|\Delta_b\|_2
\bigr].
\]
The branches are identically distributed, so
$
\mathbb{E}_A
\bigl[
\|\Delta_b\|_2
\bigr]
=
\gamma_1$ for all $b\in[B].
$
Averaging over the branches, we obtain Eq.~\eqref{eq1.5}.

For the second bound, we expand
\[
\|A(S)-A(\widetilde{S})\|_2^2
=
\frac1{B^2}\sum_{b=1}^B\|\Delta_b\|_2^2
+
\frac1{B^2}
\sum_{b\neq b'}
\langle\Delta_b,\Delta_{b'}\rangle.
\]
Taking the expectation w.r.t. $A$ yields
\[
\begin{aligned}
&\mathbb{E}_A
\bigl[
\|A(S)-A(\widetilde{S})\|_2^2
\bigr]
=
\frac1{B^2}\sum_{b=1}^B
\mathbb{E}_A
\bigl[
\|\Delta_b\|_2^2
\bigr]
+
\frac1{B^2}
\sum_{b\neq b'}
\mathbb{E}_A
\bigl[
\langle\Delta_b,\Delta_{b'}\rangle
\bigr].
\end{aligned}
\]
Independence of the branches gives
$\mathbb{E}_A[\|\Delta_b\|_2^2]
=
\mathbb{E}_{(b)}[\|\Delta_b\|_2^2]$.
By identical distribution, this does not depend on $b$ and
equals $\gamma_2^2$, so
\[
\frac1{B^2}\sum_{b=1}^B
\mathbb{E}_A
\bigl[
\|\Delta_b\|_2^2
\bigr]
=
\frac1{B^2}\cdot B\gamma_2^2
=
\frac{\gamma_2^2}{B}.
\]
If $b\neq b'$, the random variables $\Delta_b$ and $\Delta_{b'}$ are
independent, and therefore
\[
\mathbb{E}_A
\bigl[
\langle\Delta_b,\Delta_{b'}\rangle
\bigr]
=
\bigl\langle
\mathbb{E}_{(b)}[\Delta_b],
\mathbb{E}_{(b')}[\Delta_{b'}]
\bigr\rangle.
\]
By identical distribution,
$\mathbb{E}_{(b)}[\Delta_b]
=
\mathbb{E}_{(b')}[\Delta_{b'}]$,
whence
\[
\mathbb{E}_A
\bigl[
\langle\Delta_b,\Delta_{b'}\rangle
\bigr]
=
\bigl\|
\mathbb{E}_{(b)}[\Delta_b]
\bigr\|_2^2.
\]
Jensen's inequality yields
\[
\bigl\|
\mathbb{E}_{(b)}[\Delta_b]
\bigr\|_2^2
\leq
\bigl(
\mathbb{E}_{(b)}
\bigl[
\|\Delta_b\|_2
\bigr]
\bigr)^2
=
\gamma_1^2.
\]
There are $B(B-1)$ ordered pairs $(b,b')$ with $b\neq b'$, so
\[
\frac1{B^2}
\sum_{b\neq b'}
\mathbb{E}_A
\bigl[
\langle\Delta_b,\Delta_{b'}\rangle
\bigr]
\leq
\frac{B(B-1)}{B^2}\gamma_1^2
=
\frac{B-1}{B}\gamma_1^2.
\]
Combining the two estimates gives Eq.~\eqref{eq1.6}.
\qed

\subsection{Proof on Bootstrap SGD}

\subsubsection{Convex Smooth Case}

We recall the following lemma from \cite{Hardt2016}, which is used in the convex smooth case.

\begin{lem}[\cite{Hardt2016}]
\label{lem113}
Suppose that \(\mathbf{w}\mapsto f(\mathbf{w};z)\) is convex and \(L\)-smooth
on \(\mathcal{W}\).
If \(\eta\leq 2/L\), then for all \(\mathbf{w},\mathbf{w}'\in\mathcal{W}\),
\[
\bigl\|
(\mathbf{w}-\eta\nabla f(\mathbf{w};z))
-
(\mathbf{w}'-\eta\nabla f(\mathbf{w}';z))
\bigr\|_2
\leq
\|\mathbf{w}-\mathbf{w}'\|_2.
\]
Furthermore, if \(\mathbf{w}\mapsto f(\mathbf{w};z)\) is \(\mu\)-strongly
convex and \(\eta\leq 1/L\), then for all \(\mathbf{w},\mathbf{w}'\in\mathcal{W}\),
\[
\bigl\|
(\mathbf{w}-\eta\nabla f(\mathbf{w};z))
-
(\mathbf{w}'-\eta\nabla f(\mathbf{w}';z))
\bigr\|_2^2
\leq
(1-\eta\mu)
\|\mathbf{w}-\mathbf{w}'\|_2^2.
\]
\end{lem}

We prove Theorem~\ref{thm2} and collect the optimization and
bootstrap-index stability estimates on the bootstrap sample.
Corollary~\ref{cor:bootstrap-smooth-excess} is deduced from these
results.

\noindent{\textbf{Proof of Theorem \ref{thm2}}.}
Recall that
$
\mathbf{r}_b
=
\sum_{s=1}^m
\mathbb{I}[i_{b,s}=n]
\sim
\operatorname{Binomial}\bigl(m,\frac1n\bigr).
$
Let
\(\{\mathbf{w}_t^{(b)}\}_{t=1}^{T}\)
and
\(\{\widetilde{\mathbf{w}}_t^{(b)}\}_{t=1}^{T}\)
denote the coupled bootstrap  SGD iterates on
\(S_{I_b}\) and \(\widetilde{S}_{I_b}\), respectively.
The two executions are coupled using the same bootstrap indices, the
same stochastic-gradient indices \(\{j_{b,t}\}\), and the same
initialization
$
\mathbf{w}_1^{(b)}
=
\widetilde{\mathbf{w}}_1^{(b)}
=
\boldsymbol{0}.
$
The coupled updates are
\[
\mathbf{w}_{t+1}^{(b)}
=
\mathbf{w}_t^{(b)}
-
\eta_t \nabla f\bigl(\mathbf{w}_t^{(b)};\mathbf{z}_{i_{b,j_{b,t}}}\bigr),
\quad
\widetilde{\mathbf{w}}_{t+1}^{(b)}
=
\widetilde{\mathbf{w}}_t^{(b)}
-
\eta_t \nabla f\bigl(\widetilde{\mathbf{w}}_t^{(b)};\widetilde{\mathbf{z}}_{i_{b,j_{b,t}}}\bigr).
\]
The branch outputs are
\[
A(S_{I_b})
=
\frac1T\sum_{t=1}^T\mathbf{w}_t^{(b)},
\qquad
A(\widetilde{S}_{I_b})
=
\frac1T\sum_{t=1}^T\widetilde{\mathbf{w}}_t^{(b)},
\]
and therefore
\[
\Delta_b
=
\frac1T\sum_{t=1}^T
\bigl(
\mathbf{w}_t^{(b)}-\widetilde{\mathbf{w}}_t^{(b)}
\bigr).
\]

If \(i_{b,j_{b,t}}\neq n\), the two updates use the same observation.
Lemma~\ref{lem113} and \(\eta_t\leq 2/L\) give
\[
\bigl\|
\mathbf{w}_{t+1}^{(b)}-\widetilde{\mathbf{w}}_{t+1}^{(b)}
\bigr\|_2
\leq
\bigl\|
\mathbf{w}_t^{(b)}-\widetilde{\mathbf{w}}_t^{(b)}
\bigr\|_2.
\]
If \(i_{b,j_{b,t}}=n\), the sampled observations are
\(\mathbf{z}_n\) and \(\widetilde{\mathbf{z}}_n\).
Since \(f(\cdot;\mathbf{z})\) is differentiable and \(G\)-Lipschitz,
\(\|\nabla f(\mathbf{w};\mathbf{z})\|_2\leq G\), and hence
\begin{align*}
&\bigl\|
\mathbf{w}_{t+1}^{(b)}-\widetilde{\mathbf{w}}_{t+1}^{(b)}
\bigr\|_2
=
\bigl\|
\bigl(\mathbf{w}_t^{(b)}-\widetilde{\mathbf{w}}_t^{(b)}\bigr)
-
\eta_t
\bigl(
\nabla f(\mathbf{w}_t^{(b)};\mathbf{z}_n)
-
\nabla f(\widetilde{\mathbf{w}}_t^{(b)};\widetilde{\mathbf{z}}_n)
\bigr)
\bigr\|_2 \\
&\leq 
\bigl\|
\bigl(\mathbf{w}_t^{(b)}-\widetilde{\mathbf{w}}_t^{(b)}\bigr)\big\|+\big\|
\eta_t
\bigl(
\nabla f(\mathbf{w}_t^{(b)};\mathbf{z}_n)
-
\nabla f(\widetilde{\mathbf{w}}_t^{(b)};\widetilde{\mathbf{z}}_n)
\bigr)
\bigr\|_2
\leq
\bigl\|
\mathbf{w}_t^{(b)}-\widetilde{\mathbf{w}}_t^{(b)}
\bigr\|_2
+
2G\eta_t.
\end{align*}
Combining the two cases,
\[
\bigl\|
\mathbf{w}_{t+1}^{(b)}-\widetilde{\mathbf{w}}_{t+1}^{(b)}
\bigr\|_2
\leq
\bigl\|
\mathbf{w}_t^{(b)}-\widetilde{\mathbf{w}}_t^{(b)}
\bigr\|_2
+
2G\eta_t\mathbb{I}[i_{b,j_{b,t}}=n].
\]
Iterating this inequality from $\mathbf{w}_1^{(b)}=\widetilde{\mathbf{w}}_1^{(b)}$
gives
\begin{equation}
\label{eq1.8}
\bigl\|
\mathbf{w}_t^{(b)}-\widetilde{\mathbf{w}}_t^{(b)}
\bigr\|_2
\leq
2G\sum_{s=1}^{t-1}
\eta_s\mathbb{I}[i_{b,j_{b,s}}=n].
\end{equation}
By the triangle inequality and Eq.~\eqref{eq1.8}, we have
\[
\begin{aligned}
\|\Delta_b\|_2
&\leq
\frac1T\sum_{t=1}^T
\bigl\|
\mathbf{w}_t^{(b)}-\widetilde{\mathbf{w}}_t^{(b)}
\bigr\|_2
\leq
\frac{2G}{T}
\sum_{t=1}^T
\sum_{s=1}^{t-1}
\eta_s\mathbb{I}[i_{b,j_{b,s}}=n]
=
\frac{2G}{T}
\sum_{s=1}^{T-1}
\eta_s(T-s)\mathbb{I}[i_{b,j_{b,s}}=n].
\end{aligned}
\]
Conditionally on \(\mathbf{r}_b=k\), one has
\(\mathbb{P}(i_{b,j_{b,s}}=n\mid\mathbf{r}_b=k)=k/m\), and therefore
\[
\mathbb{E}_{(b)}
\bigl[
\|\Delta_b\|_2
\mid
\mathbf{r}_b=k
\bigr]
\leq
\frac{2Gk}{Tm}
\sum_{s=1}^{T-1}
\eta_s(T-s).
\]
By definition
$
\gamma_1
=
\sum_{k=1}^m
\mathbb{P}(\mathbf{r}_b=k)\,
\mathbb{E}_{(b)}
\bigl[
\|\Delta_b\|_2
\mid
\mathbf{r}_b=k
\bigr].
$
Since \(\mathbb{E}[\mathbf{r}_b]=m/n\), we know
\[
\gamma_1\leq\frac{2G}{Tn}\sum_{t=1}^{T-1}\eta_t(T-t).
\]

We now bound \(\gamma_2^2\). Write
\(\xi_s=\mathbb{I}[i_{b,j_{b,s}}=n]\).
Conditionally on \(\mathbf{r}_b=k\), the variables \(\{\xi_s\}\) are
i.i.d.\ \(\mathrm{Bernoulli}(k/m)\), so
\begin{equation}
\label{eq1.8888}
\mathbb{E}[\xi_s\mid\mathbf{r}_b=k]
=\frac{k}{m},\qquad
\mathbb{E}[\xi_p\xi_q\mid\mathbf{r}_b=k]=
\frac{k^2}{m^2}
\quad(p\neq q).
\end{equation}
The convexity of \(\|\cdot\|_2^2\) implies
\begin{equation}
\label{eq1.9}
\|\Delta_b\|_2^2
\leq
\frac1T\sum_{t=1}^T
\bigl\|
\mathbf{w}_t^{(b)}-\widetilde{\mathbf{w}}_t^{(b)}
\bigr\|_2^2.
\end{equation}
Squaring Eq.~\eqref{eq1.8} and using $\xi_s^2=\xi_s$, we have
\[
\bigl\|
\mathbf{w}_t^{(b)}-\widetilde{\mathbf{w}}_t^{(b)}
\bigr\|_2^2
\leq
4G^2
\biggl(
\sum_{s=1}^{t-1}\eta_s\xi_s
\biggr)^2
=
4G^2
\Biggl(
\sum_{s=1}^{t-1}\eta_s^2\xi_s
+
2\sum_{1\leq p<q\leq t-1}\eta_p\eta_q\,\xi_p\xi_q
\Biggr).
\]
Taking the conditional expectation given $\mathbf{r}_b=k$ and applying Eq.~\eqref{eq1.8888} gives
\[
\begin{aligned}
&\mathbb{E}_{(b)}
\biggl[
\biggl(
\sum_{s=1}^{t-1}\eta_s\xi_s
\biggr)^2
\biggm|
\mathbf{r}_b=k
\biggr]
=
\frac{k}{m}\sum_{s=1}^{t-1}\eta_s^2
+
\frac{2k^2}{m^2}
\sum_{1\leq p<q\leq t-1}\eta_p\eta_q.
\end{aligned}
\]
The identity
$2\sum_{1\leq p<q\leq t-1}\eta_p\eta_q
=
\biggl(\sum_{s=1}^{t-1}\eta_s\biggr)^2
-
\sum_{s=1}^{t-1}\eta_s^2$ 
then yields
\begin{equation}\label{stab-1}
\begin{aligned}
\mathbb{E}_{(b)}
\biggl[
\biggl(
\sum_{s=1}^{t-1}\eta_s\xi_s
\biggr)^2
\biggm|
\mathbf{r}_b=k
\biggr]
&=
\frac{k}{m}\sum_{s=1}^{t-1}\eta_s^2
+
\frac{k^2}{m^2}
\Biggl(
\biggl(\sum_{s=1}^{t-1}\eta_s\biggr)^2
-
\sum_{s=1}^{t-1}\eta_s^2
\Biggr)
\\
&=
\biggl(
\frac{k}{m}-\frac{k^2}{m^2}
\biggr)
\sum_{s=1}^{t-1}\eta_s^2
+
\frac{k^2}{m^2}
\biggl(
\sum_{s=1}^{t-1}\eta_s
\biggr)^2.
\end{aligned}
\end{equation}
Combining this estimate with Eq.~\eqref{eq1.9} yields
\[
\begin{aligned}
&\mathbb{E}_{(b)}
\bigl[
\|\Delta_b\|_2^2
\mid
\mathbf{r}_b=k
\bigr]
\leq
\frac{4G^2}{T}
\biggl(
\frac{k}{m}-\frac{k^2}{m^2}
\biggr)
\sum_{t=1}^T\sum_{s=1}^{t-1}\eta_s^2
+
\frac{4G^2k^2}{Tm^2}
\sum_{t=1}^T
\biggl(
\sum_{s=1}^{t-1}\eta_s
\biggr)^2.
\end{aligned}
\]
By definition
$\gamma_2^2
=
\sum_{k=1}^m
\mathbb{P}(\mathbf{r}_b=k)\,
\mathbb{E}_{(b)}
\bigl[
\|\Delta_b\|_2^2
\mid
\mathbf{r}_b=k
\bigr].
$
Substituting the conditional bound gives
\[
\begin{aligned}
\gamma_2^2
&\leq
\frac{4G^2}{T}
\biggl(
\frac1m\mathbb{E}[\mathbf{r}_b]
-
\frac1{m^2}\mathbb{E}[\mathbf{r}_b^2]
\biggr)
\sum_{t=1}^T\sum_{s=1}^{t-1}\eta_s^2
+
\frac{4G^2}{Tm^2}
\mathbb{E}[\mathbf{r}_b^2]
\sum_{t=1}^T
\biggl(
\sum_{s=1}^{t-1}\eta_s
\biggr)^2.
\end{aligned}
\]
The binomial moments
\(
\mathbb{E}[\mathbf{r}_b]=m/n
\)
and
\(
\mathbb{E}[\mathbf{r}_b^2]=m(n+m-1)/n^2
\)
imply
\begin{equation}
\label{eq:bootstrap-normalized-moments}
\frac1m\mathbb{E}[\mathbf{r}_b]
=
\frac1n,
\qquad
\frac1{m^2}\mathbb{E}[\mathbf{r}_b^2]
=
\frac{n+m-1}{mn^2},
\end{equation}
and therefore
\[
\begin{aligned}
\gamma_2^2
&\leq
\frac{4G^2}{T}
\biggl(
\frac1n
-
\frac{n+m-1}{mn^2}
\biggr)
\sum_{t=1}^T\sum_{s=1}^{t-1}\eta_s^2
+
\frac{4G^2(n+m-1)}{Tmn^2}
\sum_{t=1}^T
\biggl(
\sum_{s=1}^{t-1}\eta_s
\biggr)^2.
\end{aligned}
\]
The proof is complete.
\qed

Christmann and Lei \cite{ChristmannLei2025} study bootstrap SGD with last-iterate
output (Lemma~3.1 and Corollary~3.1).
They keep a data-dependent gradient gap along the path and bound it
by $2G$ only at the last step.
The occupancy moments are then estimated from above.
The proof of Theorem~\ref{thm2} uses averaged iterates and the exact
moments of $\mathbf{r}_b$.
Once a pathwise bound on each branch is available, the same conversion
to the ensemble, via Theorem~\ref{thm1}, applies to weighted averaging,
bootstrap local SGD and bootstrap ERM below.

The following bounds follow from Lemma~A.2(c) of \cite{LeiYing2020}
applied to $F_{S_b}$, upon using $\eta\leq 1/(2L)$ and convexity of
$F_{S_b}$.

\begin{lem}
\label{lem:smooth-bag-opt}
Let Assumption~\ref{assum:composite} with $r\equiv 0$ hold, and let bootstrap  SGD
be as in Definition~\ref{def:bootstrap-sgd} with constant step size
$0<\eta\leq 1/(2L)$.
Then, for every branch $b$,
\begin{equation}
\label{eq:bootstrap-opt-sumF}
\sum_{t=1}^{T}
\mathbb{E}_A
\bigl[
F_{S_b}(\mathbf{w}_t^{(b)})
\bigm|
S_b
\bigr]
\leq
\frac{\|\mathbf{w}^*\|_2^2}{\eta}
+
2T F_{S_b}(\mathbf{w}^*)
\end{equation}
and
\begin{equation}
\label{eq:bootstrap-opt-3}
\mathbb{E}_A
\bigl[
F_{S_b}(A(S_{I_b}))
-
F_{S_b}(\mathbf{w}^*)
\bigm|
S_b
\bigr]
\leq
\frac{\|\mathbf{w}^*\|_2^2}{\eta T}
+
2L\eta F_{S_b}(\mathbf{w}^*).
\end{equation}
\end{lem}

Under Assumption~\ref{assum:composite} with $r\equiv 0$, bootstrap  SGD in
Definition~\ref{def:bootstrap-sgd} outputs the uniform average
$
A(S_{I_b})
=
\frac1T\sum_{t=1}^T\mathbf{w}_t^{(b)}.
$
Let \(\mathbf{w}_t^{(b,j)}\) denote the coupled iterates on
\(S_{I_b^{(j)}}\).
The triangle inequality gives
\begin{equation}
\label{eq:avg-l1}
\frac1m\sum_{j=1}^m
\bigl\|
A(S_{I_b})
-
A(S_{I_b^{(j)}})
\bigr\|_2
\leq
\frac1T\sum_{t=1}^T
\frac1m\sum_{j=1}^m
\bigl\|
\mathbf{w}_t^{(b)}
-
\mathbf{w}_t^{(b,j)}
\bigr\|_2.
\end{equation}
Jensen's inequality gives
\begin{equation}
\label{eq:avg-l2}
\frac1m\sum_{j=1}^m
\bigl\|
A(S_{I_b})
-
A(S_{I_b^{(j)}})
\bigr\|_2^2
\leq
\frac1T\sum_{t=1}^T
\frac1m\sum_{j=1}^m
\bigl\|
\mathbf{w}_t^{(b)}
-
\mathbf{w}_t^{(b,j)}
\bigr\|_2^2.
\end{equation}
The right-hand sides are on-average model stabilities of the
SGD iterates.
Theorem~3 of \cite{LeiYing2020} bounds these quantities for
nonnegative convex $L$-smooth losses with $\eta_t\leq 2/L$.
Conditionally on $S$, the same argument applies to each
bootstrap sample, with the sample size replaced by $m$.
Combining Eqs.~\eqref{eq:avg-l1} and~\eqref{eq:avg-l2} with that
result yields the following bounds for the averaged output.

\begin{lem}
\label{lem:bootstrap-sgd-index-stability-smooth}
Let Assumption~\ref{assum:composite} with $r\equiv 0$ hold, and let bootstrap  SGD
be as in Definition~\ref{def:bootstrap-sgd} with
$\eta_t\leq 2/L$.
Fix an original sample $S$.
For every $p>0$, the on-average bootstrap-index argument
stability parameters in
Definition~\ref{def:bootstrap-index-stability} satisfy
\begin{equation}
\label{eq:beta1-smooth-thm3}
\beta_1(S)
\leq
\frac{2\sqrt{2L}}{mT}
\sum_{s=1}^{T-1}
\eta_s(T-s)\,
\mathbb{E}
\Bigl[
\sqrt{F_{S_b}(\mathbf{w}_s^{(b)})}
\Bigm|
S
\Bigr]
\end{equation}
and
\begin{equation}
\label{eq:beta2-smooth-thm3}
\begin{aligned}
\beta_2^2(S)
&\leq
\frac{8(1+p^{-1})L}{mT}
\sum_{t=1}^T
\sum_{s=1}^{t-1}
\Bigl(1+\frac{p}{m}\Bigr)^{t-1-s}
\eta_s^2
\mathbb{E}
\Bigl[
F_{S_b}\bigl(\mathbf{w}_s^{(b)}\bigr)
\Bigm|
S
\Bigr].
\end{aligned}
\end{equation}
\end{lem}

We next use the $\ell_2$ on-average bootstrap-index argument
stability bound Eq.~\eqref{eq:beta2-smooth-thm3} to control the bootstrap
discrepancy and derive the resulting excess risk bounds.

\noindent{\textbf{Proof of Theorem~\ref{optim1}}.}
Choose $\eta\asymp T^{-1/2}$ with $\eta\leq 1/(2L)$, and set
$p=m/T$.
Taking expectations in
Eqs.~\eqref{eq:bootstrap-opt-sumF} and \eqref{eq:bootstrap-opt-3}
conditionally on $S$ gives
\begin{equation}
\label{eq:beta2-smooth1210}
\sum_{t=1}^T
\mathbb{E}
\bigl[
F_{S_b}(\mathbf{w}_t^{(b)})
\mid S
\bigr]
\leq
\frac{\|\mathbf{w}^*\|_2^2}{\eta}
+
2T F_S(\mathbf{w}^*)
\end{equation}
and
\begin{equation}
\label{eq:beta2-smooth1212}
\mathbb{E}
\bigl[
F_{S_b}(A(S_{I_b}))
-
F_{S_b}(\mathbf{w}^*)
\mid S
\bigr]
\leq
\frac{\|\mathbf{w}^*\|_2^2}{\eta T}
+
2L\eta F_S(\mathbf{w}^*).
\end{equation}
Since
$
1+p^{-1}=1+T/m
$
and
$
\bigl(1+p/m\bigr)^{t-1-s}
=
\bigl(1+1/T\bigr)^{t-1-s}
\leq e
$,
Lemma~\ref{lem:bootstrap-sgd-index-stability-smooth}
and Eq.~\eqref{eq:beta2-smooth1210} yield
\[
\beta_2^2(S)
\lesssim
\frac{L}{m}\Bigl(1+\frac{T}{m}\Bigr)
\bigl(
\eta\|\mathbf{w}^*\|_2^2
+
\eta^2 T F_S(\mathbf{w}^*)
\bigr).
\]
The identity
$\mathbb{E}[F_{S_b}(\mathbf{w}^*)\mid S]=F_S(\mathbf{w}^*)$
and Eq.~\eqref{eq:beta2-smooth1212} give
\[
\mathbb{E}
\bigl[
F_{S_b}\bigl(A(S_{I_b})\bigr)
\mid S
\bigr]
\leq
\frac{\|\mathbf{w}^*\|_2^2}{\eta T}
+
2L\eta F_S(\mathbf{w}^*)
+
F_S(\mathbf{w}^*).
\]
Substitute these estimates into
Eq.~\eqref{eq:bootstrap-discrepancy-gamma}
with $\gamma\asymp L\sqrt{T}$.
Then $L/\gamma\asymp T^{-1/2},L+\gamma\asymp L\sqrt{T}$, and
\[
\begin{aligned}
&\!\mathbb{E}
\bigl[
F_S\bigl(A(S_{I_b})\bigr)
\!-\!
F_{S_b}\bigl(A(S_{I_b})\bigr)
\mid S
\bigr]
\lesssim 
\frac{\|\mathbf{w}^*\|_2^2\!+\!F_S(\mathbf{w}^*)}{\sqrt{T}}
+
\frac{L F_S(\mathbf{w}^*)}{T}
+
L^2
\Bigl(1\!+\!\frac{T}{m}\Bigr)
\Bigl(
\frac{\|\mathbf{w}^*\|_2^2}{m}
\!+\!
\frac{\sqrt{T}F_S(\mathbf{w}^*)}{m}
\Bigr).
\end{aligned}
\]
The first term on the right-hand side of
Eq.~\eqref{eq:bootstrap-opt-decomp-expect} is non-positive.
Adding Eq.~\eqref{eq:beta2-smooth1212} and using
$\eta\asymp T^{-1/2}$ gives
\[
\begin{aligned}
&\mathbb{E}
\bigl[
F_S\bigl(A(S)\bigr)-F_S(\mathbf{w}^*)
\mid S
\bigr]
\lesssim
\frac{\|\mathbf{w}^*\|_2^2+(1+L)F_S(\mathbf{w}^*)}{\sqrt{T}}
+
L^2
\Bigl(1+\frac{T}{m}\Bigr)
\Bigl(
\frac{\|\mathbf{w}^*\|_2^2}{m}
+
\frac{\sqrt{T}\,F_S(\mathbf{w}^*)}{m}
\Bigr).
\end{aligned}
\]
Since $\mathbf{w}^*$ does not depend on $S$,
$
\mathbb{E}_S\bigl[F_S(\mathbf{w}^*)\bigr]=F(\mathbf{w}^*).
$
Taking the expectation with respect to $S$ and setting $T\asymp n$
proves Eq.~\eqref{eq:bootstrap-smooth-opt-rate}.
\qed

\noindent{\textbf{Proof of Corollary~\ref{cor:bootstrap-smooth-excess}}.}
For the constant step size $\eta_t=\eta$,
\begin{align*}
\sum_{t=1}^{T}\sum_{s=1}^{t-1}\eta_s^2
&=
\eta^2\sum_{t=1}^{T}(t-1)
=
\frac{\eta^2 T(T-1)}{2},
\\
\sum_{t=1}^{T}
\Bigl(\sum_{s=1}^{t-1}\eta_s\Bigr)^2
&=
\eta^2\sum_{t=1}^{T}(t-1)^2
=
\frac{\eta^2 T(T-1)(2T-1)}{6},
\end{align*}
and
$
\sum_{t=1}^{T-1}\eta_t(T-t)
=
\frac{\eta T(T-1)}{2}.
$ 
Substituting these identities into Eq.~\eqref{eq2.1}, we obtain
\begin{align}
\mathbb{E}_A
\big[
\|A(S)-A(\widetilde{S})\|_2^2
\big]
&\leq
\frac{4G^2}{BT}
\left(
\frac{1}{n}
-
\frac{n+m-1}{mn^2}
\right)
\frac{\eta^2 T(T-1)}{2}
+
\frac{4G^2(n+m-1)}{BTmn^2}
\frac{\eta^2 T(T-1)(2T-1)}{6}\notag
\\
&\quad+
\frac{4G^2(B-1)}{BT^2n^2}
\left(
\frac{\eta T(T-1)}{2}
\right)^2\notag
\\
&=
\frac{2G^2\eta^2(T-1)(m-1)(n-1)}{Bmn^2}
+
\frac{2G^2(n+m-1)\eta^2(T-1)(2T-1)}{3Bmn^2}\notag
\\
&\quad+
\frac{G^2(B-1)\eta^2(T-1)^2}{Bn^2}.\label{eqref123}
\end{align}
We now bound the three terms of Eq.~\eqref{eqref123} under $\eta\asymp T^{-1/2}$, $T\asymp n$ and $m\asymp n$.
Since $(m-1)/m\leq 1$, $(n-1)/n\leq 1$ and $\eta^2(T-1)\lesssim 1$, the first term satisfies
\[
\frac{2G^2\eta^2(T-1)(m-1)(n-1)}{Bmn^2}
\leq
\frac{2G^2\eta^2(T-1)}{Bn}
\lesssim
\frac{G^2}{Bn}.
\]
Since $(T-1)(2T-1)\leq 2T^2$ and $\eta^2 T^2\lesssim n$, the second term satisfies
\begin{align*}
\frac{2G^2(n+m-1)\eta^2(T-1)(2T-1)}{3Bmn^2}
&\lesssim
\frac{G^2(n+m)}{Bmn}
=
G^2\Bigl(\frac{1}{Bm}+\frac{1}{Bn}\Bigr)
\lesssim
\frac{G^2}{Bn}.
\end{align*}
Since $(B-1)/B\leq 1$, $(T-1)^2\leq T^2$ and $\eta^2 T^2\lesssim n$, the third term satisfies
\[
\frac{G^2(B-1)\eta^2(T-1)^2}{Bn^2}
\leq
\frac{G^2\eta^2 T^2}{n^2}
\lesssim
\frac{G^2}{n}.
\]
Combining the above three estimates gives
$
\epsilon_2^2
\lesssim
G^2\bigl(\frac1n+\frac1{Bn}\bigr).
$

The second part of
Lemma~\ref{lem:stability-generalization} therefore yields
\begin{equation}\label{stab-2}
\mathbb{E}_{S,A}
\bigl[
F\bigl(A(S)\bigr)-F_S\bigl(A(S)\bigr)
\bigr]
\lesssim
L\epsilon_2^2
+
\epsilon_2
\bigl(
L\,\mathbb{E}_{S,A}\bigl[F_S(A(S))\bigr]
\bigr)^{1/2}.
\end{equation}
By Eq.~\eqref{eq:bootstrap-smooth-opt-rate} and $m\asymp n$, we know
\begin{equation}
\label{eq:beta2-smooth-thm19181q}
\mathbb{E}_{S,A}
\bigl[
F_S\bigl(A(S)\bigr)-F_S(\mathbf{w}^*)
\bigr]
\lesssim
\frac{\|\mathbf{w}^*\|_2^2+(1+L^2)F(\mathbf{w}^*)}{\sqrt n}
+
\frac{L^2\|\mathbf{w}^*\|_2^2}{n},
\end{equation}
and hence
\[
\mathbb{E}_{S,A}\bigl[F_S(A(S))\bigr]
\lesssim
F(\mathbf{w}^*)
+
\frac{\|\mathbf{w}^*\|_2^2+(1+L^2)F(\mathbf{w}^*)}{\sqrt n}
+
\frac{L^2\|\mathbf{w}^*\|_2^2}{n}.
\]
Splitting the square root and multiplying by $\epsilon_2\sqrt L$ give
\begin{equation}
\label{eq:beta2-smooth-thm1918}
\begin{aligned}
&\epsilon_2
\bigl(
L\mathbb{E}_{S,A}[F_S(A(S))]
\bigr)^{1/2}
\lesssim
\epsilon_2\bigl(LF(\mathbf{w}^*)\bigr)^{1/2}
+
L\epsilon_2^2
+
\frac{
\|\mathbf{w}^*\|_2^2+(1+L^2)F(\mathbf{w}^*)
}{
\sqrt n
}
+
\frac{L^2\|\mathbf{w}^*\|_2^2}{n}
\\
&\lesssim
G\bigl(LF(\mathbf{w}^*)\bigr)^{1/2}
\left(\frac1n+\frac1{Bn}\right)^{1/2}+
LG^2\left(\frac1n+\frac1{Bn}\right)
+
\frac{
\|\mathbf{w}^*\|_2^2+(1+L^2)F(\mathbf{w}^*)
}{
\sqrt n
}
+
\frac{L^2\|\mathbf{w}^*\|_2^2}{n},
\end{aligned}
\end{equation}
where we have used the elementary inequality
$ab\leq a^2/2+b^2/2$ in the first inequality and
$\epsilon_2^2\lesssim
G^2\bigl(1/n+1/(Bn)\bigr)$
in the second inequality.
Substituting Eq.~\eqref{eq:beta2-smooth-thm1918} into
Eq.~\eqref{stab-2} and using
$\epsilon_2^2\lesssim G^2(1/n+1/(Bn))$, we obtain
\[
\begin{aligned}
\mathbb{E}_{S,A}
\bigl[
F\bigl(A(S)\bigr)-F_S\bigl(A(S)\bigr)
\bigr]
\lesssim &
\frac{\|\mathbf{w}^*\|_2^2+(1+L^2)F(\mathbf{w}^*)}{\sqrt n}
+
\frac{L^2\|\mathbf{w}^*\|_2^2}{n}
+
LG^2\Bigl(\frac1n+\frac1{Bn}\Bigr)
\\
&+
G
\bigl(LF(\mathbf{w}^*)\bigr)^{1/2}
\Bigl(\frac1n+\frac1{Bn}\Bigr)^{1/2}.
\end{aligned}
\]
Adding Eq.~\eqref{eq:beta2-smooth-thm19181q} and using
Eq.~\eqref{eq:excess-risk-decomp-expect} prove
Eq.~\eqref{eq:bootstrap-smooth-excess-l2}.
\qed

\subsubsection{Strongly Convex Case}

We now prove Theorem~\ref{thm:regularized-weighted}, which gives the
single-branch quantities $\gamma_1$ and $\gamma_2$ for weighted
bootstrap SGD.

\noindent{\textbf{Proof of Theorem \ref{thm:regularized-weighted}}.}
The coupled iterates
\(\{\mathbf{w}_t^{(b)}\}_{t=1}^{T}\) and
\(\{\widetilde{\mathbf{w}}_t^{(b)}\}_{t=1}^{T}\)
are constructed as in the proof of Theorem~\ref{thm2}.
In the strongly convex case, the outputs are the corresponding weighted averages with
$a_t=t+t_0-1$ and
$
C_T
=
{T(T+2t_0-1)}/{2},
$
so
\begin{equation}\label{stab-3}
\Delta_b
=
\frac1{C_T}
\sum_{t=1}^T
a_t
\bigl(
\mathbf{w}_t^{(b)}
-
\widetilde{\mathbf{w}}_t^{(b)}
\bigr).
\end{equation}
Since $f(\cdot;\mathbf{z})$ is $\mu$-strongly convex, $L$-smooth
and $\eta_t\leq 1/L$, Lemma~\ref{lem113} yields, whenever
$i_{b,j_{b,t}}\neq n$,
\[
\bigl\|
\mathbf{w}_{t+1}^{(b)}
-
\widetilde{\mathbf{w}}_{t+1}^{(b)}
\bigr\|_2
\leq
\sqrt{1-\mu\eta_t}
\bigl\|
\mathbf{w}_t^{(b)}
-
\widetilde{\mathbf{w}}_t^{(b)}
\bigr\|_2.
\]
If \(i_{b,j_{b,t}}=n\),
the triangle inequality yields
\[
\begin{aligned}
\bigl\|
\mathbf{w}_{t+1}^{(b)}
-
\widetilde{\mathbf{w}}_{t+1}^{(b)}
\bigr\|_2
&\leq
\bigl\|
\bigl(
\mathbf{w}_t^{(b)}
-
\eta_t\nabla f(\mathbf{w}_t^{(b)};\mathbf{z}_n)
\bigr)
-
\bigl(
\widetilde{\mathbf{w}}_t^{(b)}
-
\eta_t\nabla f(\widetilde{\mathbf{w}}_t^{(b)};\mathbf{z}_n)
\bigr)
\bigr\|_2
\\
&\qquad
+
\eta_t
\bigl\|
\nabla f(\widetilde{\mathbf{w}}_t^{(b)};\mathbf{z}_n)
-
\nabla f(\widetilde{\mathbf{w}}_t^{(b)};\widetilde{\mathbf{z}}_n)
\bigr\|_2.
\end{aligned}
\]
The first term on the right is one gradient step on the common example \(\mathbf{z}_n\). Since \(f(\cdot;\mathbf{z}_n)\) is \(\mu\)-strongly convex and \(L\)-smooth and \(\eta_t\le 1/L\), the same contraction as in the case \(i_{b,j_{b,t}}\neq n\) gives
\[
\begin{aligned}
\bigl\|
\mathbf{w}_{t+1}^{(b)}
-
\widetilde{\mathbf{w}}_{t+1}^{(b)}
\bigr\|_2
&\leq
\sqrt{1-\mu\eta_t}
\bigl\|
\mathbf{w}_t^{(b)}
-
\widetilde{\mathbf{w}}_t^{(b)}
\bigr\|_2
+
\eta_t
\bigl\|
\nabla g(\widetilde{\mathbf{w}}_t^{(b)};\mathbf{z}_n)
-
\nabla g(\widetilde{\mathbf{w}}_t^{(b)};\widetilde{\mathbf{z}}_n)
\bigr\|_2,
\end{aligned}
\]
where we have used the identity $\nabla f(\widetilde{\mathbf{w}}_t^{(b)};\mathbf{z}_n)
-
\nabla f(\widetilde{\mathbf{w}}_t^{(b)} ;\widetilde{\mathbf{z}}_n)
=
\nabla g(\widetilde{\mathbf{w}}_t^{(b)};\mathbf{z}_n)
-
\nabla g(\widetilde{\mathbf{w}}_t^{(b)};\widetilde{\mathbf{z}}_n)$ ($r$ is independent of the example).
Hence, the \(G\)-Lipschitz continuity of \(g(\cdot;\mathbf{z})\) implies
\begin{equation*}
\begin{aligned}
&\bigl\|
\mathbf{w}_{t+1}^{(b)}
-
\widetilde{\mathbf{w}}_{t+1}^{(b)}
\bigr\|_2
\leq
\sqrt{1-\mu\eta_t}
\bigl\|
\mathbf{w}_t^{(b)}
-
\widetilde{\mathbf{w}}_t^{(b)}
\bigr\|_2
+
2G\eta_t.
\end{aligned}
\end{equation*}
Combining the two cases yields
\begin{equation}
\label{eq:regularized-recursion-sharp}
\begin{aligned}
&\bigl\|
\mathbf{w}_{t+1}^{(b)}
-
\widetilde{\mathbf{w}}_{t+1}^{(b)}
\bigr\|_2
\leq
\sqrt{1-\mu\eta_t}
\bigl\|
\mathbf{w}_t^{(b)}
-
\widetilde{\mathbf{w}}_t^{(b)}
\bigr\|_2
+
2G\eta_t\mathbb{I}[i_{b,j_{b,t}}=n].
\end{aligned}
\end{equation}
Since
\(\mathbf{w}_1^{(b)}=\widetilde{\mathbf{w}}_1^{(b)}\),
iterating Eq.~\eqref{eq:regularized-recursion-sharp} gives
\begin{equation}
\label{eq:regularized-iterate-sharp}
\bigl\|
\mathbf{w}_t^{(b)}
-
\widetilde{\mathbf{w}}_t^{(b)}
\bigr\|_2
\leq
2G
\sum_{s=1}^{t-1}
\eta_s\prod_{q=s+1}^{t-1}\sqrt{1-\mu\eta_q}
\mathbb{I}[i_{b,j_{b,s}}=n].
\end{equation}
By the triangle inequality, Eq.~\eqref{stab-3} and Eq.~\eqref{eq:regularized-iterate-sharp}, we know
\begin{align*}
\|\Delta_b\|_2
\leq
\frac1{C_T}
\sum_{t=1}^T
a_t
\bigl\|
\mathbf{w}_t^{(b)}
-
\widetilde{\mathbf{w}}_t^{(b)}
\bigr\|_2
\leq
\frac{2G}{C_T}
\sum_{t=2}^T
a_t
\sum_{s=1}^{t-1}
\eta_s
\Biggl(\prod_{q=s+1}^{t-1}\sqrt{1-\mu\eta_q}\Biggr)
\mathbb{I}[i_{b,j_{b,s}}=n].
\end{align*}
 For each fixed \(s\), the index \(t\) runs from \(s+1\) to \(T\), so
\begin{align}
\label{eq123456}
\|\Delta_b\|_2
&\leq
\frac{2G}{C_T}
\sum_{s=1}^{T-1}
\eta_s
\mathbb{I}[i_{b,j_{b,s}}=n]
\sum_{t=s+1}^T
a_t
\prod_{q=s+1}^{t-1}\sqrt{1-\mu\eta_q}
=
\frac{2G}{C_T}
\sum_{s=1}^{T-1}
\eta_s
\omega_{s,T}
\mathbb{I}[i_{b,j_{b,s}}=n],
\end{align}
where we have used the definition of \(\omega_{s,T}\) in Eq.~\eqref{eq:omega-weighted}.
Conditionally on \(\mathbf{r}_b=k\), we know
$$
\mathbb{E}_{(b)}
\bigl[
\mathbb{I}[i_{b,j_{b,s}}=n]
\mid
\mathbf{r}_b=k
\bigr]
=
{k}/{m},
$$
and therefore
\[
\mathbb{E}_{(b)}
\bigl[
\|\Delta_b\|_2
\mid
\mathbf{r}_b=k
\bigr]
\leq
\frac{2Gk}{C_Tm}
\sum_{s=1}^{T-1}
\eta_s
\omega_{s,T}.
\]
Averaging over \(k\) and using \(\mathbb{E}[\mathbf{r}_b]=m/n\) shows $\gamma_1
\leq
\frac{2G}{C_Tn}
\sum_{s=1}^{T-1}
\eta_s
\omega_{s,T}$ as in Eq.~\eqref{eq:regularized-gamma1}.

For the second-order bound, write
\(\xi_s=\mathbb{I}[i_{b,j_{b,s}}=n]\).
Squaring the pointwise estimate
for \(\|\Delta_b\|_2\) gives
\[
\|\Delta_b\|_2^2
\leq
\frac{4G^2}{C_T^2}
\biggl(
\sum_{s=1}^{T-1}
\eta_s
\omega_{s,T}
\xi_s
\biggr)^2.
\]
By Eq.~\eqref{eq1.8888}, expanding the square and taking the
conditional expectation yields (analogous to Eq.~\eqref{stab-1})
\[
\begin{aligned}
\mathbb{E}_{(b)}
\biggl[
\biggl(
\sum_{s=1}^{T-1}
\eta_s
\omega_{s,T}
\xi_s
\biggr)^2
\biggm|
\mathbf{r}_b=k
\biggr]
&=
\biggl(
\frac{k}{m}-\frac{k^2}{m^2}
\biggr)
\sum_{s=1}^{T-1}
\eta_s^2
\omega_{s,T}^2
+
\frac{k^2}{m^2}
\biggl(
\sum_{s=1}^{T-1}
\eta_s
\omega_{s,T}
\biggr)^2.
\end{aligned}
\]
Averaging over \(\mathbf{r}_b\) and using
\eqref{eq:bootstrap-normalized-moments}, we obtain
\[
\begin{aligned}
\gamma_2^2
\leq
\frac{4G^2}{C_T^2}
\biggl(
\frac1n
-
\frac{n+m-1}{mn^2}
\biggr)
\sum_{s=1}^{T-1}
\eta_s^2
\omega_{s,T}^2
+
\frac{4G^2(n+m-1)}{C_T^2mn^2}
\biggl(
\sum_{s=1}^{T-1}
\eta_s
\omega_{s,T}
\biggr)^2,
\end{aligned}
\]
which is Eq.~\eqref{eq:regularized-gamma2}.
\qed

The following lemma shows the convergence of SGD for strongly convex problems. The proof is given in Auxiliary ~\ref{app:influence-sums} for completeness.
\begin{lem}
\label{lem:regularized-selfbound-bag-opt}
Let Assumption~\ref{assum:composite} with $\mu>0$ hold, and let bootstrap  SGD
be as in Definition~\ref{def:bootstrap-sgd} with
$
\eta_t
=
\frac{2}{\mu(t+t_0)},
$
$
t_0\geq 1,
$
and
$
t_0+1\geq\frac{4L}{\mu}.
$
Then $\eta_t\leq 1/(2L)$ for every $t$, and for every branch $b$,
\begin{equation}
\label{eq:selfbound-single-branch}
\begin{aligned}
&\mathbb{E}_A
\bigl[
F_{S_b}(A(S_{I_b}))
-
F_{S_b}(\mathbf{w}^*)
\bigm|
S_b
\bigr]
\leq
\frac{\mu t_0^2\|\mathbf{w}^*\|_2^2}{T(T+2t_0-1)}
+
\frac{8L F_{S_b}(\mathbf{w}^*)}{\mu(T+2t_0-1)}.
\end{aligned}
\end{equation}
\end{lem}

To derive the optimization error and explicit total error bounds, we
require estimates of the weighted influence terms arising in both
analyses. The proof is deferred to the appendix.

\begin{lem}
\label{lem:sum-eta-omega-regularized}
Let
$\eta_t
=
\frac{2}{\mu(t+t_0)},
$ $
a_t=t+t_0-1,
$ $
t_0\geq1,
$ and let
$\omega_{s,T}$ be as in
Eq.~\eqref{eq:omega-weighted}.
Then
\begin{equation}
\label{eq:sum-eta-omega-regularized}
\sum_{s=1}^{T-1}
\eta_s\omega_{s,T}
\leq
\frac{\sqrt{2}\,T(T-1)}{\mu}
\end{equation}
and
\begin{equation}
\label{eq:sum-eta2-omega2-regularized}
\sum_{s=1}^{T-1}
\eta_s^2
\omega_{s,T}^2
\leq
\frac{4T(T-1)(2T-1)}{3\mu^2}.
\end{equation}
\end{lem}


\noindent{\textbf{Proof of Theorem \ref{optim:bootstrap-regularized}}.}
Taking expectation in
Eq.~\eqref{eq:selfbound-single-branch} conditionally on $S$ gives
\begin{equation}
\label{eq:regularized-branch-opt-conditioned}
\begin{aligned}
&\mathbb{E}
\Bigl[
F_{S_b}\bigl(A(S_{I_b})\bigr)
-
F_{S_b}(\mathbf{w}^*)
\Bigm|S
\Bigr]
\leq
\frac{\mu t_0^2\|\mathbf{w}^*\|_2^2}{T(T+2t_0-1)}
+
\frac{
8LF_S(\mathbf{w}^*)
}{
\mu(T+2t_0-1)
}.
\end{aligned}
\end{equation}
Using the same technique as in the proof of
Eq. \eqref{eq123456}, together with
\(
\mathbb{E}\bigl[\mathbb I[j_{b,s}=j]\mid S\bigr]
=
1/m,
\)
we can show that
\begin{equation}
\label{eq:regularized-beta1-pathwise}
\begin{aligned}
\beta_1(S)
&\leq
\frac{2G}{mC_T}
\sum_{s=1}^{T-1}
\eta_s\omega_{s,T},
\end{aligned}
\end{equation}
where $
C_T
={T(T+2t_0-1)}/{2}
$
and $\omega_{s,T}$ is defined in  Eq.~\eqref{eq:omega-weighted}.

Write
$
F_S(w)=G_S(w)+r(w)
$
and
$
F_{S_b}(w)=G_{S_b}(w)+r(w)
$,
where
$
G_S(w)=\frac1n\sum_{i=1}^n g(w;z_i)
$
and
$
G_{S_b}(w)=\frac1m\sum_{j=1}^m g(w;z_{i_{b,j}}).
$
The regularizer term  $r(w)$ cancels, so
$
F_S(w)-F_{S_b}(w)
=
G_S(w)-G_{S_b}(w)
$
for every $w$.
Since $g(\cdot;z)$ is $G$-Lipschitz, the first part of
Lemma~\ref{cor:bootstrap-index-stability}, applied to $g$
rather than to $f$, together with
Eq.~\eqref{eq:regularized-beta1-pathwise},
gives
\[
\begin{aligned}
&\mathbb{E}
\Bigl[
F_S\bigl(A(S_{I_b})\bigr)
-
F_{S_b}\bigl(A(S_{I_b})\bigr)
\Bigm|S
\Bigr]
\leq
G\beta_1(S)
\leq
\frac{2G^2}{mC_T}
\sum_{s=1}^{T-1}
\eta_s\omega_{s,T}.
\end{aligned}
\]
Substituting Eq.~\eqref{eq:sum-eta-omega-regularized} and using
$C_T=T(T+2t_0-1)/2$, we have
\begin{equation}
\label{eq:regularized-bootstrap-discrepancy-pathwise}
\mathbb{E}
\Bigl[
F_S\bigl(A(S_{I_b})\bigr)
-
F_{S_b}\bigl(A(S_{I_b})\bigr)
\Bigm|S
\Bigr]
\leq
\frac{4\sqrt{2}\,G^2(T-1)}
{\mu m(T+2t_0-1)}
\lesssim
\frac{G^2}{\mu m}.
\end{equation}
Combining
Eqs.~\eqref{eq:regularized-branch-opt-conditioned}
and~\eqref{eq:regularized-bootstrap-discrepancy-pathwise}
with Eq.~\eqref{eq:bootstrap-opt-decomp-expect}, and then taking
expectation over $S$, gives
\[
\begin{aligned}
&\mathbb{E}_{S,A}
\bigl[
F_S\bigl(A(S)\bigr)-F_S(\mathbf{w}^*)
\bigr]
\lesssim
\frac{\mu t_0^2\|\mathbf{w}^*\|_2^2}{T(T+2t_0-1)}
+
\frac{
LF(\mathbf{w}^*)
}{
\mu(T+2t_0-1)
}
+
\frac{G^2}{\mu m},
\end{aligned}
\]
where we used
$
\mathbb{E}_S\bigl[F_S(\mathbf{w}^*)\bigr]
=
F(\mathbf{w}^*).
$
Since $t_0$ is independent of $T$ and $T\asymp n$, we know
\[
\frac{t_0^2}{T(T+2t_0-1)}
\lesssim
\frac{t_0^2}{n^2},
\qquad
\frac1{T+2t_0-1}
\lesssim
\frac1n.
\]
Hence we obtain
Eq.~\eqref{eq:bootstrap-regularized-opt-rate}.
\qed


The excess risk bound follows by combining
Theorem~\ref{optim:bootstrap-regularized} with the $\ell_2$-stability
estimate.

\noindent{\textbf{Proof of Corollary
\ref{cor:bootstrap-regularized-excess}}.}
By Theorem~\ref{optim:bootstrap-regularized} and $m\asymp n$, we know
\begin{equation}
\label{eq:bootstrap-regularized-opt-rate10}
\begin{aligned}
&\mathbb{E}_{S,A}
\bigl[
F_S\bigl(A(S)\bigr)-F_S(\mathbf{w}^*)
\bigr]
\lesssim
\frac{\mu t_0^2\|\mathbf{w}^*\|_2^2}{n^2}
+
\frac{LF(\mathbf{w}^*)+G^2}{\mu n}.
\end{aligned}
\end{equation}
With $T\asymp n$, $m\asymp n$ and $t_0$ independent of $T$,
Corollary~\ref{cor:regularized-weighted} and
Lemma~\ref{lem:sum-eta-omega-regularized} give
$
\epsilon_2^2
\lesssim
\frac{G^2}{\mu^2n^2}
\bigl(1+\frac1B\bigr).
$
The generalization gap is then bounded as in the proof of
Corollary~\ref{cor:bootstrap-smooth-excess}.
Adding Eq.~\eqref{eq:bootstrap-regularized-opt-rate10} and using
Eq.~\eqref{eq:excess-risk-decomp-expect} proves
Eq.~\eqref{eq:bootstrap-regularized-excess-l2}.
\qed

\subsection{Proof on Bootstrap Local SGD}


 \subsubsection{Convex Smooth Case}

 We first prove Theorem~\ref{thm:bootstrap-local-smooth}, which gives
the single-branch quantities $\gamma_1$ and $\gamma_2$ for bootstrap local SGD on convex and smooth problems.

\noindent{\textbf{Proof of Theorem \ref{thm:bootstrap-local-smooth}}.}
Let
$\{\mathbf{w}_{u,r,t}^{(b)}\}$ and
$\{\widetilde{\mathbf{w}}_{u,r,t}^{(b)}\}$
denote the coupled bootstrap local SGD iterates on
$S_{I_b}$ and $\widetilde{S}_{I_b}$, respectively, and let
$\{\mathbf{v}_r^{(b)}\}$ and
$\{\widetilde{\mathbf{v}}_r^{(b)}\}$
denote the associated consensus models.
The two executions are coupled using the same bootstrap indices, the
same local stochastic-gradient indices $\{j_{b,u,r,t}\}$, and the same
initialization
$
\mathbf{v}_1^{(b)}
=
\widetilde{\mathbf{v}}_1^{(b)}
=
\boldsymbol{0}.
$
The coupled local updates are
\[
\mathbf{w}_{u,r,t+1}^{(b)}
=
\mathbf{w}_{u,r,t}^{(b)}
-
\eta_{r,t}
\nabla f
\bigl(
\mathbf{w}_{u,r,t}^{(b)};
\mathbf{z}_{i_{b,j_{b,u,r,t}}}
\bigr),
\quad
\widetilde{\mathbf{w}}_{u,r,t+1}^{(b)}
=
\widetilde{\mathbf{w}}_{u,r,t}^{(b)}
-
\eta_{r,t}
\nabla f
\bigl(
\widetilde{\mathbf{w}}_{u,r,t}^{(b)};
\widetilde{\mathbf{z}}_{i_{b,j_{b,u,r,t}}}
\bigr),
\]
and the coupled consensus updates are
\begin{equation}\label{stab-4}
\mathbf{v}_{r+1}^{(b)}
=
\frac1M
\sum_{u=1}^M
\mathbf{w}_{u,r,K+1}^{(b)},
\qquad
\widetilde{\mathbf{v}}_{r+1}^{(b)}
=
\frac1M
\sum_{u=1}^M
\widetilde{\mathbf{w}}_{u,r,K+1}^{(b)}.
\end{equation}
The branch outputs are
\[
A(S_{I_b})
=
\frac1{MRK}
\sum_{u=1}^M
\sum_{r=1}^R
\sum_{t=1}^K
\mathbf{w}_{u,r,t}^{(b)},
\qquad
A(\widetilde{S}_{I_b})
=
\frac1{MRK}
\sum_{u=1}^M
\sum_{r=1}^R
\sum_{t=1}^K
\widetilde{\mathbf{w}}_{u,r,t}^{(b)},
\]
and therefore
\begin{equation}\label{stab-5}
\Delta_b
=
\frac1{MRK}
\sum_{u=1}^M
\sum_{r=1}^R
\sum_{t=1}^K
\bigl(
\mathbf{w}_{u,r,t}^{(b)}
-
\widetilde{\mathbf{w}}_{u,r,t}^{(b)}
\bigr).
\end{equation}
Conditionally on $\mathbf{r}_b=k$, define
$
\xi_{u,r,t}
=
\mathbb{I}
\bigl[
i_{b,j_{b,u,r,t}}=n
\bigr].
$
Since the local stochastic-gradient indices are sampled independently
and uniformly from $[m]$, conditionally on $\mathbf r_b=k$, the
variables
$\{\xi_{u,r,t}:u\in[M],r\in[R],t\in[K]\}$
are mutually independent Bernoulli random variables with parameter
$k/m$. Therefore,
\begin{equation}
\label{eq:local-indicator-moments}
\mathbb E
\left[
\xi_{u,r,t}
\mid
\mathbf r_b=k
\right]
=
\frac{k}{m}.
\end{equation}
Moreover, for any two distinct triples
$(u,r,t)\neq(u',r',t')$, including the case  either 
$u\neq u'$, $r=r'$  or $t=t'$, the corresponding
stochastic-gradient indices are conditionally independent.
Consequently,
\begin{equation}
\label{eq:local-indicator-cross}
\begin{aligned}
\mathbb E
\left[
\xi_{u,r,t}\xi_{u',r',t'}
\mid
\mathbf r_b=k
\right]
=
\mathbb E
\left[
\xi_{u,r,t}
\mid
\mathbf r_b=k
\right]
\mathbb E
\left[
\xi_{u',r',t'}
\mid
\mathbf r_b=k
\right]
=
\frac{k^2}{m^2}.
\end{aligned}
\end{equation}
If $\xi_{u,r,t}=0$, the two local updates use the same observation.
Lemma~\ref{lem113} gives
\[
\big\|
\mathbf w_{u,r,t+1}^{(b)}
-
\widetilde{\mathbf w}_{u,r,t+1}^{(b)}
\big\|_2
\leq
\big\|
\mathbf w_{u,r,t}^{(b)}
-
\widetilde{\mathbf w}_{u,r,t}^{(b)}
\big\|_2.
\]
If $\xi_{u,r,t}=1$, the two local updates use $\mathbf z_i$ and
$\widetilde{\mathbf z}_i$, respectively. Since differentiable
$G$-Lipschitz functions have gradients bounded by $G$, adding and
subtracting the update evaluated at the same observation and applying
Lemma~\ref{lem113} yields
\[
\begin{aligned}
&\big\|
\mathbf w_{u,r,t+1}^{(b)}
-
\widetilde{\mathbf w}_{u,r,t+1}^{(b)}
\big\|_2
\leq
\big\|
\mathbf w_{u,r,t}^{(b)}
-
\widetilde{\mathbf w}_{u,r,t}^{(b)}
\big\|_2
+
2G\eta_{r,t}.
\end{aligned}
\]
Thus, in both cases, we have
\begin{equation}
\label{eq:local-one-step}
\begin{aligned}
&\big\|
\mathbf w_{u,r,t+1}^{(b)}
-
\widetilde{\mathbf w}_{u,r,t+1}^{(b)}
\big\|_2
\leq
\big\|
\mathbf w_{u,r,t}^{(b)}
-
\widetilde{\mathbf w}_{u,r,t}^{(b)}
\big\|_2
+
2G\eta_{r,t}\xi_{u,r,t}.
\end{aligned}
\end{equation}
Since all machines start communication round $r$ from the same
consensus point, i.e.,
$
\mathbf w_{u,r,1}^{(b)}
=
\mathbf v_r^{(b)}
$ and $
\widetilde{\mathbf w}_{u,r,1}^{(b)}
=
\widetilde{\mathbf v}_r^{(b)}.
$
Iterating Eq.~\eqref{eq:local-one-step} within communication round $r$
gives
\begin{equation}
\label{eq:local-within-round}
\begin{aligned}
&\big\|
\mathbf w_{u,r,t}^{(b)}
-
\widetilde{\mathbf w}_{u,r,t}^{(b)}
\big\|_2
\leq
\big\|
\mathbf v_r^{(b)}
-
\widetilde{\mathbf v}_r^{(b)}
\big\|_2
+
2G
\sum_{s=1}^{t-1}
\eta_{r,s}\xi_{u,r,s}.
\end{aligned}
\end{equation}
By Eq.~\eqref{stab-4}, we know
\begin{equation}\label{stab-6}
\begin{aligned}
\big\|
\mathbf v_{r+1}^{(b)}
-
\widetilde{\mathbf v}_{r+1}^{(b)}
\big\|_2
&=
\Big\|
\frac1M
\sum_{u=1}^M
\big(
\mathbf w_{u,r,K+1}^{(b)}
-
\widetilde{\mathbf w}_{u,r,K+1}^{(b)}
\big)
\Big\|_2\leq
\frac1M
\sum_{u=1}^M
\big\|
\mathbf w_{u,r,K+1}^{(b)}
-
\widetilde{\mathbf w}_{u,r,K+1}^{(b)}
\big\|_2.
\end{aligned}
\end{equation}
It follows from Eq.~\eqref{eq:local-within-round} with $t=K+1$ that
\begin{equation}
\label{eq:local-consensus-recursion1}
\begin{aligned}
&\big\|
\mathbf v_{r+1}^{(b)}
-
\widetilde{\mathbf v}_{r+1}^{(b)}
\big\|_2
\leq
\big\|
\mathbf v_r^{(b)}
-
\widetilde{\mathbf v}_r^{(b)}
\big\|_2
+
\frac{2G}{M}
\sum_{u=1}^M
\sum_{t=1}^K
\eta_{r,t}\xi_{u,r,t}.
\end{aligned}
\end{equation}
Since
$
\mathbf v_1^{(b)}
=
\widetilde{\mathbf v}_1^{(b)}
=
\boldsymbol0,
$
iterating Eq.~\eqref{eq:local-consensus-recursion1} over the communication
rounds yields
\begin{equation}
\label{eq:local-consensus-unfolded}
\begin{aligned}
&\big\|
\mathbf v_r^{(b)}
-
\widetilde{\mathbf v}_r^{(b)}
\big\|_2
\leq
\frac{2G}{M}
\sum_{r'=1}^{r-1}
\sum_{u=1}^M
\sum_{t=1}^K
\eta_{r',t}\xi_{u,r',t}.
\end{aligned}
\end{equation}
By Eq.~\eqref{stab-5}, we know
\[
\begin{aligned}
\|\Delta_b\|_2
&=
\Big\|
\frac1{MRK}
\sum_{u=1}^M
\sum_{r=1}^R
\sum_{t=1}^K
\big(
\mathbf w_{u,r,t}^{(b)}
-
\widetilde{\mathbf w}_{u,r,t}^{(b)}
\big)
\Big\|_2
\leq
\frac1{MRK}
\sum_{u=1}^M
\sum_{r=1}^R
\sum_{t=1}^K
\big\|
\mathbf w_{u,r,t}^{(b)}
-
\widetilde{\mathbf w}_{u,r,t}^{(b)}
\big\|_2.
\end{aligned}
\]
Substituting Eqs.~\eqref{eq:local-within-round} and \eqref{eq:local-consensus-unfolded}, we get
\begin{align}
\|\Delta_b\|_2
&\leq
\frac1{RK}
\sum_{r=1}^R
K
\big\|
\mathbf v_r^{(b)}
-
\widetilde{\mathbf v}_r^{(b)}
\big\|_2
+
\frac{2G}{MRK}
\sum_{u=1}^M
\sum_{r=1}^R
\sum_{t=1}^K
\sum_{s=1}^{t-1}
\eta_{r,s}\xi_{u,r,s}
\nonumber\\
&\leq
\frac{2G}{MRK}
\sum_{r=1}^R
K
\sum_{r'=1}^{r-1}
\sum_{u=1}^M
\sum_{t=1}^K
\eta_{r',t}\xi_{u,r',t}
+
\frac{2G}{MRK}
\sum_{u=1}^M
\sum_{r=1}^R
\sum_{t=1}^K
\sum_{s=1}^{t-1}
\eta_{r,s}\xi_{u,r,s}
\nonumber\\
&=
\frac{2G}{MRK}
\sum_{r=1}^R
\sum_{u=1}^M
\sum_{t=1}^K
K(R-r)
\eta_{r,t}\xi_{u,r,t}
+
\frac{2G}{MRK}
\sum_{u=1}^M
\sum_{r=1}^R
\sum_{t=1}^K
(K-t)
\eta_{r,t}\xi_{u,r,t}
\nonumber\\
&=
\frac{2G}{MRK}
\sum_{u=1}^M
\sum_{r=1}^R
\sum_{t=1}^K
\eta_{r,t}
N_{r,t}
\xi_{u,r,t},
\label{eq:local-output-pathwise}
\end{align}
where we have used $
N_{r,t}=K(R-r)+K-t
.$
Conditionally on $\mathbf r_b=k$, taking expectation in
Eq.~\eqref{eq:local-output-pathwise} and using
Eq.~\eqref{eq:local-indicator-moments} gives
\[
\begin{aligned}
\mathbb E_{(b)}
\left[
\|\Delta_b\|_2
\mid
\mathbf r_b=k
\right]
&\leq
\frac{2G}{MRK}
\sum_{u=1}^M
\sum_{r=1}^R
\sum_{t=1}^K
\eta_{r,t}
N_{r,t}
\frac{k}{m}
=
\frac{2Gk}{mRK}
\sum_{r=1}^R
\sum_{t=1}^K
\eta_{r,t}
N_{r,t}.
\end{aligned}
\]
Averaging over $\mathbf r_b$ and using
$
\mathbb E[\mathbf r_b]=\frac mn
$, we have
$\gamma_1
\leq
\frac{2G}{RKn}
\sum_{r=1}^R
\sum_{t=1}^K
\eta_{r,t}
N_{r,t},$
which proves Eq.~\eqref{eq:local-gamma1}.


Conditionally on $\mathbf r_b=k$,
it yields from Eqs.~\eqref{eq:local-indicator-moments} and~\eqref{eq:local-indicator-cross} that
\[
\begin{aligned}
&\mathbb E
\biggl[
\biggl(
\sum_{u=1}^M
\sum_{r=1}^R
\sum_{t=1}^K
\eta_{r,t}
N_{r,t}
\xi_{u,r,t}
\biggr)^2
\biggm|
\mathbf r_b=k
\biggr]
=
M
\bigg(
\frac{k}{m}-\frac{k^2}{m^2}
\bigg)
\sum_{r=1}^R
\sum_{t=1}^K
\eta_{r,t}^2
N_{r,t}^2
+
M^2
\frac{k^2}{m^2}
\bigg(
\sum_{r=1}^R
\sum_{t=1}^K
\eta_{r,t}N_{r,t}
\bigg)^2.
\end{aligned}
\]
Applying Eq.~\eqref{eq:local-output-pathwise} gives
\begin{multline}
\mathbb E_{(b)}
\left[
\|\Delta_b\|_2^2
\mid
\mathbf r_b=k
\right]
\leq
\frac{4G^2}{R^2K^2M}
\bigg(
\frac{k}{m}-\frac{k^2}{m^2}
\bigg)
\sum_{r=1}^R
\sum_{t=1}^K
\eta_{r,t}^2N_{r,t}^2
+
\frac{4G^2}{R^2K^2}
\frac{k^2}{m^2}
\bigg(
\sum_{r=1}^R
\sum_{t=1}^K
\eta_{r,t}
N_{r,t}
\bigg)^2.\notag
\end{multline}
Using Eq.~\eqref{eq:bootstrap-normalized-moments} and
averaging the above inequality over
$\mathbf r_b$ proves Eq.~\eqref{eq:local-gamma2}.
\qed

Conditionally on $S_b$, every local machine samples from the same
empirical objective $F_{S_b}$. The stochastic gradients are unbiased
for $\nabla F_{S_b}$, and $G$-Lipschitz continuity yields variance at
most $G^2$. Lemma~18 of \cite{LeiSunLiu2025} applied to $F_{S_b}$
therefore gives the following bound.

\begin{lem}
\label{lem:local-sgd-bag-optimization}
Suppose that $f(\cdot;\mathbf{z})$ is convex, $L$-smooth and
$G$-Lipschitz continuous for every $\mathbf{z}\in\mathcal{Z}$.
Let bootstrap local SGD use the constant step size
$
0<\eta\leq1/{(4L)}.
$
Then, conditionally on $S_b$,
\begin{equation}
\label{eq:local-bag-optimization}
\begin{aligned}
&\mathbb{E}_A
\left[
F_{S_b}\bigl(A(S_{I_b})\bigr)
-
F_{S_b}(\mathbf{w}^*)
\,\middle|\,
S_b
\right]
\lesssim
\frac{\|\mathbf{w}^*\|_2^2}{\eta RK}
+
\frac{\eta G^2}{M}
+
L(K-1)\eta^2G^2.
\end{aligned}
\end{equation}
\end{lem}


The $\ell_2$ expectation--variance decomposition for local SGD is
developed in the proof of
\cite[Theorem~9]{LeiSunLiu2025}.
The same argument is applied to the uniformly averaged output in the
proof of
\cite[Theorem~10]{LeiSunLiu2025},
where gradient-difference terms are controlled by empirical risks via
self-bounding.
Under Assumption~\ref{assum:composite} with $r\equiv 0$,
differentiability and $G$-Lipschitz continuity imply
$\|\nabla f(\mathbf{w};\mathbf{z})\|_2\leq G$, and hence
$
\bigl\|
\nabla f(\mathbf{w};\mathbf{z})
-
\nabla f(\mathbf{w}';\mathbf{z}')
\bigr\|_2
\leq 2G.
$
This uniform estimate removes the empirical risks from the bound.
Conditionally on $S$, the coordinates of $S_{I_b}$ are i.i.d.\ draws
from the uniform distribution over $S$, so the same argument applies
with sample size $m$.

\begin{lem}
\label{lem:bootstrap-local-index-stability-smooth}
Let Assumption~\ref{assum:composite} with $r\equiv 0$ hold, and let bootstrap
local SGD be as in Definition~\ref{def:bootstrap-local-sgd} with
constant step size $0<\eta\leq2/L$. Fix an original sample $S$.
Then
\begin{equation}
\label{eq:bootstrap-local-beta2-lipschitz}
\beta_2^2(S)
\lesssim
G^2\eta^2
\bigg(
\frac{RK}{mM}
+
\frac{K^2R^2}{m^2}
\bigg).
\end{equation}
\end{lem}


 \noindent{\textbf{Proof of Theorem \ref{optim:bootstrap-local-smooth}}.}
Taking expectation in
Lemma~\ref{lem:local-sgd-bag-optimization} gives
\begin{equation}
\label{eq:bootstrap-local-beta2-lipschitz1212}
\begin{aligned}
&\mathbb{E}_{S,A}
\bigl[
F_{S_b}\bigl(A(S_{I_b})\bigr)
-
F_{S_b}(\mathbf{w}^*)
\bigr]
\lesssim
\frac{\|\mathbf{w}^*\|_2^2}{\eta RK}
+
\frac{\eta G^2}{M}
+
L(K-1)\eta^2G^2
\lesssim
\frac{\|\mathbf{w}^*\|_2^2+(1+L)G^2}{\sqrt n}.
\end{aligned}
\end{equation}
The last comparison uses
$\eta\asymp M/\sqrt n$,
$RK\asymp n/M$,
$M\lesssim\sqrt n$
and
$(K-1)M^2\lesssim\sqrt n$.
Lemma~\ref{lem:bootstrap-local-index-stability-smooth}
and the same choices of $\eta$ and $RK$ yield
\[
\beta_2^2(S)
\lesssim
G^2
\Bigl(
\frac1m+\frac n{m^2}
\Bigr).
\]
By Eq.~\eqref{eq:bootstrap-discrepancy-gamma} and
$\gamma\asymp L\sqrt n$, we have
$L/\gamma\asymp n^{-1/2}$ and $L+\gamma\asymp L\sqrt n$, hence
\[
\begin{aligned}
&\mathbb{E}_{S,A}
\bigl[
F_S\bigl(A(S_{I_b})\bigr)
-
F_{S_b}\bigl(A(S_{I_b})\bigr)
\bigr]
\lesssim
\frac1{\sqrt n}
\mathbb{E}_{S,A}
\bigl[
F_{S_b}\bigl(A(S_{I_b})\bigr)
\bigr]
+
L\sqrt n\,\beta_2^2(S).
\end{aligned}
\]
The second term is
$
LG^2\sqrt n\bigl(1/m+n/m^2\bigr).
$
Eq.~\eqref{eq:bootstrap-local-beta2-lipschitz1212} implies
\[
\frac1{\sqrt n}
\mathbb{E}_{S,A}
\bigl[
F_{S_b}\bigl(A(S_{I_b})\bigr)
\bigr]
\lesssim
\frac{F(\mathbf{w}^*)}{\sqrt n}
+
\frac{\|\mathbf{w}^*\|_2^2+(1+L)G^2}{n}.
\]
Since the first term on the right-hand side of
Eq.~\eqref{eq:bootstrap-opt-decomp-expect} is non-positive,
combining the estimates above proves
Eq.~\eqref{eq:bootstrap-local-opt-rate}.
\qed

We now derive the excess risk from
Theorem~\ref{optim:bootstrap-local-smooth} and the $\ell_2$-stability
bound.

\noindent{\textbf{Proof of Corollary
\ref{cor:bootstrap-local-smooth-excess}}.}
Under $m\asymp n$, Theorem~\ref{optim:bootstrap-local-smooth} gives
\begin{equation}
\label{eq:bootstrap-local-opt-rate-m}
\begin{aligned}
&\mathbb{E}_{S,A}
\bigl[
F_S\bigl(A(S)\bigr)-F_S(\mathbf{w}^*)
\bigr]
\lesssim
\frac{\|\mathbf{w}^*\|_2^2+F(\mathbf{w}^*)+(1+L)G^2}{\sqrt n},
\end{aligned}
\end{equation}
where
$
LG^2\sqrt n\bigl(1/m+n/m^2\bigr)
$
reduces to a multiple of $LG^2/\sqrt n$.
Let $h=(r-1)K+t$. Then
$N_{r,t}=K(R-r)+(K-t)=RK-h$, so
\[
\sum_{r=1}^R\sum_{t=1}^K
\eta N_{r,t}
=
\frac{\eta RK(RK-1)}2
\quad\text{and}\quad
\sum_{r=1}^R\sum_{t=1}^K
\eta^2N_{r,t}^2
=
\frac{\eta^2 RK(RK-1)(2RK-1)}6.
\]
With $\eta\asymp M n^{-1/2}$, $RK\asymp n/M$ and $m\asymp n$,
the second bound of
Corollary~\ref{cor:bootstrap-local-ensemble} therefore gives
$
\epsilon_2^2
\lesssim
G^2
\bigl(
\frac1n+\frac1{Bn}
\bigr).
$
The generalization gap is then bounded as in the proof of
Corollary~\ref{cor:bootstrap-smooth-excess}.
Adding Eq.~\eqref{eq:bootstrap-local-opt-rate-m} and
using Eq.~\eqref{eq:excess-risk-decomp-expect} proves
Eq.~\eqref{eq:bootstrap-local-smooth-excess-l2}.
\qed

\subsubsection{Strongly Convex Case}

We next prove Theorem~\ref{thm:regularized-bootstrap-local}, which bounds the single-branch quantities $\gamma_1$ and $\gamma_2$ for strongly convex bootstrap local SGD.

\noindent{\textbf{Proof of Theorem \ref{thm:regularized-bootstrap-local}}.}
The coupled local iterates
\(\{\mathbf{w}_{u,r,t}^{(b)}\}\),
\(\{\widetilde{\mathbf{w}}_{u,r,t}^{(b)}\}\)
and the consensus models
\(\{\mathbf{v}_r^{(b)}\}\),
\(\{\widetilde{\mathbf{v}}_r^{(b)}\}\)
are constructed as in the proof of
Theorem~\ref{thm:bootstrap-local-smooth}.
In the strongly convex case, the outputs are the corresponding weighted averages with
\(a_{r,t}=(r-1)K+t+t_0\) and
$
C_{R,K}
={RK\bigl(RK+2t_0+1\bigr)}/{2},
$
so
\begin{equation*}
\label{eq:regularized1212}
\Delta_b
=
\frac1{MC_{R,K}}
\sum_{u=1}^M
\sum_{r=1}^R
\sum_{t=1}^K
a_{r,t}
\bigl(
\mathbf{w}_{u,r,t}^{(b)}
-
\widetilde{\mathbf{w}}_{u,r,t}^{(b)}
\bigr).
\end{equation*}
If $\xi_{u,r,t}=0$, both updates use the same sample. The map $f(\cdot;\mathbf{z})$ is $\mu$-strongly convex and $L$-smooth,
and $\eta_{r,t}\leq 1/L$.
Lemma~\ref{lem113} therefore  implies
\[
\big\|
\mathbf w_{u,r,t+1}^{(b)}
-
\widetilde{\mathbf w}_{u,r,t+1}^{(b)}
\big\|_2
\leq
\sqrt{1-\mu\eta_{r,t}}
\big\|
\mathbf w_{u,r,t}^{(b)}
-
\widetilde{\mathbf w}_{u,r,t}^{(b)}
\big\|_2.
\]
If $\xi_{u,r,t}=1$, the update on $S_{I_b}$ uses $\mathbf z_n$ and the update on $\widetilde S_{I_b}$ uses $\widetilde{\mathbf z}_n$:
\[
\mathbf w_{u,r,t+1}^{(b)}
=
\mathbf w_{u,r,t}^{(b)}
-
\eta_{r,t}
\nabla f\bigl(\mathbf w_{u,r,t}^{(b)};\mathbf z_n\bigr),
\qquad
\widetilde{\mathbf w}_{u,r,t+1}^{(b)}
=
\widetilde{\mathbf w}_{u,r,t}^{(b)}
-
\eta_{r,t}
\nabla f\bigl(\widetilde{\mathbf w}_{u,r,t}^{(b)};\widetilde{\mathbf z}_n\bigr).
\]
Adding and subtracting
$\eta_{r,t}\nabla f\bigl(\widetilde{\mathbf w}_{u,r,t}^{(b)};\mathbf z_n\bigr)$
and applying Lemma~\ref{lem113} to the two steps that use $\mathbf z_n$, we obtain
\begin{align*}
\big\|
\mathbf w_{u,r,t+1}^{(b)}
-
\widetilde{\mathbf w}_{u,r,t+1}^{(b)}
\big\|_2
&\leq
\sqrt{1-\mu\eta_{r,t}}
\big\|
\mathbf w_{u,r,t}^{(b)}
-
\widetilde{\mathbf w}_{u,r,t}^{(b)}
\big\|_2
+
\eta_{r,t}
\big\|
\nabla f
\bigl(
\widetilde{\mathbf w}_{u,r,t}^{(b)};
\mathbf z_n
\bigr)
-
\nabla f
\bigl(
\widetilde{\mathbf w}_{u,r,t}^{(b)};
\widetilde{\mathbf z}_n
\bigr)
\big\|_2
\\
&=
\sqrt{1-\mu\eta_{r,t}}
\big\|
\mathbf w_{u,r,t}^{(b)}
-
\widetilde{\mathbf w}_{u,r,t}^{(b)}
\big\|_2
+
\eta_{r,t}
\big\|
\nabla g
\bigl(
\widetilde{\mathbf w}_{u,r,t}^{(b)};
\mathbf z_n
\bigr)
-
\nabla g
\bigl(
\widetilde{\mathbf w}_{u,r,t}^{(b)};
\widetilde{\mathbf z}_n
\bigr)
\big\|_2
\\
&\leq
\sqrt{1-\mu\eta_{r,t}}
\big\|
\mathbf w_{u,r,t}^{(b)}
-
\widetilde{\mathbf w}_{u,r,t}^{(b)}
\big\|_2
+
2G\eta_{r,t},
\end{align*}
where the equality holds because $r$ does not depend on the sample and the last inequality holds because $g(\cdot;\mathbf z)$ is $G$-Lipschitz, so $\|\nabla g(\mathbf w;\mathbf z)\|_2\le G$. 
Hence, in both cases, we have
\begin{equation}
\label{eq:regularized-local-one-step}
\big\|
\mathbf w_{u,r,t+1}^{(b)}
-
\widetilde{\mathbf w}_{u,r,t+1}^{(b)}
\big\|_2
\leq
\sqrt{1-\mu\eta_{r,t}}
\big\|
\mathbf w_{u,r,t}^{(b)}
-
\widetilde{\mathbf w}_{u,r,t}^{(b)}
\big\|_2
+
2G\eta_{r,t}\xi_{u,r,t}.
\end{equation}
Every machine starts round $r$ from the same consensus point, so
$\mathbf w_{u,r,1}^{(b)}=\mathbf v_r^{(b)}$
and
$\widetilde{\mathbf w}_{u,r,1}^{(b)}=\widetilde{\mathbf v}_r^{(b)}$.
Starting from
$\mathbf w_{u,r,1}^{(b)}=\mathbf v_r^{(b)}$
and iterating Eq.~\eqref{eq:regularized-local-one-step} yields
\begin{equation}
\label{eq:regularized-local-within-round}
\begin{aligned}
\big\|
\mathbf w_{u,r,t}^{(b)}
-
\widetilde{\mathbf w}_{u,r,t}^{(b)}
\big\|_2
&\leq
\biggl(
\prod_{s=1}^{t-1}
\sqrt{1-\mu\eta_{r,s}}
\biggr)
\big\|
\mathbf v_r^{(b)}
-
\widetilde{\mathbf v}_r^{(b)}
\big\|_2+
2G
\sum_{s=1}^{t-1}
\eta_{r,s}
\biggl(
\prod_{q=s+1}^{t-1}
\sqrt{1-\mu\eta_{r,q}}
\biggr)
\xi_{u,r,s}.
\end{aligned}
\end{equation}
Eq.~\eqref{stab-6} shows
\[
\big\|
\mathbf v_{r+1}^{(b)}
-
\widetilde{\mathbf v}_{r+1}^{(b)}
\big\|_2
\leq
\frac1M
\sum_{u=1}^M
\big\|
\mathbf w_{u,r,K+1}^{(b)}
-
\widetilde{\mathbf w}_{u,r,K+1}^{(b)}
\big\|_2.
\]
By taking $t=K+1$ in Eq.~\eqref{eq:regularized-local-within-round}, we get
\begin{align}
\big\|
\mathbf v_{r+1}^{(b)}
-
\widetilde{\mathbf v}_{r+1}^{(b)}
\big\|_2
&\leq
\biggl(
\prod_{t=1}^K
\sqrt{1-\mu\eta_{r,t}}
\biggr)
\big\|
\mathbf v_r^{(b)}
-
\widetilde{\mathbf v}_r^{(b)}
\big\|_2
+
\frac{2G}{M}
\sum_{u=1}^M
\sum_{t=1}^K
\eta_{r,t}
\biggl(
\prod_{q=t+1}^K
\sqrt{1-\mu\eta_{r,q}}
\biggr)
\xi_{u,r,t}.
\label{eq:regularized-local-consensus}
\end{align}
Since
$\mathbf v_1^{(b)}=\widetilde{\mathbf v}_1^{(b)}=\boldsymbol 0$,
iterating Eq.~\eqref{eq:regularized-local-consensus} and using the definition of
$\chi^{\mathrm{local}}$
gives, for every $r\in[R]$,
\begin{equation}
\label{eq:regularized-local-consensus-unfolded1}
\begin{aligned}
\big\|
\mathbf v_r^{(b)}
-
\widetilde{\mathbf v}_r^{(b)}
\big\|_2
&\leq
\frac{2G}{M}
\sum_{u=1}^M
\sum_{r'=1}^{r-1}
\sum_{t'=1}^K
\eta_{r',t'}
\chi_{(r',t'),(r,1)}^{\mathrm{local}}
\xi_{u,r',t'}.
\end{aligned}
\end{equation}
Substituting Eq.~\eqref{eq:regularized-local-consensus-unfolded1} into
Eq.~\eqref{eq:regularized-local-within-round} yields
\begin{align}
\big\|
\mathbf w_{u,r,t}^{(b)}
-
\widetilde{\mathbf w}_{u,r,t}^{(b)}
\big\|_2
&\leq
\frac{2G}{M}
\sum_{v=1}^M
\sum_{r'=1}^{r-1}
\sum_{t'=1}^K
\eta_{r',t'}
\chi_{(r',t'),(r,1)}^{\mathrm{local}}
\biggl(
\prod_{s=1}^{t-1}
\sqrt{1-\mu\eta_{r,s}}
\biggr)
\xi_{v,r',t'}
\nonumber\\
&\quad+
2G
\sum_{t'=1}^{t-1}
\eta_{r,t'}
\biggl(
\prod_{q=t'+1}^{t-1}
\sqrt{1-\mu\eta_{r,q}}
\biggr)
\xi_{u,r,t'}.
\label{eq:regularized-local-arbitrary-iterate-first}
\end{align}
For $r'<r$ and $t'\in[K]$, we have
\[
\chi_{(r',t'),(r,1)}^{\mathrm{local}}
=
\prod_{\ell=(r'-1)K+t'+1}^{(r-1)K}
\sqrt{1-\frac{4}{\ell+t_0}}
\]
and
\begin{align*}
\prod_{s=1}^{t-1}
\sqrt{1-\mu\eta_{r,s}}
&=
\prod_{s=1}^{t-1}
\sqrt{
1-\frac{4}{(r-1)K+s+t_0}
}
=
\prod_{\ell=(r-1)K+1}^{(r-1)K+t-1}
\sqrt{1-\frac{4}{\ell+t_0}}.
\end{align*}
Hence
\begin{align}
\chi_{(r',t'),(r,1)}^{\mathrm{local}}
\prod_{s=1}^{t-1}
\sqrt{1-\mu\eta_{r,s}}
&=
\prod_{\ell=(r'-1)K+t'+1}^{(r-1)K+t-1}
\sqrt{1-\frac{4}{\ell+t_0}}
=
\chi_{(r',t'),(r,t)}^{\mathrm{local}}.
\label{eq:regularized-local-consensus-to-local-contraction}
\end{align}
In the same round,
\begin{align}
\prod_{q=t'+1}^{t-1}
\sqrt{1-\mu\eta_{r,q}}
&=
\prod_{q=t'+1}^{t-1}
\sqrt{
1-\frac{4}{(r-1)K+q+t_0}
}
=
\prod_{\ell=(r-1)K+t'+1}^{(r-1)K+t-1}
\sqrt{1-\frac{4}{\ell+t_0}}
=
\chi_{(r,t'),(r,t)}^{\mathrm{local}}.
\label{eq:regularized-local-within-round-contraction}
\end{align}
Substituting
Eqs.~\eqref{eq:regularized-local-consensus-to-local-contraction},~\eqref{eq:regularized-local-within-round-contraction} into
Eq.~\eqref{eq:regularized-local-arbitrary-iterate-first} gives
\begin{align}
\big\|
\mathbf w_{u,r,t}^{(b)}
-
\widetilde{\mathbf w}_{u,r,t}^{(b)}
\big\|_2
&\leq
\frac{2G}{M}
\sum_{v=1}^M
\sum_{r'=1}^{r-1}
\sum_{t'=1}^K
\eta_{r',t'}
\chi_{(r',t'),(r,t)}^{\mathrm{local}}
\xi_{v,r',t'}+
2G
\sum_{t'=1}^{t-1}
\eta_{r,t'}
\chi_{(r,t'),(r,t)}^{\mathrm{local}}
\xi_{u,r,t'}.
\label{eq:regularized-local-arbitrary-iterate}
\end{align}
The branch outputs satisfy
\[
\Delta_b
=
\frac1{MC_{R,K}}
\sum_{u=1}^M
\sum_{r=1}^R
\sum_{t=1}^K
a_{r,t}
\bigl(
\mathbf w_{u,r,t}^{(b)}
-
\widetilde{\mathbf w}_{u,r,t}^{(b)}
\bigr)\Longrightarrow
\|\Delta_b\|_2
\leq
\frac1{MC_{R,K}}
\sum_{u=1}^M
\sum_{r=1}^R
\sum_{t=1}^K
a_{r,t}
\big\|
\mathbf w_{u,r,t}^{(b)}
-
\widetilde{\mathbf w}_{u,r,t}^{(b)}
\big\|_2.
\]
Inserting Eq.~\eqref{eq:regularized-local-arbitrary-iterate} and changing the order of summation, we obtain
\begin{align*}
&\|\Delta_b\|_2\\
&\!\leq\!
\frac{2G}{M^2C_{R,K}}
\!\sum_{u=1}^M
\!\sum_{r=1}^R
\!\sum_{t=1}^K
a_{r,t}\!
\!\sum_{v=1}^M
\!\sum_{r'=1}^{r-1}
\!\sum_{t'=1}^K
\eta_{r',t'}
\chi_{(r',t'),(r,t)}^{\mathrm{local}}
\xi_{v,r',t'}
\!+\!
\frac{2G}{MC_{R,K}}
\!\sum_{u=1}^M
\!\sum_{r=1}^R
\!\sum_{t=1}^K
a_{r,t}
\sum_{t'=1}^{t-1}
\eta_{r,t'}
\chi_{(r,t'),(r,t)}^{\mathrm{local}}
\xi_{u,r,t'}
\nonumber\\
&\!=\!\!
\frac{2G}{MC_{R,K}}
\sum_{v=1}^M
\!\sum_{r'=1}^{R}
\!\sum_{t'=1}^K
\eta_{r',t'}
\xi_{v,r',t'}
\!\sum_{r=r'+1}^R
\!\sum_{t=1}^K
a_{r,t}\!
\chi_{(r',t'),(r,t)}^{\mathrm{local}}
\!+\!
\frac{2G}{MC_{R,K}}
\!\sum_{u=1}^M
\!\sum_{r=1}^R
\!\sum_{t'=1}^K
\eta_{r,t'}
\xi_{u,r,t'}
\!\sum_{t=t'+1}^K
a_{r,t}
\chi_{(r,t'),(r,t)}^{\mathrm{local}}
\nonumber\\
&=
\frac{2G}{MC_{R,K}}
\sum_{u=1}^M
\sum_{r=1}^R
\sum_{t=1}^K
\eta_{r,t}
\xi_{u,r,t}
\bigg[
\sum_{t'=t+1}^K
a_{r,t'}
\chi_{(r,t),(r,t')}^{\mathrm{local}}
+
\sum_{r'=r+1}^R
\sum_{t'=1}^K
a_{r',t'}
\chi_{(r,t),(r',t')}^{\mathrm{local}}
\bigg],
\end{align*}
where the last equality follows by relabeling $(v,r',t')$ and
$(r,t)$ in the first term as $(u,r,t)$ and $(r',t')$, respectively,
and interchanging $t$ and $t'$ in the second term.
It follows directly from the definition of
$\Omega_{r,t}^{\mathrm{local}}$ that
\begin{equation}
\label{eq:regularized-local-output-pathwise}
\|\Delta_b\|_2
\leq
\frac{2G}{MC_{R,K}}
\sum_{u=1}^M
\sum_{r=1}^R
\sum_{t=1}^K
\eta_{r,t}
\Omega_{r,t}^{\mathrm{local}}
\xi_{u,r,t}.
\end{equation}
Applying Eqs. \eqref{eq:local-indicator-moments} and \eqref{eq:regularized-local-output-pathwise} gives
\[
\begin{aligned}
\mathbb E_{(b)}
\left[
\|\Delta_b\|_2
\mid
\mathbf r_b=k
\right]
&\leq
\frac{2G}{MC_{R,K}}
\sum_{u=1}^M
\sum_{r=1}^R
\sum_{t=1}^K
\eta_{r,t}
\Omega_{r,t}^{\mathrm{local}}
\frac{k}{m}
=
\frac{2Gk}{mC_{R,K}}
\sum_{r=1}^R
\sum_{t=1}^K
\eta_{r,t}
\Omega_{r,t}^{\mathrm{local}}.
\end{aligned}
\]
Since
$
\mathbb E[\mathbf r_b]
=
\frac mn,
$
averaging over $\mathbf r_b$ proves
Eq.~\eqref{eq:regularized-local-gamma1}.

For the second-order bound, Eqs.~\eqref{eq:local-indicator-moments} and~\eqref{eq:local-indicator-cross} yield
\begin{multline*}
\mathbb E_{(b)}
\biggl[
\biggl(
\sum_{u=1}^M
\sum_{r=1}^R
\sum_{t=1}^K
\eta_{r,t}
\Omega_{r,t}^{\mathrm{local}}
\xi_{u,r,t}
\biggr)^2
\biggm|
\mathbf r_b=k
\biggr]
\\
=
M
\bigg(
\frac{k}{m}
-
\frac{k^2}{m^2}
\bigg)
\sum_{r=1}^R
\sum_{t=1}^K
\eta_{r,t}^2
\left(
\Omega_{r,t}^{\mathrm{local}}
\right)^2
+
M^2
\frac{k^2}{m^2}
\bigg(
\sum_{r=1}^R
\sum_{t=1}^K
\eta_{r,t}
\Omega_{r,t}^{\mathrm{local}}
\bigg)^2.
\end{multline*}
Combining this with
Eq.~\eqref{eq:regularized-local-output-pathwise}, we get
\[
\begin{aligned}
\mathbb E_{(b)}
\left[
\|\Delta_b\|_2^2
\mid
\mathbf r_b=k
\right]
&\leq
\frac{4G^2}{MC_{R,K}^2}
\bigg(
\frac{k}{m}
-
\frac{k^2}{m^2}
\bigg)
\sum_{r=1}^R
\sum_{t=1}^K
\eta_{r,t}^2
\left(
\Omega_{r,t}^{\mathrm{local}}
\right)^2
+
\frac{4G^2}{C_{R,K}^2}
\frac{k^2}{m^2}
\bigg(
\sum_{r=1}^R
\sum_{t=1}^K
\eta_{r,t}
\Omega_{r,t}^{\mathrm{local}}
\bigg)^2.
\end{aligned}
\]
Taking the expectation w.r.t. $\mathbf r_b$ and using
Eq.~\eqref{eq:bootstrap-normalized-moments} gives
Eq.~\eqref{eq:regularized-local-gamma2}.
\qed

The next lemma is Lemma~19 of \cite{LeiSunLiu2025} applied to
$F_{S_b}$. Since $r$ is data-independent, the gradient noise is that
of $g$ and has variance at most $G^2$.

\begin{lem}
\label{lem:local-bag-opt}
Let Assumption~\ref{assum:composite} with $\mu>0$ hold, and let bootstrap
local SGD be as in Definition~\ref{def:bootstrap-local-sgd} with
$
\eta_{r,t}
=
\frac{4}{\mu((r-1)K+t+t_0)},
$ $
t_0>{2L}/{\mu}.
$
Then $\eta_{r,t}\leq 2/L$ for every $(r,t)$, and, conditionally
on $S_b$,
\begin{equation}
\label{eq:local-bag-opt}
\begin{aligned}
&\mathbb{E}_A
\left[
F_{S_b}\bigl(A(S_{I_b})\bigr)
-
F_{S_b}(\mathbf{w}^*)
\,\middle|\,
S_b
\right]
\lesssim
\frac{G^2}{\mu M\,RK}
+
\frac{L\log(RK)}{\mu^2KR^2}.
\end{aligned}
\end{equation}
\end{lem}

The next lemma estimates the weighted influence sums used above.
The proof is given in the appendix.

\begin{lem}
\label{lem:sum-eta-Omega-local}
Let the step sizes and weights be as in
Theorem~\ref{thm:regularized-bootstrap-local}, and let
$\Omega_{r,t}^{\mathrm{local}}$ be defined in \eqref{eqlacalaa}.
Then
\begin{equation}
\label{eq:local-sum-eta-Omega}
\sum_{r=1}^R
\sum_{t=1}^K
\eta_{r,t}
\Omega_{r,t}^{\mathrm{local}}
\leq
\frac{5\,RK(RK-1)}{2\mu}
\end{equation}
and
\begin{equation}
\label{eq:local-sum-eta2-Omega2}
\sum_{r=1}^R
\sum_{t=1}^K
\eta_{r,t}^2
\bigl(
\Omega_{r,t}^{\mathrm{local}}
\bigr)^2
\leq
\frac{25\,RK(RK-1)(2RK-1)}{6\mu^2}.
\end{equation}
\end{lem}

\noindent{\textbf{Proof of Theorem
\ref{optim:bootstrap-local-regularized}}.}
The conditions $t_0\geq 1$ and $t_0+1\geq 4L/\mu$ imply
$t_0>2L/\mu$ and $\eta_{r,t}\leq 1/L<2/L$ for every $(r,t)$.
Hence Lemma~\ref{lem:local-bag-opt} applies.
The assumption $MKR\asymp n$ together with the restriction on $M$
gives $\mu KR^2\gtrsim nL/G^2$.
Lemma~\ref{lem:local-bag-opt} therefore yields
\[
\begin{aligned}
&\mathbb{E}_{S,A}
\bigl[
F_{S_b}\bigl(A(S_{I_b})\bigr)
-
F_{S_b}(\mathbf{w}^*)
\bigr]
\lesssim
\frac{G^2}{\mu M\,RK}
+
\frac{L\log(RK)}{\mu^2KR^2}
\lesssim
\frac{G^2\log(RK)}{\mu n}.
\end{aligned}
\]
By the same technique as in the proof of
Eq. \eqref{eq:regularized-local-output-pathwise}, together with
\(
\mathbb{E}\bigl[
\mathbb{I}[j_{b,u,r,t}=j]\mid S\bigr]
=
1/m,
\)
we have
\begin{equation}
\label{eq:bootstrap-local-beta1-regularized}
\beta_1(S)
\leq
\frac{2G}{mC_{R,K}}
\sum_{r=1}^{R}
\sum_{t=1}^{K}
\eta_{r,t}
\Omega_{r,t}^{\mathrm{local}},
\end{equation}
where $C_{R,K}=RK\bigl(RK+2t_0+1\bigr)/2$ and $\Omega_{r,t}^{\mathrm{local}}$ is defined in Eq.~\eqref{eqlacalaa}.

Substituting
Eqs.~\eqref{eq:bootstrap-local-beta1-regularized}
and~\eqref{eq:local-sum-eta-Omega}, we have
$
\beta_1(S)
\lesssim
G/(\mu m)
$
whenever $t_0$ is independent of $RK$.
The regularizer cancels from $F_S-F_{S_b}$, so the discrepancy
depends only on $g$.
The first part of
Lemma~\ref{cor:bootstrap-index-stability}, applied to $g$,
therefore gives
\[
\mathbb{E}
\bigl[
F_S\bigl(A(S_{I_b})\bigr)
-
F_{S_b}\bigl(A(S_{I_b})\bigr)
\mid S
\bigr]
\leq
G\beta_1(S)
\lesssim
\frac{G^2}{\mu m}.
\]
Combining these bounds with
Eq.~\eqref{eq:bootstrap-opt-decomp-expect} and taking
$\mathbb{E}_S$ proves
Eq.~\eqref{eq:bootstrap-local-regularized-opt-rate}.
\qed


Combining the estimates above, we now prove
Corollary~\ref{cor:bootstrap-local-regularized-excess}.

\noindent{\textbf{Proof of Corollary
\ref{cor:bootstrap-local-regularized-excess}}.}
Theorem~\ref{optim:bootstrap-local-regularized} and $m\asymp n$
give
\begin{equation}
\label{eq:bootstrap-local-regularized-opt-m}
\mathbb{E}_{S,A}
\bigl[
F_S\bigl(A(S)\bigr)-F_S(\mathbf{w}^*)
\bigr]
\lesssim
\frac{G^2\log(RK)}{\mu n}.
\end{equation}
With $m\asymp n$, $t_0$ independent of $RK$ and $MKR\asymp n$,
Lemma~\ref{lem:sum-eta-Omega-local} and the second bound of
Corollary~\ref{cor:regularized-bootstrap-local} give
$
\epsilon_2^2
\lesssim
\frac{G^2}{\mu^2n^2}
\big(1+\frac1B\big).
$
The generalization gap is then bounded as in the proof of
Corollary~\ref{cor:bootstrap-smooth-excess}.
Adding Eq.~\eqref{eq:bootstrap-local-regularized-opt-m} and using
Eq.~\eqref{eq:excess-risk-decomp-expect} proves
Eq.~\eqref{eq:bootstrap-local-regularized-excess-l2}.
\qed

\subsection{Proof on Bootstrap ERM}

For bootstrap ERM, the single-branch perturbations $\gamma_1$ and
$\gamma_2$ are given by Theorem~\ref{thm:bootstrap-erm-stability}.

\noindent{\textbf{Proof of Theorem
\ref{thm:bootstrap-erm-stability}}.}
Fix neighboring datasets $S\sim\widetilde S$ that differ only in their
$n$-th example, and fix a branch $b$. Write
\[
\mathbf w_b
:=
A(S_{I_b}),
\qquad
\widetilde{\mathbf w}_b
:=
A(\widetilde S_{I_b}),
\qquad
\Delta_b
:=
\mathbf w_b-\widetilde{\mathbf w}_b.
\]
If $\mathbf r_b=0$, then
$
S_{I_b}
=
\widetilde S_{I_b}
$
under the prescribed coupling, and hence
$\Delta_b=\mathbf 0$.
It therefore remains to consider $\mathbf r_b=k$ with
$k\in\{1,\ldots,m\}$.
In this case, the two bags differ in exactly $k$ coordinates, each
equal to $\mathbf z_n$ in $S_{I_b}$ and to
$\widetilde{\mathbf z}_n$ in $\widetilde S_{I_b}$.
Consequently, for every $\mathbf w$,
\[
F_{S_{I_b}}(\mathbf w)
-
F_{\widetilde S_{I_b}}(\mathbf w)
=
\frac{k}{m}
\bigl(
g(\mathbf w;\mathbf z_n)
-
g(\mathbf w;\widetilde{\mathbf z}_n)
\bigr).
\]
Since $\widetilde{\mathbf w}_b$ minimizes
$F_{\widetilde S_{I_b}}$, we know
\begin{align*}
F_{S_{I_b}}(\widetilde{\mathbf w}_b)
-
F_{S_{I_b}}(\mathbf w_b)
&=
\bigl(
F_{S_{I_b}}(\widetilde{\mathbf w}_b)
-
F_{\widetilde S_{I_b}}(\widetilde{\mathbf w}_b)
\bigr)+
\bigl(
F_{\widetilde S_{I_b}}(\widetilde{\mathbf w}_b)
-
F_{\widetilde S_{I_b}}(\mathbf w_b)
\bigr)
+
\bigl(
F_{\widetilde S_{I_b}}(\mathbf w_b)
-
F_{S_{I_b}}(\mathbf w_b)
\bigr)
\\
&\leq
\frac{k}{m}
\bigl(
g(\widetilde{\mathbf w}_b;\mathbf z_n)
-
g(\widetilde{\mathbf w}_b;\widetilde{\mathbf z}_n)
+
g(\mathbf w_b;\widetilde{\mathbf z}_n)
-
g(\mathbf w_b;\mathbf z_n)
\bigr).
\end{align*}
The $G$-Lipschitz continuity of $g$ yields
\[
\begin{aligned}
&g(\widetilde{\mathbf w}_b;\mathbf z_n)
-
g(\mathbf w_b;\mathbf z_n)
+
g(\mathbf w_b;\widetilde{\mathbf z}_n)
-
g(\widetilde{\mathbf w}_b;\widetilde{\mathbf z}_n)
\leq
2G
\|\mathbf w_b-\widetilde{\mathbf w}_b\|_2,
\end{aligned}
\]
and therefore
\begin{equation}
\label{eq:erm-fs-gap}
F_{S_{I_b}}(\widetilde{\mathbf w}_b)
-
F_{S_{I_b}}(\mathbf w_b)
\leq
\frac{2Gk}{m}
\|\Delta_b\|_2.
\end{equation}
On the other hand, the $\mu$-strong convexity of $F_{S_{I_b}}$ and
the minimality of $\mathbf w_b$ give
\begin{equation}
\label{eq:erm-sc}
F_{S_{I_b}}(\widetilde{\mathbf w}_b)
-
F_{S_{I_b}}(\mathbf w_b)
\geq
\frac{\mu}{2}
\|\Delta_b\|_2^2.
\end{equation}
Combining Eq.~\eqref{eq:erm-fs-gap} and Eq.~\eqref{eq:erm-sc} yields
\[
\|\Delta_b\|_2
\leq
\frac{4Gk}{m\mu}
\qquad
\text{whenever }\mathbf r_b=k.
\]
Taking the conditional expectation and summing over $k$ produces
\[
\begin{aligned}
\gamma_1
&=
\sum_{k=1}^m
\mathbb P(\mathbf r_b=k)\,
\mathbb E_{(b)}
\bigl[
\|\Delta_b\|_2
\bigm|
\mathbf r_b=k
\bigr]
\leq
\frac{4G}{m\mu}
\mathbb E[\mathbf r_b]
=
\frac{4G}{m\mu}
\cdot
\frac{m}{n}
=
\frac{4G}{n\mu},
\end{aligned}
\]
which is Eq.~\eqref{eq:erm-gamma1}.
Likewise, we have
\[
\|\Delta_b\|_2^2
\leq
\frac{16G^2k^2}{m^2\mu^2}\qquad
\text{whenever }\mathbf r_b=k.
\]
It then follows that
\[
\begin{aligned}
\gamma_2^2
\leq
\frac{16G^2}{m^2\mu^2}
\mathbb E[\mathbf r_b^2]
&=
\frac{16G^2}{m^2\mu^2}
\cdot
\frac{m(n+m-1)}{n^2}
=
\frac{16G^2(n+m-1)}{m\mu^2n^2},
\end{aligned}
\]
which is Eq.~\eqref{eq:erm-gamma2}.
\qed

The next lemma bounds the bootstrap-index stability of a single
empirical minimizer.
Conditionally on the original sample $S$, the bootstrap sample
$S_{I_b}$ is an i.i.d. sample of size $m$ from the uniform
distribution over $S$. The argument of
\cite[Theorem~22]{Bousquet2002} therefore applies with the sample
size replaced by $m$. Since the regularizer is independent of the
data, only the $G$-Lipschitz component $g$ contributes to the
perturbation caused by replacing one bootstrap observation. This
gives the following result.

\begin{lem}
\label{lem:bootstrap-erm-index-stability-regularized}
Let Assumption~\ref{assum:composite} with $\mu>0$ hold, and let bootstrap  ERM
be as in Definition~\ref{def:bootstrap-erm}. Fix an original sample
$S$. Then
\begin{equation}
\label{eq:bootstrap-erm-beta1-regularized}
\beta_1(S)
\leq
\frac{4G}{m\mu}.
\end{equation}
\end{lem}

\noindent{\textbf{Proof of Theorem~\ref{optim:bootstrap-erm}}.}
By the definition of bootstrap ERM, we know
\[
F_{S_b}\bigl(A(S_{I_b})\bigr)
-
F_{S_b}(\mathbf{w}^*)
\leq 0.
\]
The regularizer cancels from $F_S-F_{S_b}$, so the discrepancy
depends only on $g$.
The first part of
Lemma~\ref{cor:bootstrap-index-stability}, applied to $g$,
together with
Lemma~\ref{lem:bootstrap-erm-index-stability-regularized},
gives
\[
\begin{aligned}
\mathbb{E}
\bigl[
F_S\bigl(A(S_{I_b})\bigr)
-
F_{S_b}\bigl(A(S_{I_b})\bigr)
\mid S
\bigr]
\leq
G\beta_1(S)
\leq
\frac{4G^2}{m\mu}.
\end{aligned}
\]
Combining these bounds with
Eq.~\eqref{eq:bootstrap-opt-decomp-expect} and taking
$\mathbb{E}_S$ proves
Eq.~\eqref{eq:bootstrap-erm-opt-rate}.
\qed

The excess risk of bootstrap ERM follows from
Theorem~\ref{optim:bootstrap-erm} andCorollary  \ref{cor:bootstrap-erm-ensemble-stability}.

\noindent{\textbf{Proof of Corollary
\ref{cor:bootstrap-erm-excess}}.}
Theorem~\ref{optim:bootstrap-erm} and $m\asymp n$ give
\begin{equation}
\label{eq:bootstrap-erm-opt-m}
\mathbb{E}_{S,A}
\bigl[
F_S\bigl(A(S)\bigr)-F_S(\mathbf{w}^*)
\bigr]
\lesssim
\frac{G^2}{\mu n}.
\end{equation}
Corollary~\ref{cor:bootstrap-erm-ensemble-stability} and
$m\asymp n$ imply
$
\epsilon_2^2
\lesssim
\frac{G^2}{\mu^2n^2}
\big(1+\frac1B\big).
$
The generalization gap is then bounded as in the proof of
Corollary~\ref{cor:bootstrap-smooth-excess}.
Adding Eq.~\eqref{eq:bootstrap-erm-opt-m} and using
Eq.~\eqref{eq:excess-risk-decomp-expect} proves
Eq.~\eqref{eq:bootstrap-erm-excess-l2}.
\qed

\section*{Acknowledgments}
The work of Yunwen Lei was supported by the Hong Kong Research Grants Council under the GRF projects 17305425 and 17302624. 

\appendix
\numberwithin{equation}{section}
\numberwithin{thm}{section}
\numberwithin{lem}{section}
\numberwithin{figure}{section}
\numberwithin{table}{section}
\renewcommand{\thesection}{{\Alph{section}}}
\renewcommand{\thesubsection}{\Alph{section}.\arabic{subsection}}
\renewcommand{\thesubsubsection}{\Roman{section}.\arabic{subsection}.\arabic{subsubsection}}
\setcounter{secnumdepth}{-1}
\setcounter{secnumdepth}{3}

\section{Proofs of Auxiliary Lemmas\label{app:influence-sums}}

The following lemma shows the self-bounding property of smooth and nonnegative functions.
\begin{lem}[\cite{Hardt2016}]
\label{lemself-bounded}
Suppose $f(\cdot;\mathbf z)$ is nonnegative and $L$-smooth, then
$\|\nabla f(\mathbf w;\mathbf z)\|_2^2
\leq
2Lf(\mathbf w;\mathbf z).$
\end{lem}

Self-bounding and strong convexity together control the weighted SGD
error on a bootstrap sample, measured against $\mathbf{w}^*$.

\noindent{\textbf{Proof of Lemma
\ref{lem:regularized-selfbound-bag-opt}}.}
Fix a branch $b$ and condition on $S_b$.
The update expands as
\begin{equation}
\label{eq:selfbound-distance-expansion}
\begin{aligned}
\|\mathbf{w}_{t+1}^{(b)}-\mathbf{w}^*\|_2^2
&=
\|\mathbf{w}_t^{(b)}-\mathbf{w}^*\|_2^2
-
2\eta_t
\left\langle
\nabla f
\bigl(
\mathbf{w}_t^{(b)};
\mathbf{z}_{i_{b,j_{b,t}}}
\bigr),
\mathbf{w}_t^{(b)}-\mathbf{w}^*
\right\rangle
+
\eta_t^2
\big\|
\nabla f
\bigl(
\mathbf{w}_t^{(b)};
\mathbf{z}_{i_{b,j_{b,t}}}
\bigr)
\big\|_2^2.
\end{aligned}
\end{equation}
Moreover, $
\mathbb{E}_{j_{b,t}}
\bigl[
\nabla f
(
\mathbf{w}_t^{(b)};
\mathbf{z}_{i_{b,j_{b,t}}}
)
\bigr]
=
\nabla F_{S_b}(\mathbf{w}_t^{(b)}).
$ 
Lemma~\ref{lemself-bounded} yields
\begin{equation}
\label{eq:selfbound-strong-convexitaa}
\mathbb{E}_{j_{b,t}}
\bigl[
\big\|
\nabla f
(
\mathbf{w}_t^{(b)};
\mathbf{z}_{i_{b,j_{b,t}}}
)
\big\|_2^2
\bigr]
\leq
2L F_{S_b}(\mathbf{w}_t^{(b)}).
\end{equation}
Since $F_{S_b}$ is $\mu$-strongly convex, we know
\begin{equation}
\label{eq:selfbound-strong-convexity}
\left\langle
\nabla F_{S_b}\bigl(\mathbf{w}_t^{(b)}\bigr),
\mathbf{w}_t^{(b)}-\mathbf{w}^*
\right\rangle
\geq
F_{S_b}\bigl(\mathbf{w}_t^{(b)}\bigr)
-
F_{S_b}(\mathbf{w}^*)
+
\frac\mu2
\|\mathbf{w}_t^{(b)}-\mathbf{w}^*\|_2^2.
\end{equation}
Taking $\mathbb{E}_{j_{b,t}}$ in
\eqref{eq:selfbound-distance-expansion}
and substituting Eqs.~\eqref{eq:selfbound-strong-convexitaa}
and~\eqref{eq:selfbound-strong-convexity}, we have
\begin{align*}
&
\mathbb{E}_{j_{b,t}}
\bigl[
\bigl\|
\mathbf{w}_{t+1}^{(b)}-\mathbf{w}^*
\bigr\|_2^2
\bigr]
\le
(1-\mu\eta_t)
\bigl\|
\mathbf{w}_t^{(b)}-\mathbf{w}^*
\bigr\|_2^2
-
2\eta_t
\bigl(
F_{S_b}\bigl(\mathbf{w}_t^{(b)}\bigr)
-
F_{S_b}(\mathbf{w}^*)
\bigr)
+
2L\eta_t^2
F_{S_b}\bigl(\mathbf{w}_t^{(b)}\bigr).
\end{align*}
Taking $\mathbb{E}_A[\,\cdot\mid S_b]$ and rearranging, we obtain (note $\eta_t=2/(\mu(t+t_0))$ and $1-\mu\eta_t=(t+t_0-2)/(t+t_0)$)
\begin{multline}\label{eq:selfbound-strong-convexity11}
\frac{4\mathbb{E}_A\bigl[F_{S_b}\bigl(\mathbf{w}_t^{(b)}\bigr)-F_{S_b}(\mathbf{w}^*)\bigm|S_b\bigr]}{\mu(t+t_0)}\le \frac{t+t_0-2}{t+t_0}
\mathbb{E}_A\bigl[\bigl\|
\mathbf{w}_t^{(b)}-\mathbf{w}^*\bigr\|_2^2\bigm|S_b\bigr]\\
-\mathbb{E}_A\bigl[\bigl\|\mathbf{w}_{t+1}^{(b)}-\mathbf{w}^*\bigr\|_2^2\bigm|S_b\bigr]
+\frac{8L\mathbb{E}_A\bigl[F_{S_b}\bigl(\mathbf{w}_t^{(b)}\bigr)\bigm|S_b\bigr]}{\mu^2(t+t_0)^2}.
\end{multline}
Multiplying both sides by $(t+t_0)(t+t_0-1)$, we get
\begin{multline*}
\frac{4(t+t_0-1)\mathbb{E}_A\bigl[F_{S_b}\bigl(\mathbf{w}_t^{(b)}\bigr)-F_{S_b}(\mathbf{w}^*)\bigm|S_b\bigr]}{\mu}\le (t+t_0-2)(t+t_0-1)
\mathbb{E}_A\bigl[\bigl\|
\mathbf{w}_t^{(b)}-\mathbf{w}^*\bigr\|_2^2\bigm|S_b\bigr]\\
-(t+t_0)(t+t_0-1)\mathbb{E}_A\bigl[\bigl\|\mathbf{w}_{t+1}^{(b)}-\mathbf{w}^*\bigr\|_2^2\bigm|S_b\bigr]
+\frac{8L\mathbb{E}_A\bigl[F_{S_b}\bigl(\mathbf{w}_t^{(b)}\bigr)\bigm|S_b\bigr]}{\mu^2}.
\end{multline*}
We take a summation of the above inequality from $t=1$ to $t=T$ and get
\begin{multline}
\sum_{t=1}^{T}\frac{4(t+t_0-1)\mathbb{E}_A\bigl[F_{S_b}\bigl(\mathbf{w}_t^{(b)}\bigr)-F_{S_b}(\mathbf{w}^*)\bigm|S_b\bigr]}{\mu}\leq (t_0-1)t_0\mathbb{E}_A\bigl[\bigl\|
\mathbf{w}_1^{(b)}-\mathbf{w}^*\bigr\|_2^2\bigm|S_b\bigr]\\
+\sum_{t=1}^{T}\frac{8L\mathbb{E}_A\bigl[F_{S_b}\bigl(\mathbf{w}_t^{(b)}\bigr)\bigm|S_b\bigr]}{\mu^2}.\label{eq:selfbound-strong-convexity12}
\end{multline}
Multiplying both sides of Eq.~\eqref{eq:selfbound-strong-convexity11} by $t+t_0$, we get
\begin{multline*}
\frac{4\mathbb{E}_A\bigl[F_{S_b}\bigl(\mathbf{w}_t^{(b)}\bigr)-F_{S_b}(\mathbf{w}^*)\bigm|S_b\bigr]}{\mu}\le (t+t_0-1)
\mathbb{E}_A\bigl[\bigl\|\mathbf{w}_t^{(b)}-\mathbf{w}^*\bigr\|_2^2\bigm|S_b\bigr]\\
-(t+t_0)\mathbb{E}_A\bigl[\bigl\|\mathbf{w}_{t+1}^{(b)}-\mathbf{w}^*\bigr\|_2^2\bigm|S_b\bigr]
+\frac{8L\mathbb{E}_A\bigl[F_{S_b}\bigl(\mathbf{w}_t^{(b)}\bigr)\bigm|S_b\bigr]}{\mu^2(t+t_0)},
\end{multline*}
where we have used the trivial inequality
$(t+t_0-2)\mathbb{E}_A\bigl[\bigl\|\mathbf{w}_t^{(b)}-\mathbf{w}^*\bigr\|_2^2\bigm|S_b\bigr]\leq (t+t_0-1)\mathbb{E}_A\bigl[\bigl\|\mathbf{w}_t^{(b)}-\mathbf{w}^*\bigr\|_2^2\bigm|S_b\bigr]$. We take a summation of the above inequality from $t=1$ to $t=T$ and get
\[
\sum_{t=1}^{T}\frac{4\mathbb{E}_A\bigl[F_{S_b}\bigl(\mathbf{w}_t^{(b)}\bigr)-F_{S_b}(\mathbf{w}^*)\bigm|S_b\bigr]}{\mu}\le t_0
\mathbb{E}_A\bigl[\bigl\|\mathbf{w}_1^{(b)}-\mathbf{w}^*\bigr\|_2^2\bigm|S_b\bigr]
+\sum_{t=1}^{T}\frac{8L\mathbb{E}_A\bigl[F_{S_b}\bigl(\mathbf{w}_t^{(b)}\bigr)\bigm|S_b\bigr]}{4L\mu},
\]
where we have used $\mu^2(t+t_0)\geq \mu^2\cdot 4L/\mu=4L\mu$. It then follows that
\[
\sum_{t=1}^{T}\frac{2\mathbb{E}_A\bigl[F_{S_b}\bigl(\mathbf{w}_t^{(b)}\bigr)\bigm|S_b\bigr]}{\mu}\le t_0
\mathbb{E}_A\bigl[\bigl\|\mathbf{w}_1^{(b)}-\mathbf{w}^*\bigr\|_2^2\bigm|S_b\bigr]+\sum_{t=1}^{T}\frac{4\mathbb{E}_A\bigl[F_{S_b}(\mathbf{w}^*)\bigm|S_b\bigr]}{\mu}.
\]
We plug the above inequality back into Eq.~\eqref{eq:selfbound-strong-convexity12}, and derive (note $\mathbf{w}_1^{(b)}=\boldsymbol{0}$ and $F_{S_b}(\mathbf{w}^*)$ is deterministic given $S_b$)
\begin{equation}
\label{eqterminal}
\begin{aligned}
\sum_{t=1}^{T}\frac{4(t+t_0-1)\mathbb{E}_A\bigl[F_{S_b}\bigl(\mathbf{w}_t^{(b)}\bigr)-F_{S_b}(\mathbf{w}^*)\bigm|S_b\bigr]}{\mu}\leq ((t_0-1)t_0+4L t_0/\mu)\bigl\|
\mathbf{w}^*\bigr\|_2^2
+\sum_{t=1}^{T}\frac{16LF_{S_b}(\mathbf{w}^*)}{\mu^2}.
\end{aligned}
\end{equation}
Recall $a_t=t+t_0-1$  and
$
C_T
=
\sum_{t=1}^T(t+t_0-1)
=
{T(T+2t_0-1)}/{2}.
$
By convexity of $F_{S_b}$, we know
\[
F_{S_b}\bigl(A(S_{I_b})\bigr)
-
F_{S_b}(\mathbf{w}^*)
\leq
\frac1{C_T}
\sum_{t=1}^T
a_t
\bigl(
F_{S_b}\bigl(\mathbf{w}_t^{(b)}\bigr)
-
F_{S_b}(\mathbf{w}^*)
\bigr).
\]
Hence, by rearranging Eq.~\eqref{eqterminal} and substituting it into above, we get
\begin{align*}
F_{S_b}\bigl(A(S_{I_b})\bigr)
-
F_{S_b}(\mathbf{w}^*)
&\leq
\frac{\mu t_0(t_0-1)\|\mathbf{w}^*\|_2^2}{2T(T+2t_0-1)}
+
\frac{2Lt_0\|\mathbf{w}^*\|_2^2}{T(T+2t_0-1)}
+
\frac{8L F_{S_b}(\mathbf{w}^*)}{\mu(T+2t_0-1)}\\
&\leq
\frac{\mu t_0^2\|\mathbf{w}^*\|_2^2}{T(T+2t_0-1)}
+
\frac{8L F_{S_b}(\mathbf{w}^*)}{\mu(T+2t_0-1)},
\end{align*}
where the last inequality follows from $t_0+1\ge 4L/\mu$, or equivalently $4L/\mu\le t_0+1$.
\qed

The next lemma bounds the weighted influence sums in the regularized
SGD analysis by evaluating the contraction products
$\prod\sqrt{1-\mu\eta_q}$ in closed form.

\noindent{\textbf{Proof of Lemma
\ref{lem:sum-eta-omega-regularized}.}}
By definition,
$
a_t=t+t_0-1,
$
$
\eta_t=2/\bigl(\mu(t+t_0)\bigr)
$
and
$
t_0\geq1.
$
For $1\leq s<t\leq T$, if $t=s+1$, then the product
$\prod_{q=s+1}^{t-1}\sqrt{1-\mu\eta_q}$ is empty and hence $\prod_{q=s+1}^{t-1}\sqrt{1-\mu\eta_q}=1$.
If $t\geq s+2$, then
\begin{align*}
\bigl(\prod_{q=s+1}^{t-1}\sqrt{1-\mu\eta_q}\bigr)^2
=
\prod_{q=s+1}^{t-1}
\left(1-\frac{2}{q+t_0}\right)
=
\prod_{q=s+1}^{t-1}
\frac{q+t_0-2}{q+t_0}
=
\frac{(s+t_0-1)(s+t_0)}
{(t+t_0-2)(t+t_0-1)}.
\end{align*}
Substituting the expressions for $\eta_s$ and $a_t$ gives
\begin{align*}
\eta_sa_t\prod_{q=s+1}^{t-1}\sqrt{1-\mu\eta_q}
&=
\frac{2(t+t_0-1)}{\mu(s+t_0)}
\sqrt{
\frac{(s+t_0-1)(s+t_0)}
{(t+t_0-2)(t+t_0-1)}
}
=
\frac{2}{\mu}
\left(
\frac{s+t_0-1}{s+t_0}
\right)^{1/2}
\left(
\frac{t+t_0-1}{t+t_0-2}
\right)^{1/2}.
\end{align*}
The first square root is at most $1$. Moreover,
$t\geq s+1\geq2$ and $t_0\geq1$ imply
$t+t_0-2\geq1$, and hence
\[
\frac{t+t_0-1}{t+t_0-2}
=
1+\frac{1}{t+t_0-2}
\leq2.
\]
It follows that
\[
\eta_sa_t\prod_{q=s+1}^{t-1}\sqrt{1-\mu\eta_q}
\leq
\frac{2\sqrt{2}}{\mu}.
\]
Summing over $t=s+1,\ldots,T$ gives
\[
\eta_s\omega_{s,T}
=
\sum_{t=s+1}^T
\eta_sa_t\prod_{q=s+1}^{t-1}\sqrt{1-\mu\eta_q}
\leq
\frac{2\sqrt{2}}{\mu}(T-s).
\]
Therefore, we can show Eq.~\eqref{eq:sum-eta-omega-regularized} as follows:
\begin{align*}
\sum_{s=1}^{T-1}
\eta_s\omega_{s,T}
&\leq
\frac{2\sqrt{2}}{\mu}
\sum_{s=1}^{T-1}(T-s)
=
\frac{2\sqrt{2}}{\mu}
\sum_{j=1}^{T-1}j
=
\frac{\sqrt{2}\,T(T-1)}{\mu}.
\end{align*}
The preceding pointwise bound also gives $
\eta_s^2
\omega_{s,T}^2
\leq
\frac{8}{\mu^2}(T-s)^2$.
Consequently, we know
\begin{align*}
\sum_{s=1}^{T-1}
\eta_s^2
\omega_{s,T}^2
&\leq
\frac{8}{\mu^2}
\sum_{s=1}^{T-1}(T-s)^2
=
\frac{8}{\mu^2}
\sum_{j=1}^{T-1}j^2
=
\frac{4T(T-1)(2T-1)}{3\mu^2},
\end{align*}
which proves Eq.~\eqref{eq:sum-eta2-omega2-regularized}.
\qed

The corresponding influence sums for weighted local SGD are bounded
in the same way, using contractions along local steps and
communication rounds.

\noindent{\textbf{Proof of Lemma
\ref{lem:sum-eta-Omega-local}}.}
By Definition~\ref{def:bootstrap-local-sgd}, we know
$
a_{r,t}=(r-1)K+t+t_0,
$ and 
$\eta_{r,t}=\frac{4}{\mu a_{r,t}}$. 
Since $L\geq\mu$ and $t_0+1\geq4L/\mu$, we have
$a_{r,t}\geq4$.
Let
$(r'-1)K+t'>(r-1)K+t$.
Writing out the product in
$\chi_{(r,t),(r',t')}^{\mathrm{local}}$,
we obtain
\begin{equation}
\label{eq:local-chi-four-term}
\chi_{(r,t),(r',t')}^{\mathrm{local}}
=
\sqrt{
\frac{
a_{r,t}(a_{r,t}-1)(a_{r,t}-2)(a_{r,t}-3)
}{
(a_{r',t'}-1)(a_{r',t'}-2)
(a_{r',t'}-3)(a_{r',t'}-4)
}
}.
\end{equation}
This identity also holds when the product is empty.
For $y\geq5$, define
\[
\phi(y)
=
\frac{y}{
\sqrt{(y-1)(y-2)(y-3)(y-4)}
}.
\]
For every real $y\geq5$, we have
$\phi(y)\geq\phi(y+1)$ since
\[
\phi(y)\geq\phi(y+1)
\quad\Longleftrightarrow\quad
y^3\geq(y+1)^2(y-4)=y^3-\big(2y^2+7y+4\big).
\]
Moreover,
$a_{r',t'}-a_{r,t}$ is a positive integer.
Repeated applications of the above inequality then give
\[
\phi(a_{r',t'})
\leq
\phi(a_{r,t}+1).
\]
Since $a_{r',t'}\geq a_{r,t}+1\geq5$,
Eq.~\eqref{eq:local-chi-four-term} gives
\begin{align*}
a_{r',t'}
\chi_{(r,t),(r',t')}^{\mathrm{local}}
&=
\sqrt{
a_{r,t}(a_{r,t}-1)(a_{r,t}-2)(a_{r,t}-3)
}
\,\phi(a_{r',t'})
\\
&\leq
\sqrt{
a_{r,t}(a_{r,t}-1)(a_{r,t}-2)(a_{r,t}-3)
}
\,\phi(a_{r,t}+1)
=
a_{r,t}+1.
\end{align*}
Consequently, for every $(r',t')$ satisfying
$(r'-1)K+t'>(r-1)K+t$, we have
\begin{equation}
\label{eq:local-eta-a-chi-unif}
\eta_{r,t}a_{r',t'}
\chi_{(r,t),(r',t')}^{\mathrm{local}}
\leq
\frac{4(a_{r,t}+1)}{\mu a_{r,t}}
\leq
\frac5\mu.
\end{equation}
This bound applies both to the within-round case
$r'=r$, $t'>t$, and to the subsequent-round case $r'>r$.
The first sum in
Eq.~\eqref{eqlacalaa} contains $K-t$ output iterates from the remainder
of round $r$, whereas the second sum contains $K(R-r)$ output
iterates from the subsequent communication rounds.
Applying Eq.~\eqref{eq:local-eta-a-chi-unif} separately to the two
sums in Eq.~\eqref{eqlacalaa} gives
\begin{align}
\eta_{r,t}\Omega_{r,t}^{\mathrm{local}}
={}&
\sum_{t'=t+1}^K
\eta_{r,t}a_{r,t'}
\chi_{(r,t),(r,t')}^{\mathrm{local}}
+
\sum_{r'=r+1}^R
\sum_{t'=1}^K
\eta_{r,t}a_{r',t'}
\chi_{(r,t),(r',t')}^{\mathrm{local}}
\nonumber\\
\leq{}&
\frac5\mu(K-t)
+
\frac5\mu K(R-r)
=
\frac5\mu
\left[
RK-\bigl((r-1)K+t\bigr)
\right].
\label{eq:regularized-local-influence-first-bound}
\end{align}
As $(r,t)$ ranges over $[R]\times[K]$,
the index $(r-1)K+t$ ranges once over $[RK]$. Therefore,
\begin{align*}
\sum_{r=1}^R\sum_{t=1}^K
\eta_{r,t}\Omega_{r,t}^{\mathrm{local}}
&\leq
\frac5\mu
\sum_{s=1}^{RK}(RK-s)
=
\frac{5\,RK(RK-1)}{2\mu},
\end{align*}
which proves Eq.~\eqref{eq:local-sum-eta-Omega}.
Squaring
Eq.~\eqref{eq:regularized-local-influence-first-bound}
and summing over $(r,t)$ gives
\begin{align*}
\sum_{r=1}^R\sum_{t=1}^K
\eta_{r,t}^2
\bigl(\Omega_{r,t}^{\mathrm{local}}\bigr)^2
&\leq
\frac{25}{\mu^2}
\sum_{s=1}^{RK}(RK-s)^2
=
\frac{25\,RK(RK-1)(2RK-1)}{6\mu^2},
\end{align*}
which proves Eq.~\eqref{eq:local-sum-eta2-Omega2}.
\qed

{\bibliographystyle{abbrvnat}
\setlength{\bibsep}{0.08cm}

\bibliography{refs}}

@inproceedings{ma2026feature,
  title     = {Feature Bagging Provides Stability},
  author    = {Ma, Yuheng and Sun, Qiang},
  booktitle = {International Conference on Machine Learning},
  series    = {Proceedings of Machine Learning Research},
  volume    = {306},
  pages     = {84900--84952},
  year      = {2026}
}

@article{fan2024high,
  title={High-probability generalization bounds for pointwise uniformly stable algorithms},
  author={Fan, Jun and Lei, Yunwen},
  journal={Applied and Computational Harmonic Analysis},
  volume={70},
  pages={101632},
  year={2024},
  publisher={Elsevier}
}

@inproceedings{Bassily2020,
  author    = {Raef Bassily and Vitaly Feldman and Crist{\'o}bal Guzm{\'a}n and Kunal Talwar},
  title     = {Stability of Stochastic Gradient Descent on Nonsmooth Convex Losses},
  booktitle = {Advances in Neural Information Processing Systems},
  volume    = {33},
  year      = {2020}
}

@article{Bousquet2002,
  author  = {Olivier Bousquet and Andr{\'e} Elisseeff},
  title   = {Stability and Generalization},
  journal = {Journal of Machine Learning Research},
  volume  = {2},
  pages   = {499--526},
  year    = {2002}
}

@inproceedings{Bousquet2020,
  author    = {Olivier Bousquet and Yegor Klochkov and Nikita Zhivotovskiy},
  title     = {Sharper Bounds for Uniformly Stable Algorithms},
  volume    = {125},
  pages     = {610--626},
  year      = {2020},
  booktitle      = {Conference on Learning Theory}
}

@article{Breiman1996,
  author  = {Leo Breiman},
  title   = {Bagging Predictors},
  journal = {Machine Learning},
  volume  = {24},
  pages   = {123--140},
  year    = {1996}
}

@article{BuhlmannYu2002,
  author  = {Peter B{\"u}hlmann and Bin Yu},
  title   = {Analyzing Bagging},
  journal = {The Annals of Statistics},
  volume  = {30},
  number  = {4},
  pages   = {927--961},
  year    = {2002}
}

@inproceedings{Carratino2018,
  author    = {Luigi Carratino and Alessandro Rudi and Lorenzo Rosasco},
  title     = {Learning with {SGD} and Random Features},
  booktitle = {Advances in Neural Information Processing Systems},
  volume    = {31},
  year      = {2018}
}

@inproceedings{Charles2018,
  author    = {Zachary Charles and Dimitris Papailiopoulos},
  title     = {Stability and Generalization of Learning Algorithms that Converge to Global Optima},
  booktitle = {International Conference on Machine Learning},
  pages     = {744--753},
  year      = {2018}
}

@article{Chen2023,
  author  = {Shuxiao Chen and Qinqing Zheng and Qi Long and Weijie J. Su},
  title   = {Minimax Estimation for Personalized Federated Learning: An Alternative between {FedAvg} and Local Training?},
  journal = {Journal of Machine Learning Research},
  volume  = {24},
  number  = {262},
  pages   = {1--59},
  year    = {2023}
}

@article{ChristmannLei2025,
  author  = {Andreas Christmann and Yunwen Lei},
  title   = {Bootstrap {SGD}: Algorithmic Stability and Robustness},
  journal = {Analysis and Applications},
  volume  = {23},
  number  = {5},
  pages   = {675--703},
  year    = {2025}
}

@inproceedings{Deng2024,
  author    = {Xiaoge Deng and Tao Sun and Shengwei Li and Dongsheng Li and Xicheng Lu},
  title     = {Stability and Generalization of Asynchronous {SGD}: Sharper Bounds beyond {Lipschitz} and Smoothness},
  booktitle = {Advances in Neural Information Processing Systems},
  pages     = {7675--7713},
  year      = {2024}
}

@article{Efron1979,
  author  = {Bradley Efron},
  title   = {Bootstrap Methods: Another Look at the Jackknife},
  journal = {The Annals of Statistics},
  volume  = {7},
  number  = {1},
  pages   = {1--26},
  year    = {1979}
}

@book{Efron1982,
  author    = {Bradley Efron},
  title     = {The Jackknife, the Bootstrap, and Other Resampling Plans},
  series    = {CBMS-NSF Regional Conference Series in Applied Mathematics},
  volume    = {38},
  publisher = {Society for Industrial and Applied Mathematics},
  address   = {Philadelphia},
  year      = {1982}
}

@book{EfronHastie2016,
  author    = {Bradley Efron and Trevor Hastie},
  title     = {Computer Age Statistical Inference: Algorithms, Evidence, and Data Science},
  publisher = {Cambridge University Press},
  address   = {Cambridge},
  year      = {2016}
}

@book{EfronTibshirani1993,
  author    = {Bradley Efron and Robert J. Tibshirani},
  title     = {An Introduction to the Bootstrap},
  publisher = {Chapman \& Hall},
  address   = {New York},
  year      = {1993}
}

@article{Elisseeff2005,
  author  = {Andr{\'e} Elisseeff and Theodoros Evgeniou and Massimiliano Pontil},
  title   = {Stability of Randomized Learning Algorithms},
  journal = {Journal of Machine Learning Research},
  volume  = {6},
  pages   = {55--79},
  year    = {2005}
}

@inproceedings{Feldman2019,
  author    = {Vitaly Feldman and Jan Vondr{\'a}k},
  title     = {High Probability Generalization Bounds for Uniformly Stable Algorithms with Nearly Optimal Rate},
  booktitle = {Conference on Learning Theory},
  volume    = {99},
  pages     = {1270--1279},
  year      = {2019}
}

@inproceedings{Gower2021,
  author    = {Robert M. Gower and Othmane Sebbouh and Nicolas Loizou},
  title     = {{SGD} for Structured Nonconvex Functions: Learning Rates, Minibatching and Interpolation},
  booktitle = {International Conference on Artificial Intelligence and Statistics},
  volume    = {130},
  pages     = {1315--1323},
  year      = {2021}
}

@inproceedings{Hardt2016,
  author    = {Moritz Hardt and Ben Recht and Yoram Singer},
  title     = {Train Faster, Generalize Better: Stability of Stochastic Gradient Descent},
  booktitle = {Proceedings of the 33rd International Conference on Machine Learning},
  pages     = {1225--1234},
  year      = {2016}
}

@inproceedings{Khaled2020,
  author    = {Ahmed Khaled and Konstantin Mishchenko and Peter Richt{\'a}rik},
  title     = {Tighter Theory for Local {SGD} on Identical and Heterogeneous Data},
  booktitle = {International Conference on Artificial Intelligence and Statistics},
  volume    = {108},
  pages     = {4519--4529},
  year      = {2020}
}

@inproceedings{Klochkov2021,
  author    = {Yegor Klochkov and Nikita Zhivotovskiy},
  title     = {Stability and Deviation Optimal Risk Bounds with Convergence Rate {$O(1/n)$}},
  booktitle = {Advances in Neural Information Processing Systems},
  volume    = {34},
  year      = {2021}
}

@inproceedings{KuzborskijLampert2018,
  author    = {Ilja Kuzborskij and Christoph H. Lampert},
  title     = {Data-Dependent Stability of Stochastic Gradient Descent},
  booktitle = {International Conference on Machine Learning},
  pages     = {2820--2829},
  year      = {2018}
}

@article{LeiSunLiu2025,
  author  = {Yunwen Lei and Tao Sun and Mingrui Liu},
  title   = {Minibatch and Local {SGD}: Algorithmic Stability and Linear Speedup in Generalization},
  journal = {Applied and Computational Harmonic Analysis},
  volume  = {79},
  pages   = {101795},
  year    = {2025}
}

@inproceedings{LeiYing2020,
  author    = {Yunwen Lei and Yiming Ying},
  title     = {Fine-Grained Analysis of Stability and Generalization for Stochastic Gradient Descent},
  booktitle = {International Conference on Machine Learning},
  pages     = {5804--5814},
  year      = {2020}
}

@inproceedings{McMahan2017,
  author    = {Brendan McMahan and Eider Moore and Daniel Ramage and Seth Hampson and Blaise Ag{\"u}era y Arcas},
  title     = {Communication-Efficient Learning of Deep Networks from Decentralized Data},
  booktitle = {International Conference on Artificial Intelligence and Statistics},
  volume    = {54},
  pages     = {1273--1282},
  year      = {2017}
}

@inproceedings{Mohri2019,
  author    = {Mehryar Mohri and Gary Sivek and Ananda Theertha Suresh},
  title     = {Agnostic Federated Learning},
  booktitle = {International Conference on Machine Learning},
  volume    = {97},
  pages     = {4615--4625},
  year      = {2019}
}

@article{Nesterov2005,
  author  = {Yurii Nesterov},
  title   = {Smooth Minimization of Non-Smooth Functions},
  journal = {Mathematical Programming},
  volume  = {103},
  number  = {1},
  pages   = {127--152},
  year    = {2005}
}

@article{ShalevShwartz2010,
  author  = {Shai Shalev-Shwartz and Ohad Shamir and Nathan Srebro and Karthik Sridharan},
  title   = {Learnability, Stability and Uniform Convergence},
  journal = {Journal of Machine Learning Research},
  volume  = {11},
  pages   = {2635--2670},
  year    = {2010}
}

@article{Soloff2024,
  author  = {Jake A. Soloff and Rina Foygel Barber and Ryan J. Tibshirani and Lihua Lei},
  title   = {Bagging Provides Assumption-Free Stability},
  journal = {Journal of Machine Learning Research},
  volume  = {25},
  number  = {131},
  pages   = {1--35},
  year    = {2024}
}

@inproceedings{Sun2024,
  author    = {Zhenyu Sun and Xiaochun Niu and Ermin Wei},
  title     = {Understanding Generalization of Federated Learning via Stability: Heterogeneity Matters},
  booktitle = {International Conference on Artificial Intelligence and Statistics},
  volume    = {238},
  pages     = {676--684},
  year      = {2024}
}

@inproceedings{Stich2018,
  author    = {Sebastian U. Stich},
  title     = {Local {SGD} Converges Fast and Communicates Little},
  booktitle = {International Conference on Learning Representations},
  year      = {2019}
}

@inproceedings{Woodworth2020b,
  author    = {Blake Woodworth and Kumar Kshitij Patel and Sebastian Stich and Zhen Dai and Brian Bullins and Brendan McMahan and Ohad Shamir and Nathan Srebro},
  title     = {Is Local {SGD} Better than Minibatch {SGD}?},
  booktitle = {International Conference on Machine Learning},
  volume    = {119},
  pages     = {10334--10343},
  year      = {2020}
}

@article{Yang20262,
  author  = {Yang, Aoli and Fan, Jun and Lei, Yunwen and Xiang, Dao-Hong},
  title   = {Differentially Private Stochastic Gradient Descent for Outcome Weighted Learning},
  journal = {Machine Learning},
  volume  = {115},
  pages   = {232},
  year    = {2026}
}

@inproceedings{Zhang2022,
  author    = {Yikai Zhang and Wenjia Zhang and Sammy Bald and Vamsi Pingali and Chao Chen and Mononito Goswami},
  title     = {Stability of {SGD}: Tightness Analysis and Improved Bounds},
  booktitle = {Uncertainty in Artificial Intelligence},
  volume    = {180},
  pages     = {2364--2373},
  year      = {2022}
}

@inproceedings{Zinkevich2010,
  author    = {Martin A. Zinkevich and Markus Weimer and Alex Smola and Lihong Li},
  title     = {Parallelized Stochastic Gradient Descent},
  booktitle = {Advances in Neural Information Processing Systems},
  pages     = {2595--2603},
  year      = {2010}
}

@inproceedings{schliserman2022stability,
  title={Stability vs implicit bias of gradient methods on separable data and beyond},
  author={Schliserman, Matan and Koren, Tomer},
  booktitle={Conference on Learning Theory},
  pages={3380--3394},
  year={2022}
}

@InProceedings{pmlr-v336-vary26a,
  title = 	 {{On-Average Stability of Multipass Preconditioned SGD and Effective Dimension}},
  author =       {Vary, Simon and Farghly, Tyler and Kuzborskij, Ilja and Rebeschini, Patrick},
  booktitle = 	 {Conference on Learning Theory},
  pages = 	 {6458--6495},
  year = 	 {2026}
}

@article{deora2024on,
title={On the Optimization and Generalization of Multi-head Attention},
author={Puneesh Deora and Rouzbeh Ghaderi and Hossein Taheri and Christos Thrampoulidis},
journal={Transactions on Machine Learning Research},
year={2024}
}

@inproceedings{zhu2025stability,
  author    = {Zhu, Bowei and Li, Shaojie and Yi, Mingyang and Liu, Yong},
  title     = {Stability and Sharper Risk Bounds with Convergence Rate {$\tilde{O}(1/n^2)$}},
  booktitle = {Advances in Neural Information Processing Systems},
  volume    = {38},
  year      = {2025}
}

@article{nikolakakis2025select,
  title={Select without Fear: Almost All Minibatch Schedules Generalize Optimally},
  author={Nikolakakis, Konstantinos E and Karbasi, Amin and Kalogerias, Dionysis},
  journal={SIAM Journal on Mathematics of Data Science},
  volume={7},
  number={3},
  pages={965--992},
  year={2025},
  publisher={SIAM}
}

@article{SoloffBarberWillett2024,
  title={Stability via resampling: statistical problems beyond the real line},
  author={Soloff, Jake A and Foygel Barber, Rina and Willett, Rebecca},
  journal={Electronic Journal of Statistics},
  volume={20},
  number={2},
  pages={4179--4207},
  year={2026}
}

@article{taheri2024generalization,
  title={Generalization and stability of interpolating neural networks with minimal width},
  author={Taheri, Hossein and Thrampoulidis, Christos},
  journal={Journal of Machine Learning Research},
  volume={25},
  number={156},
  pages={1--41},
  year={2024}
}

@misc{BarberSamworth2026,
  author       = {Barber, Rina Foygel and Samworth, Richard J.},
  title        = {Algorithmic stability via ensembling},
  year         = {2026},
  howpublished = {arXiv preprint arXiv:2609.10428}
}

@Book{HampelRonchettiRousseeuwStahel1986,
   author = "F.~R. Hampel and E.~M. Ronchetti and P.~J. Rousseeuw and W.~A. Stahel",
   title = "Robust statistics: The Approach Based on Influence Functions",
   publisher = "John Wiley {\&} Sons",
   year = "1986",
   address = "New York"
}

@Article{SalibianBarreraZamar2002,
  author  = {M. Salibian-Barrera and {R.H.} Zamar},
  title   = {Bootstrapping robust estimates of regression},
  journal = {Ann. Statist.},
  year    = {2002},
  volume  = {30},
  pages   = {556--582}
}

@Book{SteinwartChristmann2008,
   author = "I. Steinwart and A. Christmann",
   title = "Support Vector Machines",
   publisher = "Springer",
   year = "2008",
   address = "New York"
}

@misc{HelgerthChristmann2026,
  author       = {Helgerth, L. and Christmann, A.},
  title        = {Ratio-based loss functions},
  year         = {2026},
  howpublished = {arXiv preprint arXiv:2605.05808}
}

@Book{SalehMajzoubSaleh2025,
   author = {R. Saleh and S. Majzoub and A.K. Saleh},
   title = {Fundamentals of Robust Machine Learning: Handling Outliers and Anomalies in Data Science},
   publisher = {J. Wiley \& Sons},
   year = {2025},
   address = {Canada}
}
\end{document}